\pdfoutput=1
\documentclass[a4paper,11pt]{article}

\usepackage[utf8]{inputenc}
\usepackage[T1]{fontenc}
\usepackage{lmodern}
\usepackage{microtype}

\usepackage[margin=2cm,marginparwidth=1.6cm,marginparsep=2mm]{geometry}
\usepackage[dvipsnames]{xcolor}

\usepackage{amsmath,amssymb,amsthm,mathtools}
\usepackage{aligned-overset}
\usepackage{bbm,dsfont}
\usepackage[notrig]{physics}
\allowdisplaybreaks

\usepackage{enumitem}
\setlist[enumerate,1]{label={(\roman*)}}

\usepackage{graphicx,float,flafter,placeins,needspace}
\usepackage{stfloats}
\fnbelowfloat %
\usepackage{booktabs,multirow,array}
\usepackage{tikz,pgfplots}
\usepackage[most]{tcolorbox}
\pgfplotsset{compat=1.18}
\usetikzlibrary{calc}
\usepgfplotslibrary{fillbetween,groupplots,statistics}
\usetikzlibrary{external}
\makeatletter
\@ifundefined{pdfshellescape}{}{%
  \ifnum\pdfshellescape=1
    \immediate\write18{mkdir -p figures/external}%
    \tikzexternalize[prefix=figures/external/]
    \tikzexternaldisable
  \fi}
\makeatother
\usepackage{algpseudocode}
\algrenewcommand\algorithmicrequire{\textbf{Input:}}
\algrenewcommand\algorithmicensure{\textbf{Output:}}
\floatstyle{ruled}
\newfloat{pseudocode}{tbp}{loa}
\floatname{pseudocode}{Algorithm}
\floatstyle{plain}
\definecolor{0072B2}{HTML}{0072B2}
\definecolor{D55E00}{HTML}{D55E00}
\definecolor{009E73}{HTML}{009E73}
\definecolor{7A3E9D}{HTML}{7A3E9D}
\definecolor{777777}{HTML}{777777}
\definecolor{B8B8B8}{HTML}{B8B8B8}

\usepackage{etoolbox}
\usepackage{aliascnt}
\usepackage{comment}
\usepackage{xurl}

\usepackage{authblk}
\makeatletter
\def\@maketitle{%
  \newpage
  \topsep\z@ \partopsep\z@
  \begin{center}%
  \let \footnote \thanks
    {\LARGE \@title \par}%
    \vskip 1.5em%
    {\large
      \lineskip .5em%
      \begin{tabular}[t]{c}%
        \@author
      \end{tabular}\par}%
    \vskip 1em%
    {\large \@date}%
  \end{center}%
  \par
  \vskip 1em}
\makeatother

\usepackage[numbers,square,sort]{natbib}

\usepackage{hyperref}
\hypersetup{
  colorlinks,
  linkcolor={red!80!black},
  citecolor={blue!80!black},
  urlcolor={ForestGreen},
}
\usepackage[capitalize]{cleveref}

\theoremstyle{plain}
\newtheorem{theorem}{Theorem}[section]
\newaliascnt{lemma}{theorem}
\newtheorem{lemma}[lemma]{Lemma}
\aliascntresetthe{lemma}
\newaliascnt{corollary}{theorem}
\newtheorem{corollary}[corollary]{Corollary}
\aliascntresetthe{corollary}
\newaliascnt{proposition}{theorem}
\newtheorem{proposition}[proposition]{Proposition}
\aliascntresetthe{proposition}
\newaliascnt{claim}{theorem}

\aliascntresetthe{claim}

\theoremstyle{definition}

\theoremstyle{definition}

\theoremstyle{remark}

\definecolor{resultbox}{HTML}{F2F2FF}
\definecolor{examplebox}{HTML}{FFF0DF}
\tcbset{
  resultbox/.style={
    enhanced, breakable,
    colback=resultbox, colframe=resultbox,
    boxrule=0pt, arc=0pt, outer arc=0pt,
    left=6pt, right=6pt, top=4pt, bottom=4pt,
    before skip=\topsep, after skip=\topsep,
    before upper={\parskip=0pt},
  },
  examplebox/.style={
    resultbox,
    colback=examplebox, colframe=examplebox,
    lines before break=6,
  },
}
\tcolorboxenvironment{theorem}{resultbox}
\tcolorboxenvironment{lemma}{resultbox}
\tcolorboxenvironment{corollary}{resultbox}
\tcolorboxenvironment{proposition}{resultbox}
\tcolorboxenvironment{example}{examplebox}

\crefname{assumption}{Assumption}{Assumptions}
\crefname{claim}{Claim}{Claims}
\crefname{examplex}{Example}{Examples}
\crefname{remarkx}{Remark}{Remarks}
\crefname{pseudocode}{Algorithm}{Algorithms}

\newcommand{\footnotefirstpage}[1]{%
  {\let\thefootnote\relax\footnotetext[0]{#1}}}

\newcommand*{\doi}[1]{\href{https://doi.org/#1}{\nolinkurl{doi:#1}}}

\DeclareMathOperator*{\argmin}{argmin}

\DeclareMathOperator*{\esssup}{ess\,sup}
\newcommand{\positivePart}[1]{\left(#1\right)_+}

\newcommand{\R}{\mathbb{R}}

\newcommand{\Pp}{\mathbb{P}}
\newcommand{\Qq}{\mathbb{Q}}

\newcommand{\ind}{\mathbf{1}}

\newcommand{\Hh}{\mathcal{H}}

\newcommand{\Aa}{\mathcal{A}}
\newcommand{\Ccal}{\mathcal{C}}

\newcommand{\Kk}{\mathcal{K}}

\renewcommand{\P}{\Pp}
\newcommand{\Q}{\Qq}
\newcommand{\E}{\mathbb{E}}
\newcommand{\hypothesis}{h}
\newcommand{\hypothesisSpace}{\Hh}
\newcommand{\sample}{z}
\newcommand{\sampleSpace}{\mathcal{Z}}
\newcommand{\dataset}{\mathcal{D}}
\newcommand{\algorithm}{\Aa}
\newcommand{\compression}{\kappa}
\newcommand{\baseLearner}{\mathcal{L}}
\newcommand{\stopElement}{\mathrm{Stop}}
\newcommand{\compressionBoundary}{b}
\newcommand{\lossFunction}{\ell}
\NewDocumentCommand{\loss}{O{\hypothesis} O{\sample}}{%
  \ensuremath{\lossFunction_{#1}(#2)}}
\newcommand{\radius}{\varepsilon}
\newcommand{\transportationCost}{c}
\NewDocumentCommand{\costToFailure}{O{\hypothesis} O{\sample}}{%
  \ensuremath{d_{#1}(#2)}}

\NewDocumentCommand{\couplings}{m O{\P}}{\ensuremath{\Gamma(#2,#1)}}
\NewDocumentCommand{\ambiguitySet}{O{\radius} O{\P}}{%
  \ensuremath{\mathcal{B}_{#1}(#2)}}
\NewDocumentCommand{\wasserstein}{m m O{\P}}{\ensuremath{\Kk_{#1}(#3,#2)}}
\NewDocumentCommand{\risk}{O{\hypothesis}}{\ensuremath{R_{#1,\radius}}}
\NewDocumentCommand{\riskUpper}{O{\hypothesis}}{%
  \ensuremath{\overline{R}_{#1,\radius}}}
\NewDocumentCommand{\riskLower}{O{\hypothesis}}{%
  \ensuremath{\underline{R}_{#1,\radius}}}

\newcommand{\PP}{\Pp}
\newcommand{\QQ}{\Qq}

\newcommand{\dimensionBand}[3]{%
  \addplot[draw=none,forget plot,name path=dimensionLow] table[x=d,y=#2_low,col sep=comma] {#1};
  \addplot[draw=none,forget plot,name path=dimensionHigh] table[x=d,y=#2_high,col sep=comma] {#1};
  \addplot[draw=none,fill=#3,fill opacity=.13,forget plot] fill between[of=dimensionLow and dimensionHigh];
}
\newcommand{\dimensionCurve}[2]{%
  \addplot[portfolio #2,forget plot] table[x=d,y=#2,col sep=comma] {#1};
}

\title{Tight out-of-distribution assessment and certification\\ of learning-based methods}
\author[1]{Han Xu}
\author[1]{Nicolas Lanzetti}
\author[2]{Dario Paccagnan}
\affil[1]{Bridget and William Coughran
  Department of Computing + Mathematical Sciences\protect\\
  California Institute of Technology, Pasadena, CA, USA\protect\\
  \texttt{\{hxu2,lnicolas\}@caltech.edu}}
\affil[2]{Department of Computing,
  Imperial College London, London, UK\protect\\
  \texttt{d.paccagnan@imperial.ac.uk}}
\date{December 2026}

\begin{document}

\maketitle

\footnotefirstpage{
  This work was first presented at the workshop ``Learning in the Loop:
  Control Under Distribution Shift''
  (\mbox{\url{https://www.doc.ic.ac.uk/~dpaccagnan/CDC26workshop.html}}), held on
  December~14, 2026, at the IEEE Conference on Decision and Control.\par
  \noindent\hspace*{1.8em}Han Xu was supported
  by the Resnick Sustainability Institute and the S2I Initiative of Caltech.
  Nicolas Lanzetti was supported by the PIMCO Fellows Program, by the National
  Science Foundation under Grant~\#CCF-2326609, and by the Resnick
  Sustainability Institute. Dario Paccagnan was partially supported by the
  EPSRC grant EP/Y001001/1, funded by the International Science Partnerships
  Fund (ISPF) and UKRI, and by an Imperial--MIT seed fund.}

\begin{abstract}
\noindent
Assessing and certifying the performance of a learned model under distribution shifts is essential for its deployment. Existing approaches, however, are either empirical, and thus tied to the specific shifts on which they are evaluated, or provide certificates that are limited to unrealistic shifts and often too conservative to be informative.
In this work, we derive precise finite-sample upper \emph{and} lower bounds on the worst-case performance of a model over optimal transport ambiguity sets, which encompass standard Wasserstein ambiguity sets while also allowing us to capture semantic shifts such as rotations and occlusions.
Our bounds require solely samples from the training distribution and hold simultaneously for all shift magnitudes, thus quantifying how performance degrades as the shift grows. We do so both with and without held-out data, and show that our bounds are asymptotically tight. We further specialize our results and characterize the out-of-distribution performance of the scenario approach, conformal prediction, and Pick-to-Learn. In experiments across models and tasks, including neural networks, conformal prediction, and the scenario approach, our bounds tightly enclose the true worst-case performance and, whenever existing certificates are available, improve upon them by a wide margin.
 Taken together, these findings show that \emph{assessing} and \emph{certifying}, typically pursued by separate lines of work, can be accomplished \mbox{by  one and the same quantity.}
\end{abstract}

\section{Introduction}
\label{sec:introduction}

Learning-based methods are routinely deployed in settings that differ from those represented in the training data. When a model is trained in simulation, for example, discrepancies between the simulator and the physical system on which the model is deployed give rise to the so-called sim-to-real gap \cite{zhao2020sim2real}. Even when training data are collected on the deployed system itself, its operating conditions may change \cite{kumar2021rma}. A drone carrying a heavier payload than during data collection, for instance, responds differently to the same control action. Additionally, the inputs presented to a model may be corrupted before reaching it, whether through sensor degradation \cite{hendrycks2019benchmarking} or adversarial perturbations \cite{szegedy2014intriguing}. In all these cases, a model trained on samples from a distribution $\PP$ faces a different distribution $\QQ$ at deployment.
\medskip

Against this backdrop, assessing and certifying the performance of a model against distribution shifts has become critical for at least three reasons. First, one would like to determine whether a model is more or less \emph{robust} than another against variations in the data encountered at deployment. Nominal performance need not reveal this, as two models with the same quality under $\PP$ may perform very differently under $\QQ$. Second, since the shift encountered is rarely known in advance, one would like to understand how \emph{large} a shift a model tolerates before its performance degrades below the desired requirements. Third, guarantees on the performance under shift are often a \emph{precondition} for deployment, rather than a desirable addition, especially in safety-critical domains. In aviation, for example, the European Union Aviation Safety Agency explicitly calls for verifying the ``robustness in non-nominal conditions of the trained model'' \cite[Objective~SU-LM-13]{easa2026concept}. Addressing these three questions requires controlling the performance of a model $h$ on data drawn not only from $\PP$, but from any distribution $\QQ$ in a prescribed set of distributions $\mathcal{B}_\varepsilon(\PP)$ depending on $\PP$ and on $\varepsilon$, which controls its size. %
This performance is often assessed by checking whether $h$ behaves as desired on a new sample $z$, e.g., whether it classifies $z$ correctly or satisfies a safety specification. Encoding this through a binary loss $\ell_h(z)$, the quantity of interest is thus the worst-case expected loss over distributions in $\mathcal{B}_\varepsilon(\PP)$, that is

\begin{equation}\label{eq:robust-risk}
  \sup_{\QQ\in\mathcal{B}_\varepsilon(\PP)} \mathbb{E}_{z\sim\QQ}\big[\ell_h(z)\big].
\end{equation}
The three questions above reduce to (i) comparing this quantity across models, (ii) finding the largest $\varepsilon$ at which requirements are met, and (iii) providing statistically correct bounds from the available data.
\medskip

While the in-distribution performance of a model can be assessed and certified using a variety of well-established tools, far fewer are available when distribution shifts occur. These fall broadly into two lines of work.
The first \emph{assesses} robustness empirically, by evaluating models on shifted benchmarks \cite{koh2021wilds}, by predicting their out-of-distribution accuracy \cite{garg2022leveraging}, or by searching for adversarial inputs \cite{madry2018towards}. Most of these approaches require data from a shifted distribution $\QQ$, either collected after deployment or simulated, and return empirical estimates of the performance under that specific $\QQ$, rather than under all distributions in $\mathcal{B}_\varepsilon(\PP)$. Formal verification, in turn, checks whether a model behaves as desired throughout a neighbourhood of each of finitely many given inputs \cite{katz2017reluplex}. However, it provides no guarantees under deployment distributions in $\mathcal{B}_\varepsilon(\PP)$. %
The second line of work \emph{certifies} the performance under shift, most notably within conformal prediction \cite{tibshirani2019conformal}, distributionally robust optimization \cite{kuhn2025dro} and certified distributional robustness \cite{sinha2018certifying}. %
However, these certificates often produce overly conservative, uninformative bounds, or model shifts in ways that cannot capture transformations typically encountered in practice, e.g., rotations, occlusions or motion blur. Moreover, many require setting data aside for certification, which is undesirable, and often unaffordable, when data are scarce or costly to collect. As a result, obtaining informative certificates on the performance of a given model under realistic shifts remains, to the best of our knowledge, an open problem. %
\medskip

In this paper, we resolve this gap. Our main contribution can be summarized as follows:

\begin{center}
\begin{minipage}{0.88\linewidth}
\itshape
We derive precise upper \emph{and} lower bounds on the worst-case expected loss~\eqref{eq:robust-risk} of a given model under realistic shifts, which hold simultaneously for all $\varepsilon$ and are computed solely from finitely many samples of the training distribution $\PP$. We do so both in settings where a held-out set is available and in settings where data are too scarce to be set aside.
\end{minipage}
\end{center}
\medskip

To this end, we focus on ambiguity sets $\mathcal{B}_\varepsilon(\PP)$ described by optimal transport. The motivation for this choice is threefold. First, optimal transport ambiguity sets \emph{arise naturally} when a shift is viewed as a transformation $T$ of the data, mapping each sample $z$ to $T(z)$. %
Indeed, given a cost $c(z,z')$ for transforming a sample $z$ into $z'$, e.g., the Euclidean distance, it is natural to measure the extent to which $T$ displaces the data by integrating the cost $c(z,T(z))$ as weighted by the data distribution $\PP$. A distribution $\QQ$ is then a shift of magnitude at most $\varepsilon$ from $\PP$ if there exists a transformation with displacement at most $\varepsilon$ mapping $\PP$ to $\QQ$, that is, if $\inf_T \int c(z,T(z))\,\dd\PP(z)\le\varepsilon$, where the infimum is over all $T$ such that $T(z)\sim\QQ$ for $z\sim\PP$.
Lifting the minimization from transformations to joint distributions, which allows for randomized transformations, yields the optimal transport ambiguity set \begin{equation}\label{eq:wasserstein-ball}
\mathcal{B}_\varepsilon(\PP) := \Big\{\QQ \;:\; \inf_{\pi\in\Pi(\PP,\QQ)} \int c(z,z')\,\dd\pi(z,z') \le \varepsilon\Big\},
\end{equation}
where $\Pi(\PP,\QQ)$ is the set of joint distributions with marginals $\PP$ and $\QQ$. Our second motivation for this choice is that optimal transport ambiguity sets are \emph{expressive}. Indeed, owing to the above interpretation, the choice of $c$ allows ambiguity sets \eqref{eq:wasserstein-ball} to capture transformations of practical interest, e.g., rotations, occlusions or motion blur, as we will see in our numerical experiments (\cref{sec:experiments}). Third, when $c$ is the $p$-th power of a distance, with $p\ge1$, we recover the Wasserstein ambiguity sets of order $p$ and radius $\varepsilon^{1/p}$, which are \emph{widely adopted} in distributionally robust optimization and machine learning \cite{esfahani2018data,kuhn2019wasserstein,sinha2018certifying,volpi2018generalizing}. This makes our results directly comparable with existing work. In addition, as we discuss in \cref{sec:discussion}, optimal transport ambiguity sets \emph{connect} our certificates with formal verification. Finally, our results extend to $\phi$-divergence and $\infty$-Wasserstein sets, where the latter bound the cost of transforming \emph{every} sample by $\varepsilon$, rather than the average cost as in~\eqref{eq:wasserstein-ball}, see Appendices~\ref{app:phi-divergence} and~\ref{app:infinity-transport}.

\medskip

Crucially, we derive certificates both when held-out data are available and when they are not.
In the first setting, which is typical when data are abundant, part of the data is used to train the model and the remaining held-out data, which are independent of it, are used to certify its performance. Our first result (\cref{thm:held-out}) applies to any model and any training procedure in this setting.
In the second setting, data are scarce or costly to collect and withholding part of them for certification is undesirable, as it would significantly degrade the model performance. The same data must then serve both to train and to certify the model. In the absence of distribution shift, a variety of methods provide certificates in this setting, including those based on the VC dimension, Rademacher complexity \cite{vapnik1971uniform,bartlett2002rademacher} and PAC-Bayesian analysis \cite{mcallester1998some,mcallester1999pac,dziugaite2017computing}. Here we build upon sample compression, which has recently been shown to yield some of the tightest in-distribution certificates \cite{bousquet2020proper,paccagnan2023p2l,paccagnan2026preferent}, making it a natural foundation for our second result. The central idea, dating back to Littlestone and Warmuth \cite{littlestone1986relating}, is that many algorithms naturally compress the data, or can be made to do so, in the sense that their output can be reconstructed from a subset of the training data. Crucially, the size of this subset is intimately linked to the model performance on unseen data. Our second result (\cref{thm:no-held-out}) leverages this link to provide certificates under distribution shift without \mbox{holding out any data.}%
\medskip

Importantly, we show that, in both settings, our finite-sample bounds are also asymptotically tight, and establish convergence rates that hold uniformly over all shift magnitudes $\varepsilon$ and do not depend on the dimension of the data (\cref{cor:rates}).
\medskip

Beyond its value in and of itself, our second result, which requires no held-out data, has consequences of independent interest for three classes of methods employed across decision making, uncertainty quantification, and learning, namely the \emph{scenario approach}, \emph{conformal prediction}, and \emph{Pick-to-Learn}. In the scenario approach, a decision is designed by optimizing a cost subject to constraints, one for each sample \cite{campi2018wait}. Since the solution of the resulting program is determined by a subset of the constraints, the scenario approach can itself be cast as a compression scheme.  We then provide precise finite-sample certificates on the probability that the resulting decision violates the constraints under any distribution in $\mathcal{B}_\varepsilon(\PP)$, using solely the samples employed to design it (\cref{cor:scenario}). In conformal prediction instead, a model is equipped with prediction sets that contain the true outcome with a prescribed probability \cite{vovk2005algorithmic}. Since the calibration of these sets can also be posed as a compression scheme, we provide, once again, finite-sample coverage certificates for standard conformal prediction approaches under any distribution in $\mathcal{B}_\varepsilon(\PP)$ (\cref{cor:conformal}). Finally, many learning algorithms, such as those used to train neural networks, do not natively compress the data. Remarkably, Pick-to-Learn (P2L) \cite{paccagnan2023p2l,paccagnan2025p2lcontrol,marks2025p2l} turns any such algorithm into a compression scheme, by training it on a carefully constructed subset of the data. We then certify the resulting model under any distribution in $\mathcal{B}_\varepsilon(\PP)$, using solely the data employed to train it (\cref{cor:p2l}).
\medskip

We evaluate our certificates across a range of models, datasets and tasks, including image classification with neural networks on CIFAR-10 and MNIST, conformal prediction, and portfolio design via the scenario approach, under shifts ranging from motion blur, contrast reduction, rotations and occlusions of images to changes in the returns of financial assets (\cref{sec:experiments}). Two findings stand out. First, where existing certificates apply, ours improve upon them by a wide margin. Second, and more importantly, our certificates are precise in absolute terms, tightly enclosing the true worst-case expected loss over all shift magnitudes considered. This precision allows them to address the three questions raised above. Indeed, they (i) rank models consistently with their true worst-case expected loss, (ii) closely control the largest shift a model tolerates, and (iii) hold across repetitions with at least the prescribed confidence. Taken together, these findings bring us full circle. The very quantities that certify performance under shift are precise enough to serve as practical assessments of it, so that assessing and certifying, typically pursued by separate lines of work, are accomplished by one and the same quantity.

\medskip

In summary, the main contributions of our work are as follows:
\begin{itemize}
  \item[C1)] \textbf{Certificates under distribution shift with and without held-out data.} We derive finite-sample upper \emph{and} lower bounds on the worst-case expected loss~\eqref{eq:robust-risk} over optimal transport ambiguity sets, which hold simultaneously for all $\varepsilon$. We do so both in settings where held-out data are available (\cref{thm:held-out}) and, via sample compression, in settings where they are not (\cref{thm:no-held-out}). We also show that our bounds are asymptotically tight, and establish convergence rates that hold uniformly in $\varepsilon$ and do not depend on the dimension of the data (\cref{cor:rates}). Both results extend to $\phi$-divergence and $\infty$-Wasserstein sets (Appendices~\ref{app:phi-divergence} and~\ref{app:infinity-transport}).
  \item[C2)] \textbf{Scenario approach, conformal prediction, and Pick-to-Learn out of distribution.}
  We specialize our results to three classes of methods employed across decision making, uncertainty quantification, and learning. Since all three can be cast as sample compression schemes, we build on our second result and provide finite-sample upper \emph{and} lower bounds on the worst-case (i) probability that a decision designed via the scenario approach violates the constraints (\cref{cor:scenario}), (ii) miscoverage of split conformal prediction sets (\cref{cor:conformal}), and (iii) expected loss of any learning algorithm wrapped by Pick-to-Learn (\cref{cor:p2l}). As in C1, these bounds hold simultaneously for all $\varepsilon$, and are computed without any held-out data.
  \item[C3)] \textbf{Numerical evaluation.} We evaluate our certificates on image classification with neural networks, conformal prediction, and portfolio design via the scenario approach, under realistic shifts such as motion blur, rotations and occlusions (\cref{sec:experiments}). Across all settings, our bounds tightly enclose the true worst-case expected loss, and improve upon existing certificates by a wide margin where these apply. As such, they provide a precise and practical quantification of the out-of-distribution performance, both with and without held-out data.
\end{itemize}

\subsection{Technical challenges and our approach}

At first sight, controlling the worst-case expected loss~\eqref{eq:robust-risk} from samples of $\PP$ alone appears out of reach. Indeed, evaluating~\eqref{eq:robust-risk} requires optimizing over an infinite-dimensional set of distributions, which is already challenging for a given $\PP$. Yet, in our setting, $\PP$ is not even known, but only accessible through finitely many samples. %
Centering the ball at the empirical distribution and enlarging it so that it contains $\mathcal{B}_\varepsilon(\PP)$ with high confidence (as done, e.g., by \citet[proof of Theorem~5.4]{bai2023wasserstein}) yields conservative bounds, as the additional radius shrinks only as $N^{-1/d}$, where $N$ is the number of samples and $d$ the dimension of the data \cite{fournier2015rate}.
Refined analyses avoid this dependence \cite{gao2023finite,azizian2023exact,le2025universal,yang2022wasserstein}, but rely on strong regularity assumptions and involve constants that, in general, depend on the unknown $\PP$. As such, they do not readily yield a computable bound for a given $N$. To the contrary, we show that precise and practical certificates can be \mbox{obtained for any sample size.}%
\medskip

Our first step relies on duality \cite{kuhn2025dro}, which decouples the samples at the price of introducing a dual multiplier. Building on this decoupling, we then exploit the binary nature of the loss to bring the dual problem into a simple form. Given a sample $z$, let $d_h(z)=\inf\{c(z,z') : \ell_h(z')=1\}$ denote the minimal cost, as measured by $c$, of transforming $z$ into a sample $z'$ on which $h$ incurs a loss of one. Denoting by $G_h(r)=\PP\{d_h(z)\le r\}$ the cumulative distribution function of this cost, \eqref{eq:robust-risk} is thus rewritten as
\begin{equation}\label{eq:dual-profile}
  \sup_{\QQ\in\mathcal{B}_\varepsilon(\PP)} \mathbb{E}_{z\sim\QQ}\big[\ell_h(z)\big]
  = \inf_{\lambda>0}\ \lambda\Big(\varepsilon+\int_0^{1/\lambda} G_h(r)\,\dd r\Big).
\end{equation}
The original infinite-dimensional problem thus reduces to a one-dimensional one, in which $\PP$ enters only through the cumulative distribution function $G_h$. The question is then how to select the multiplier, whose optimal value depends on the unknown $G_h$. Gridding the multiplier and combining the resulting bounds through a union bound is a natural remedy, but the union bound loosens the resulting certificate, while the optimal multiplier may still fall between grid points.
\medskip

We circumvent this difficulty by certifying the \emph{entire} distribution function $G_h$ at once. This approach has a twofold upshot. First, once derived, such a certificate enables us to bound the dual objective for all multipliers simultaneously, so that the minimization over $\lambda$ comes at no cost in confidence. Second, the same certificate then yields bounds on~\eqref{eq:robust-risk} for all radii $\varepsilon$ at once, which allows us to assess the out-of-distribution performance of a model as a function of the size of the shift, as desired.
\medskip

It remains to derive such a certificate, and how to do so depends on the setting. When held-out data are available, the model is independent of the held-out samples, so that the costs $d_h(z)$ evaluated on them are independent draws from $G_h$. Certifying $G_h$ then amounts to constructing a uniform confidence band on a distribution function, which we tailor to our purposes. To this end, it suffices to control the order statistics of uniform random variables \cite{shorack-wellner1986}.
We then characterize exactly which sequences of thresholds bound these order statistics simultaneously with the prescribed confidence. We exploit this flexibility to allocate a greater share of the error probability to the extreme order statistics, thereby obtaining a confidence band that is particularly tight at small and large values of $G_h$, precisely those of interest for our upper and lower bounds.
\medskip

Without held-out data, the task is considerably more delicate. The costs $d_h(z)$ are now evaluated on the very samples used to train the model, which are no longer independent of it. We overcome this difficulty by constructing an auxiliary compression of the data, tailored to $G_h$. Specifically, we order the samples by their cost $d_h(z)$, and retain them up to the point where their empirical distribution function crosses the curve traced by the compression bound. We then show that this auxiliary compression is itself a valid compression scheme, so that compression bounds apply to it and yield a certificate on $G_h$ that holds uniformly in $r$. This certificate applies to any compressing algorithm, and thus to any learner trained with P2L, and may be of independent interest.
\medskip

Finally, all steps above rely on evaluating the cost $d_h(z)$ of each sample, that is, on determining how far the sample can be perturbed before the model incurs a loss of one. This is precisely a question that can be addressed by formal verification \cite{katz2017reluplex,tjeng2019evaluating}. Our approach thus brings together two lines of work that have largely developed separately. Formal verification provides guarantees on individual inputs, while statistical approaches such as sample compression provide guarantees on distributions. In our certificates, the former supplies the costs $d_h(z)$ of finitely many samples, and the latter turns them into guarantees on the performance of the model under every distribution in $\mathcal{B}_\varepsilon(\PP)$. Thus, existing verifiers -- including sound but incomplete ones, which preserve the validity of our bounds -- can be employed off the shelf, and any progress in their scalability or precision translates directly into tighter certificates. %

\subsection{Related work}

Our work connects with several research streams, albeit with significant differences. We review the most closely related ones in the ensuing paragraphs.

\paragraph{Empirical assessment.}
Robustness to distribution shift is most commonly assessed empirically, by measuring the performance of a model on test sets that exhibit specific shifts, such as synthetic corruptions \cite{hendrycks2019benchmarking}, natural variations in data collection \cite{recht2019imagenet,taori2020measuring}, or shifts arising in deployment \cite{koh2021wilds}, as well as under adversarial attacks \cite{croce2021robustbench}. Complementary works estimate or bound the error of a model on a given target distribution from unlabeled samples of it \cite{garg2022leveraging,rosenfeld2023almost}. These approaches, however, assess performance only on the shifts at hand, typically require data from each of them, and provide guarantees, if any, only for those shifts. Our certificates instead use only samples of the training distribution and hold for all distributions in $\mathcal{B}_\varepsilon(\PP)$ and all $\varepsilon$, while being precise enough to serve as assessments (\cref{sec:experiments}).

\paragraph{Distributionally robust optimization.}
Our work connects with distributionally robust optimization, which designs or evaluates decisions against all distributions within an ambiguity set around a nominal one \cite{kuhn2025dro}. Since the data-generating distribution is unknown, a significant portion of this literature, especially that on $\phi$-divergence \cite{bental2013robust} and Wasserstein ambiguity sets \cite{esfahani2018data}, centres the ambiguity set at the empirical distribution, with the aim of bounding the expected loss under the true distribution. Such guarantees typically follow by choosing a radius large enough for the ball to contain the true distribution with high confidence, a radius that shrinks only as $N^{-1/d}$ in dimension $d$ \cite{fournier2015rate}. Refined analyses avoid this dependence \cite{gao2023finite,azizian2023exact,le2025universal,yang2022wasserstein}, but rely on strong regularity assumptions and involve constants that, in general, depend on the unknown $\PP$. As such, they capture how the radius scales with $N$, but do not readily yield a computable bound for a given $N$. Our work builds on the duality tools of this literature \cite{blanchet2019quantifying,gao2023distributionally,zhang-yang-gao}, but centres the ambiguity set at the \emph{true} distribution and certifies the worst case over it directly, with a statistical error that does not depend explicitly on $d$. Put differently, whereas approaches centred at the empirical distribution first reconstruct the true distribution, up to a ball that contains it, and only then derive guarantees, our results show that such guarantees can be obtained without reconstructing it, and are considerably tighter as a result (\cref{sec:experiments}).

\paragraph{Formal verification and adversarial methods.} Formal verification of learning-based models, most prominently neural networks, asks whether a model behaves as desired on all perturbations of a given input sample, whether within a norm ball around it \cite{huang2020survey,liu2021algorithms} or through semantic transformations, e.g., rotations, occlusions, blur \cite{balunovic2019certifying,batten2024verification}. %
The past decade has seen remarkable progress on this problem, with complete methods, e.g., based on mixed-integer programming \cite{tjeng2019evaluating,lomuscio2017approach,botoeva2020efficient} or branch-and-bound \cite{bunel2020branch,henriksen2021deepsplit}, determining, given sufficient time, whether the property of interest holds, and incomplete methods, e.g., based on bound propagation \cite{zhang2018efficient}, scaling to far larger models at the price of completeness. %
Combined within modern verifiers \cite{xu2021fast,wang2021beta}, these techniques are now able to certify networks with millions of parameters \cite{ladner2026vnncomp}. %
Complementary to verification, adversarial attacks such as PGD \cite{madry2018towards} and AutoAttack \cite{croce2020reliable} search for violating perturbations, and similar searches are routinely used within verifiers to falsify properties quickly. In all cases, these techniques assess one input sample at a time, and give no guarantees on unseen inputs. Our work addresses a significantly different question, certifying the performance of the model on unseen samples drawn from any distribution in $\mathcal{B}_\varepsilon(\PP)$, employing verifiers only as a building block to evaluate the quantity $d_h(z)$.

\paragraph{Certified distributional robustness.}
Certified distributional robustness bounds the worst-case expected loss of a model over an ambiguity set around the data distribution. Without held-out data, such bounds have been derived for Wasserstein ambiguity sets under smooth losses \cite{sinha2018certifying}, and for norm-bounded perturbations of each input \cite{yin2019rademacher,mustafa2024nonvacuous}. These bounds, however, involve complexity terms that are notoriously loose and not evaluated numerically \cite{sinha2018certifying,yin2019rademacher}, and, to the best of our knowledge, have been made non-vacuous only for networks with random weights and randomly smoothed inputs \cite{mustafa2024nonvacuous}. With held-out data, numerical certificates have been obtained, but in specific settings, such as for Hellinger ambiguity sets \cite{weber2022certifying} and, after randomized smoothing of the model, for Wasserstein ones \cite{kumar2023provable}. Our work differs both in the setting it addresses and in the certificates it provides. First, our results apply both when held-out data are available and when the same data are used to train the model and to certify it, without resorting to smooth losses, randomized models, or complexity terms. Second, they cover optimal transport ambiguity sets with general costs, which describe concrete shifts, such as rotations, occlusions, or changes in illumination, through the displacement they induce on the data. Third, in both settings, our certificates are tight in absolute terms (\cref{sec:experiments}).

\paragraph{Sample compression.}
Dating back to the seminal work of Littlestone and Warmuth \cite{littlestone1986relating,floyd1995sample}, sample compression has recently emerged as a tool for precise in-distribution guarantees. Tight bounds have indeed been established for compression schemes satisfying a so-called stability property \cite{bousquet2020proper,campi2023compression,paccagnan2026preferent}, also referred to as preference in \cite{campi2023compression}, which recent work has lifted to arbitrary learners \cite{paccagnan2023p2l,paccagnan2025p2lcontrol,marks2025p2l}. Results under distribution shift, however, remain scarce, and are limited to decisions taken by specific sample compression schemes, chiefly within the scenario approach. Indeed, robust variants of scenario programs modify the decision to hedge against a prescribed ambiguity set \cite{erdogan2006ambiguous,tseng2016random,yan2022data}, while, for divergence-type ambiguity sets, robust guarantees can be obtained from nominal ones by suitably reducing the allowed probability of constraint violation \cite{jiang2016data,tseng2016random,heinlein2025risk}. Closest to our work, but limitedly to convex programs, such as those of the scenario approach, \citet{campi2025risk} certify the probability of constraint violation under adversarial perturbations of a given size, and extend it to shifts measured by the order-1 Wasserstein distance. %
Our results differ significantly from all of these approaches, both in the setting they address and in the certificates they provide. First, they apply both when held-out data are available and when data are too scarce to be set aside, whereas the approaches above focus on the latter setting. Second, they apply to general learning-based models, rather than to specific classes of optimization programs. Third, they cover a broad family of ambiguity sets, well beyond the order-1 Wasserstein distance. Finally, even when specialized to the scenario approach (\cref{cor:scenario}), they yield significantly tighter certificates than the state of the art \cite{campi2025risk}, as our numerical results confirm.

\paragraph{Conformal prediction.}
Conformal prediction constructs prediction sets with finite-sample coverage guarantees \cite{vovk2005algorithmic}, and a large body of work has extended it to distribution shift. When the shift is known or can be estimated from test data, coverage can be retained by reweighting the calibration data, e.g., using the likelihood ratio between test and training covariates \cite{tibshirani2019conformal}. Reweighting can also limit the loss of coverage under shift \cite{barber2023conformal,correia2025nonexchangeable}. Closer to our setting, robust conformal methods enlarge prediction sets so as to retain coverage for all test distributions in a prescribed ambiguity set, defined by $\phi$-divergences \cite{cauchois2024robust}, L\'evy--Prokhorov distances \cite{aolaritei2025conformal}, or norm-bounded perturbations of test inputs \cite{gendler2022adversarially,yan2024provably,jeary2024verifiably}. Our work differs from all of these approaches both in its aim and in its results. Rather than constructing prediction sets with coverage guarantees, we certify the worst-case expected loss of a given model under distribution shift, both when held-out data are available and when data are too scarce to be set aside. Even when specialized to conformal prediction (\cref{cor:conformal}), our results differ significantly from those above. First, they certify the coverage of a conformal set \emph{as is}, whereas the works above focus on modifying the set to retain coverage. Second, they cover optimal transport ambiguity sets with general costs. Third, they model the shift on the data rather than on the scores \cite{cauchois2024robust,aolaritei2025conformal}, so that the ambiguity set retains a direct interpretation in terms of perturbations of the inputs. Finally, they hold with high probability over the calibration data and simultaneously for all radii, rather than on average over the calibration data and for a single prescribed radius.

\section{Main results}
\label{sec:main-result}

Consider a model, or hypothesis, $\hypothesis \in \hypothesisSpace$ whose performance on a sample $\sample\in\sampleSpace$ is measured by a binary loss $\loss\in\{0,1\}$, with $\loss=1$ if $\hypothesis$ does not behave as desired on $\sample$, e.g., if it misclassifies $\sample$ or violates a given safety specification, and $\loss=0$ otherwise. We have access to $N$ i.i.d. samples from a distribution $\P$, which is itself unknown. At deployment, however, $\hypothesis$ may face a distribution shift, whereby samples are drawn from a different distribution $\Q$. We therefore seek to certify the out-of-distribution performance of $\hypothesis$. As anticipated in the introduction, we capture distribution shifts via an optimal transport ambiguity set centered at $\P$ and, thus, consider the worst-case expected loss
\begin{equation}\label{eq:worst-case-risk}
  \risk
  \coloneqq
  \sup_{\Q\in\ambiguitySet}
  \E_{\sample\sim\Q}\big[\loss\big],
\end{equation}
where $\ambiguitySet$ is the optimal transport ambiguity set of radius $\radius>0$ and transportation cost $\transportationCost$ defined in~\eqref{eq:wasserstein-ball}. A central role in our results will be played by the minimal cost required to transport a sample $\sample$ into one that incurs a loss of one, which we refer to as the cost to failure and denote by
\begin{equation}\label{eq:minimum-cost-to-failure}
  \costToFailure
  \coloneqq
  \inf_{\substack{\sample'\in\sampleSpace\\
    \loss[\hypothesis][\sample']=1}}
    \transportationCost(\sample,\sample'),
\end{equation}
with $\costToFailure=+\infty$ if no such sample $\sample'\in\sampleSpace$ exists. Throughout, we make only minimal assumptions. Specifically, we assume that the transportation cost $\transportationCost:\sampleSpace\times\sampleSpace\to[0,+\infty]$ is lower semicontinuous and satisfies $\transportationCost(\sample,\sample)=0$. Finally, we let $\sampleSpace$ be a Polish space, e.g., a finite set or a Euclidean space, $\mathcal{H}$ be a standard Borel space, and the loss be jointly Borel measurable in $(\hypothesis,\sample)$.

\medskip

In this section, we derive finite-sample lower and upper bounds for~\eqref{eq:worst-case-risk}. We do so in two settings. In~\cref{sec:held-out}, the hypothesis $\hypothesis$ is fixed and independent of the samples, e.g., because it was trained on separate data, so that the samples act as a held-out test set. In~\cref{sec:no-held-out}, instead, we consider the setting where $\hypothesis$ is learned from the very \emph{same} samples used to evaluate~\eqref{eq:worst-case-risk}.

\subsection{Worst-case expected loss with held-out data}
\label{sec:held-out}

Consider the setting where the hypothesis $\hypothesis$ is fixed and independent of the dataset $\dataset=\{\sample_1,\ldots,\sample_N\}$, which consists of $N$ i.i.d. samples from $\P$.
Towards stating our first result, it is convenient to introduce the coefficients $b(k;N,\beta)$, where $\beta\in(0,1)$ and $k=0,\ldots,N$. Specifically, we let $b(N;N,\beta)\coloneqq1$ and, for $k=0,\ldots,N-1$, we let $b(k;N,\beta)\in(0,1)$ be the unique solution (see \cref{lem:boundary-well-posed}) of
\begin{equation}\label{eq:boundary}
  \frac{\beta}{N}\sum_{m=k}^{N-1}
  \frac{\binom{m}{k}}{\binom{N}{k}}
  \bigl(1-b(k;N,\beta)\bigr)^{-(N-m)}
  =1.
\end{equation}
Note that these depend only on $N$ and $\beta$, and thus can be precomputed. Given $\beta\in(0,1)$, we use the shorthand $b_j\coloneqq b(j;N,\beta/2)$ for $j=0,\ldots,N$. Further, we let $d_1\le\cdots\le d_N$ be the costs to failure $\costToFailure[\hypothesis][\sample_1],\ldots,\costToFailure[\hypothesis][\sample_N]$ sorted in nondecreasing order, with $d_{N+1}\coloneqq+\infty$, and let $\underline{j}$ and $\overline{\jmath}$ be the smallest indices in $\{1,\ldots,N+1\}$ with $d_{\underline{j}}>0$ and $d_{\overline{\jmath}}=+\infty$, respectively. We now state our first result.
\medskip

\begin{theorem}[Worst-case expected loss with held-out data]
\label{thm:held-out}
  Let $\dataset$ be independent of $\hypothesis$ and fix $\beta\in(0,1)$. Then, with probability at least $1-\beta$ over the draw of $\dataset$, simultaneously for all $\radius>0$, we have
  \begin{equation}\label{eq:held-out-certificate}
    \riskLower\le\risk\le\riskUpper,
  \end{equation}
  where
  \begin{align}
    \riskUpper
    &\coloneqq\min_{\underline{j}\le j\le\overline{\jmath}}\biggl\{b_{j-1}
      +\frac{\radius-\sum_{i=1}^{j-1}(b_i-b_{i-1})\,d_i}{d_j}\biggr\},
    \label{eq:held-out-upper-dual}\\
    \riskLower
    &\coloneqq\min_{\underline{j}\le j\le\overline{\jmath}}\biggl\{1-b_{N-j+1}
      +\frac{\radius-\sum_{i=1}^{j-1}(b_{N-i+1}-b_{N-i})\,d_i}{d_j}\biggr\}.
    \label{eq:held-out-lower-dual}
  \end{align}
\end{theorem}
\medskip

\begin{figure}[b]
  \centering
  \tikzexternalenable
\tikzsetnextfilename{intuition_greedy_adversary}
\begin{tikzpicture}[
    x=1cm,y=1cm,
    stem/.style={line width=1.6pt},
    failed/.style={stem,D55E00},
    kept/.style={stem,black},
    dot/.style={circle,fill,inner sep=0pt,minimum size=5pt},
    lab/.style={font=\small,above=2pt},
  ]
  \def\xs{{0,1.7,3.3,5.0,7.2,9.6}}
  \def\hs{{2.55,2.3,2.05,1.8,1.55,1.3}}
  \def\movedfraction{0.4}

  \fill[D55E00!12] (-2.9,0) rectangle (0,3.2);
  \draw[D55E00!60,line width=0.8pt] (0,0) -- (0,3.2);
  \node[D55E00,font=\small] at (-1.45,2.45)
    {$\{\sample:\loss=1\}$};

  \draw[-latex] (-2.9,0) -- (11.0,0);
  \node[font=\small,below=2pt] at (0,0) {$0$};
  \foreach \i in {1,...,5}{
    \node[font=\small,below=2pt] at ({\xs[\i]},0) {$d_{\i}$};
  }
  \node[font=\small,below=17pt] at (6.3,0) {cost to failure};

  \foreach \i in {0,1,2}{
    \draw[failed] ({\xs[\i]},0) -- ({\xs[\i]},{\hs[\i]});
    \node[dot,D55E00] at ({\xs[\i]},{\hs[\i]}) {};
  }
  \draw[failed] ({\xs[3]},0) -- ({\xs[3]},{\movedfraction*\hs[3]});
  \draw[kept] ({\xs[3]},{\movedfraction*\hs[3]}) -- ({\xs[3]},{\hs[3]});
  \node[dot] at ({\xs[3]},{\hs[3]}) {};
  \foreach \i in {4,5}{
    \draw[kept] ({\xs[\i]},0) -- ({\xs[\i]},{\hs[\i]});
    \node[dot] at ({\xs[\i]},{\hs[\i]}) {};
  }

  \node[D55E00,font=\small,right=3pt] at ({\xs[0]},{\hs[0]}) {$b_0$};
  \foreach \i [evaluate=\i as \j using int(\i-1)] in {1,2}{
    \node[D55E00,lab] at ({\xs[\i]},{\hs[\i]}) {$b_{\i}-b_{\j}$};
  }
  \foreach \i [evaluate=\i as \j using int(\i-1)] in {3,4,5}{
    \node[lab] at ({\xs[\i]},{\hs[\i]}) {$b_{\i}-b_{\j}$};
  }

  \draw[-latex,D55E00,line width=0.8pt] (1.4,0.9) -- (0.3,0.9);
\end{tikzpicture}
\tikzexternaldisable
  \caption{Knapsack problem interpretation of the upper bound~\eqref{eq:held-out-knapsack}.
  The optimal solution can be computed greedily, in that samples are moved in order of increasing distance to $\{\sample:\loss=1\}$, as long as the budget permits.
  Each sample has mass $b_i-b_{i-1}$, and its associated cost of displacement is $d_i$.
  Here, the adversary moves the masses at $d_1$ and $d_2$ entirely and a fraction of the mass at $d_3$.}
  \label{fig:greedy-adversary}
\end{figure}
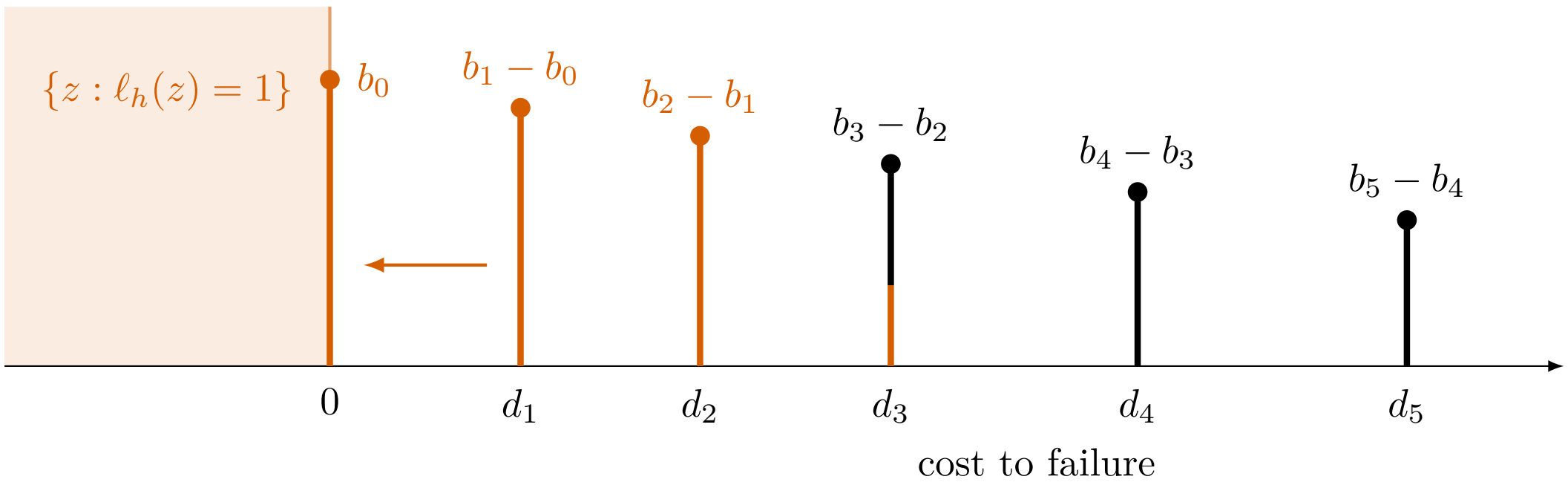

Stated differently, \cref{thm:held-out} provides finite-sample high-probability upper and lower bounds for the worst-case expected loss \risk.
Interestingly, although derived through an entirely different route, the bounds can be interpreted as the optimal value of a fractional knapsack problem, where an adversary seeks to maximize the expected loss by transporting samples, subject to a budget $\radius$. Specifically, the upper bound can be rewritten as
\begin{equation}\label{eq:held-out-knapsack}
  \begin{aligned}
    \riskUpper=\max_{x\in[0,1]^N}\quad
    & b_0+\sum_{i=1}^N(b_i-b_{i-1})\,x_i\\
    \text{s.t.}\quad
    & \sum_{i=1}^N(b_i-b_{i-1})\,d_i\,x_i\le\radius.
  \end{aligned}
\end{equation}
Problem~\eqref{eq:held-out-knapsack} features $N$ masses, the $i$-th of size $b_i-b_{i-1}>0$ (see \cref{lem:boundary-well-posed}) at distance $d_i$ from the set $\{\sample:\loss=1\}$. The adversary moves a fraction $x_i\in[0,1]$ of each mass to this set, aiming at maximizing the total mass moved. Doing so comes at a cost of $d_i$ per unit of mass transported, and the total cost incurred cannot exceed $\radius$; see \cref{fig:greedy-adversary}. The optimal strategy is thus greedy, whereby the closest masses are moved first, until the budget runs out, say at the $j$-th mass, of which only a fraction is moved. The resulting value is
\begin{equation*}
  b_0
  +
  \sum_{i=1}^{j-1}
  (b_i-b_{i-1})
  +
  \frac{\radius-\sum_{i=1}^{j-1}(b_i-b_{i-1})\,d_i}{d_j}
  =
  b_{j-1}+\frac{\radius-\sum_{i=1}^{j-1}(b_i-b_{i-1})\,d_i}{d_j},
\end{equation*}
where, on the right-hand side, the first term accounts for the masses moved entirely (up to index $j-1$) and the second is the fraction of the $j$-th mass moved with the remaining budget. The optimal $j$ in~\eqref{eq:held-out-upper-dual} is the index at which the budget runs out, i.e.,
\begin{equation*}
  j^\star
  =
  \max\left\{j\in\{1,\ldots,N+1\}:\sum_{i=1}^{j-1}(b_i-b_{i-1})\,d_i\le\radius\right\},
\end{equation*}
which leads, after basic algebraic manipulations, to~\eqref{eq:held-out-upper-dual}. Similarly, the lower bound in~\eqref{eq:held-out-lower-dual} is the value of a knapsack problem with masses $b_{N-i+1}-b_{N-i}$ at distance $d_i$.
\medskip

Three remarks on how the bounds vary with $\radius$ are in order. First, as $\radius\to0$, no mass can be moved, and the lower and upper bounds reduce to $1-b_{N-m}$ and $b_m$, respectively, where $m$ is the number of samples with $d_i=0$. We thus recover a certificate on the worst-case expected loss in the absence of distribution shift. Second, both bounds are piecewise affine and nondecreasing in $\radius$, with slope $1/d_j$ while the $j$-th mass is being moved. Since the closest masses are moved first, this slope can only decrease as $\radius$ grows, so that the bounds are concave in $\varepsilon$. Third, if all $d_i$ are finite, the bounds saturate once the budget suffices to move all masses, with the upper bound reaching $1$ and the lower bound reaching $1-b_0$.

\subsection{Worst-case expected loss without held-out data}
\label{sec:no-held-out}

We now turn to the setting where no held-out data are available, so that the hypothesis is learned from the very samples used to evaluate its worst-case expected loss. Specifically, we consider the hypothesis $\hypothesis_\dataset\coloneqq\algorithm(\dataset)$, where $\dataset=\{\sample_1,\ldots,\sample_N\}$ consists of $N$ i.i.d. samples from $\P$, as before, and $\algorithm$ is a learning algorithm mapping finite multisets of samples to hypotheses in $\hypothesisSpace$.\footnote{A multiset is a collection of samples where repetitions are allowed and the order is irrelevant. Inclusions and cardinalities account for repetitions.} Clearly, this introduces statistical dependency between the dataset $\dataset$ and the hypothesis $\hypothesis_\dataset$, which immediately makes \cref{thm:held-out} above inapplicable. To address this case, we use -- as anticipated in the introduction -- tools from sample compression, which we recall next.

\medskip

The central idea behind sample compression~\cite{littlestone1986relating} is that many learning algorithms act by compressing the dataset, in that the hypothesis they return can be reconstructed from only a subset of the samples. This is the case natively for, e.g., support vector machines~\cite{cortes1995support} and scenario programs~\cite{margellos2015connection}, whereas the recent Pick-to-Learn algorithm~\cite{paccagnan2023p2l} makes it possible to turn any black-box learning algorithm into one with this property; see \cref{sec:applications}.

\medskip
Formally, a compression function $\compression$ maps any finite multiset $U$ of samples to a sub-multiset $\compression(U)\subseteq U$.
In this context, an important property is that of stability, which requires that discarding samples that are not in the compression leaves the compression unchanged. More precisely, $\compression$ is stable if, for all finite multisets $U$ and $V$,
\begin{equation}\label{eq:preference}
  \compression(U)\subseteq V\subseteq U
  \quad\Longrightarrow\quad
  \compression(V)=\compression(U).
\end{equation}
Finally, a (measurable) learning algorithm $\algorithm$ satisfies the reconstruction property with respect to a compression function $\compression$ if, for every finite multiset $U$,
\begin{equation}\label{eq:reconstruction}
  \algorithm(\compression(U))=\algorithm(U),
\end{equation}
that is, if learning from the compression returns the same hypothesis as learning from all samples.

\medskip

We are now ready to present our second result, which bounds the worst-case expected loss of the learned hypothesis $\hypothesis_\dataset$ without resorting to held-out data. As in \cref{thm:held-out}, the bounds depend on the coefficients $b_j$ and on the quantities $\costToFailure[\hypothesis_\dataset][\sample_i]$. The latter, however, are now needed only for the samples that are \emph{not} in the compression $\compression(\dataset)$. Accordingly, we let $k\coloneqq|\compression(\dataset)|$ and now let $d_1\le\cdots\le d_{N-k}$ be the costs to failure $\costToFailure[\hypothesis_\dataset][\sample]$ of the $N-k$ samples $\sample\in\dataset\setminus\compression(\dataset)$ sorted in nondecreasing order, with $d_{N-k+1}\coloneqq+\infty$. As before, we let $\underline{j}$ and $\overline{\jmath}$ be the smallest indices in $\{1,\ldots,N-k+1\}$ with $d_{\underline{j}}>0$ and $d_{\overline{\jmath}}=+\infty$, respectively.

\begin{theorem}[Worst-case expected loss without held-out data]
\label{thm:no-held-out}
  Let $\algorithm$ satisfy the reconstruction property~\eqref{eq:reconstruction} with respect to a measurable stable compression function $\compression$, and fix $\beta\in(0,1)$. Then, with probability at least $1-\beta$ over the draw of $\dataset$, simultaneously for all $\radius>0$, we have
  \begin{equation}\label{eq:compression-certificate}
    \riskLower[\hypothesis_\dataset]\le\risk[\hypothesis_\dataset]\le\riskUpper[\hypothesis_\dataset],
  \end{equation}
  where
  \begin{align}
    \riskUpper[\hypothesis_\dataset]
    &\coloneqq\min_{\underline{j}\le j\le\overline{\jmath}}\biggl\{\compressionBoundary_{k+j-1}
      +\frac{\radius-\sum_{i=1}^{j-1}(\compressionBoundary_{k+i}-\compressionBoundary_{k+i-1})\,d_i}{d_j}\biggr\},
    \label{eq:compression-upper-dual}\\
    \riskLower[\hypothesis_\dataset]
    &\coloneqq\min_{\underline{j}\le j\le\overline{\jmath}}\biggl\{1-\compressionBoundary_{N-j+1}
      +\frac{\radius-\sum_{i=1}^{j-1}(\compressionBoundary_{N-i+1}-\compressionBoundary_{N-i})\,d_i}{d_j}\biggr\}.
    \label{eq:compression-lower-dual}
  \end{align}
\end{theorem}

The bounds in \cref{thm:no-held-out} closely resemble those in \cref{thm:held-out}. In particular, they coincide with the bounds one would obtain from \cref{thm:held-out} by treating the $k$ samples in the compression pessimistically, that is, by assigning them a cost to failure of $0$ in the upper bound and of $+\infty$ in the lower bound. The coefficients $b_j$ are the same in both theorems and, in particular, are still computed with all $N$ samples. This is perhaps surprising, since $\hypothesis_\dataset$ depends on the dataset, so that the costs of the samples outside the compression are \emph{not} independent of the hypothesis, unlike in the held-out setting. Nevertheless, our results prove that the resulting bounds remain valid.

\subsection{Discussion}
\label{sec:discussion}

\paragraph{Computation and connection to verification}
The evaluation of our upper and lower bounds amounts to the computation of the coefficients $b_j$ and of the costs to failure $\costToFailure[\hypothesis][\sample_i]$. The former depend only on $N$ and $\beta$, and can be efficiently computed via bisection on~\eqref{eq:boundary}. As such, the computational cost of evaluating our bounds reduces to that of computing the cost to failure of each sample. In this respect, we make two remarks.

\medskip
First, $\costToFailure$ is precisely the object of interest in \emph{formal verification}~\cite{katz2017reluplex}, which asks whether a given hypothesis $\hypothesis$ continues to behave as desired, i.e., yields a loss of zero, under local perturbations of the input sample. Specifically, $\costToFailure$ is the largest radius $r$ for which $\hypothesis$ yields a loss of zero at every $\sample'$ with $\transportationCost(\sample,\sample')<r$. Different settings can be covered by selecting the transportation cost $\transportationCost$ appropriately. For example, choosing a norm penalizes perturbations according to their magnitude, whereas assigning an infinite cost to all but specific transformations restricts the attention to these, e.g., rotations of an image. Thus, our results make it possible to leverage existing verification methods, by turning their local guarantees at individual samples into global finite-sample certificates under distribution shifts.

\medskip
Second, the computational cost for the evaluation of $\costToFailure$ depends on the loss function and the transportation cost, and can be ``easy'' or ``hard'' depending on the specifics of $\loss$ and $\transportationCost$. For instance, when $\{\sample'\in\sampleSpace:\loss[\hypothesis][\sample']=1\}$ is a polytope and $\transportationCost(\sample,\cdot)$ is convex, \eqref{eq:minimum-cost-to-failure} is a convex optimization problem and can be solved efficiently. In some cases, the solution is even explicit. This is so, e.g., when $\transportationCost$ is a norm and the loss is zero on a polytope and one outside of it. Nevertheless, even if an exact computation is beyond reach, bounds on $\costToFailure$ continue to deliver certificates for $\risk$. In particular, the upper bound $\riskUpper$ on the worst-case expected loss continues to hold when replacing each cost to failure $\costToFailure[\hypothesis][\sample_i]$ with a \emph{lower} bound on it (i.e., underestimating the cost to failure), and the lower bound $\riskLower$ continues to hold when replacing each with an \emph{upper} bound on it (i.e., overestimating the cost to failure). We provide proofs for these statements in \cref{app:approximate-costs}.

\paragraph{Statistical aspects}
With a held-out dataset, the guarantees in~\cref{thm:held-out} are independent of the dimension of $\sampleSpace$.
Without a held-out dataset, the dimension may enter the guarantees in~\cref{thm:no-held-out} only indirectly through the compression size $k$, though this dependence, if present at all, is often weak in applications (including those in~\cref{sec:applications} below).
Indeed, in both settings, it suffices to control the cumulative distribution function of the cost to failure $\costToFailure$, instead of the full distribution of $\sample$.
This allows us to circumvent the curse of dimensionality associated with the concentration of empirical distributions in Wasserstein distance.
Moreover, our guarantees hold simultaneously for all radii $\radius>0$, i.e., each bound controls the \emph{entire} curve $\radius\mapsto\risk[\hypothesis]$ at the prescribed confidence level.
This has two consequences. First, one can inspect the bounds at as many radii as desired without compromising this confidence level.
Second,~\cref{thm:held-out,thm:no-held-out} can also be used to quantify the largest distribution shift $\radius^\star_{\hypothesis}(\tau)\coloneqq\sup\{\radius>0:\risk\le\tau\}$ that $\hypothesis$ tolerates before its worst-case expected loss exceeds a prescribed threshold $\tau\in(0,1)$.
In particular, with a held-out dataset (\cref{thm:held-out}), with probability at least $1-\beta$ and simultaneously for all $\tau\in(0,1-b_{N-\overline{\jmath}+1})$,
\begin{equation}\label{eq:tolerable-shift-certificate}
  \max_{0\le j<\overline{\jmath}}\sum_{i=0}^{j-1}(\tau-b_i)(d_{i+1}-d_i)
  \le
  \radius^\star_{\hypothesis}(\tau)
  \le
  \max_{0\le j<\overline{\jmath}}\sum_{i=0}^{j-1}(\tau-1+b_{N-i})(d_{i+1}-d_i),
\end{equation}
where $d_0\coloneqq0$ and the sum is zero for $j=0$.
Without a held-out dataset (\cref{thm:no-held-out}), we obtain the analogous expression
\begin{equation}\label{eq:tolerable-shift-certificate-compression}
  \max_{0\le j<\overline{\jmath}}\sum_{i=0}^{j-1}(\tau-\compressionBoundary_{k+i})(d_{i+1}-d_i)
  \le
  \radius^\star_{\hypothesis_\dataset}(\tau)
  \le
  \max_{0\le j<\overline{\jmath}}\sum_{i=0}^{j-1}(\tau-1+\compressionBoundary_{N-i})(d_{i+1}-d_i),
\end{equation}
for all $\tau\in(0,1-\compressionBoundary_{N-\overline{\jmath}+1})$. See \cref{app:tolerable-shift} for the derivation.

\medskip

\paragraph{Connection to empirical distributionally robust optimization}
Interestingly, although our ambiguity set is centered at $\P$, our bounds can be expressed as \emph{empirical} worst-case expected losses, albeit with a \emph{modified} loss, a \emph{reweighted} empirical distribution, and a \emph{rescaled} radius. Specifically, the upper bound reads
\begin{equation}\label{eq:weighted-empirical-risk}
  \riskUpper
  =\sup_{\Q\in\ambiguitySet[\tilde{\radius}][\widetilde{\P}_N]}
  \E_{\sample\sim\Q}\big[\widetilde{\lossFunction}_{\hypothesis}(\sample)\big],
\end{equation}
where $k=0$ with a held-out dataset, and $k=|\compression(\dataset)|<N$ and $\hypothesis=\hypothesis_\dataset$ without, and
\begin{equation*}
  \widetilde{\lossFunction}_{\hypothesis}(\sample)\coloneqq b_k+(1-b_k)\loss,
  \qquad
  \widetilde{\radius}\coloneqq\frac{\radius}{1-b_k},
  \qquad
  \widetilde{\P}_N\coloneqq\sum_{i=1}^{N-k}\frac{b_{k+i}-b_{k+i-1}}{1-b_k}\,\delta_{\sample_{(i)}},
\end{equation*}
where $\sample_{(i)}$ denotes the sample with cost to failure $d_i$. Note that $\widetilde{\P}_N$ is a probability distribution, since its weights are nonnegative and sum to one. For the lower bound, we keep the same rescaled radius and set
\[
  \widetilde{\lossFunction}_{\hypothesis}(\sample)\coloneqq(1-b_k)\loss,
  \qquad
  \widetilde{\P}_N\coloneqq\sum_{i=1}^{N-k}\frac{b_{N-i+1}-b_{N-i}}{1-b_k}\,\delta_{\sample_{(i)}}.
\]
From a structural perspective, empirical distributionally robust optimization problems with binary losses share the same fractional knapsack structure as our bounds~\cite[Theorem~1]{chen2024data}.

\subsection{Asymptotic tightness and convergence rates}
\label{sec:asymptotics}

We now study the asymptotic tightness of our bounds, i.e., the gap between the upper and the lower bounds as the number of samples grows. %

\Needspace{10\baselineskip}
\begin{corollary}[Asymptotic rates]
\label{cor:rates}
For any realization of the dataset $\dataset$, the following hold.
\begin{enumerate}
  \item With held-out data: In the setting of~\cref{thm:held-out},
  \begin{equation}\label{eq:rate}
  \sup_{\radius>0}\,\bigl(\riskUpper-\riskLower\bigr)
  \le
  \sqrt{\frac{2\log(1+2N/\beta)}{N}}.
  \end{equation}

  \item Without held-out data: In the setting of~\cref{thm:no-held-out},
  \begin{equation}\label{eq:rate-compression}
  \sup_{\radius>0}\,\bigl(\riskUpper[\hypothesis_\dataset]-\riskLower[\hypothesis_\dataset]\bigr)
  \le
  \frac{|\compression(\dataset)|}{N}+\sqrt{\frac{2\log(1+2N/\beta)}{N}}.
\end{equation}
\end{enumerate}
\end{corollary}

See~\cref{app:rates} for a proof. While \cref{cor:rates} holds for any realization of the dataset, \cref{thm:held-out,thm:no-held-out} ensure that the worst-case expected loss lies between the two bounds with probability at least $1-\beta$. Therefore, with the same probability, the distance of each bound from the worst-case expected loss is at most the right-hand side in \cref{cor:rates}. With a held-out dataset, this quantity always shrinks to zero as $N\to\infty$. In other words, our certificates are consistent and incur no slack asymptotically, uniformly in the radius $\radius$. Without a held-out dataset, the same conclusion holds if $|\compression(\dataset)|/N\to0$, a standard condition in sample compression. The dependence of the bound~\eqref{eq:rate-compression} on $|\compression(\dataset)|/N$ is sharp, as we show in~\cref{app:rates}.
Indeed, the compression size and the costs $d_i$ can have the same distribution in two problems whose worst-case expected losses are $0$ and $\alpha$, where $|\compression(\dataset)|/N\to\alpha$. Thus, no bound based on these quantities can improve on the above.
Notably, neither rate depends explicitly on the dimension of $\sampleSpace$.

\medskip

We conclude this section by quantifying the accuracy of the \emph{empirical worst-case expected loss}
\[
  \widehat{R}_{\hypothesis,\radius}
  \coloneqq
  \sup_{\Q\in\ambiguitySet[\radius][\P_N]}
  \E_{\sample\sim\Q}\big[\loss\big],
  \qquad
  \P_N\coloneqq\frac{1}{N}\sum_{i=1}^N\delta_{\sample_i}.
\]

\begin{corollary}[Accuracy of the empirical worst-case expected loss]
\label{cor:empirical-risk}
With probability at least $1-\beta$ over the draw of the dataset $\dataset$, the following hold separately.
\begin{enumerate}
  \item In the setting of~\cref{thm:held-out}, with held-out data,
  \begin{equation}\label{eq:held-out-uniform-error}
    \sup_{\radius>0}\,\bigl|\widehat{R}_{\hypothesis,\radius}-\risk\bigr|
    \le
    \sqrt{\frac{\log(1+2N/\beta)}{2N}}.
  \end{equation}
  \item In the setting of~\cref{thm:no-held-out}, without held-out data,
  \begin{equation}\label{eq:compression-uniform-error}
    \sup_{\radius>0}\,\bigl|\widehat{R}_{\hypothesis_\dataset,\radius}-\risk[\hypothesis_\dataset]\bigr|
    \le
    \frac{|\compression(\dataset)|}{N}+\sqrt{\frac{\log(1+2N/\beta)}{2N}}.
  \end{equation}
\end{enumerate}
\end{corollary}

See~\cref{app:rates} for a proof.
\Cref{cor:empirical-risk} shows that the empirical worst-case expected loss converges in probability to its true counterpart, uniformly in the radius $\radius$. %
For large $N$, \cref{cor:empirical-risk} justifies using the empirical worst-case expected loss as a benchmark for the true worst-case expected loss, as we do in our numerical experiments (\cref{sec:experiments}).
The same construction shows that the term $|\compression(\dataset)|/N$ in~\eqref{eq:compression-uniform-error} cannot be avoided in general either (\cref{app:rates}).

\section{Applications}
\label{sec:applications}

In this section, we apply our results to scenario optimization, conformal prediction, and Pick-to-Learn. In all three settings, we certify the performance under distribution shifts using the very same samples employed in the design, i.e., without held-out data. We do so by leveraging \cref{thm:no-held-out}.

\subsection{Scenario optimization}
\label{sec:scenario}

Scenario optimization is a popular framework for decision-making under uncertainty~\cite{campi2018wait}. Its starting point is the chance-constrained optimization problem
\begin{equation}\label{eq:chance-constrained}
  \begin{aligned}
    \min_{\theta\in\Theta}\quad & J(\theta)\\
    \text{s.t.}\quad & \P\{g(\theta,\sample)>0\}\le\tau,
  \end{aligned}
\end{equation}
which asks to determine a decision $\theta\in\Theta\subseteq\R^K$ that minimizes the cost $J:\Theta\to\R$, while satisfying the constraint defined by $g:\Theta\times\sampleSpace\to\R$, i.e., $g(\theta,\sample)\le0$, with high probability. Here, $\tau\in(0,1)$ is the admissible violation probability. While natural in many applications, problem~\eqref{eq:chance-constrained} is generally intractable. Indeed, not only is the distribution $\P$ unknown, but the feasible set is in general non-convex, even in the benign setting where the cost function and the constraints are convex in $\theta$.
\medskip

The scenario approach replaces the chance constraint with one constraint for each of $N$ i.i.d.\ samples $\dataset=\{\sample_1,\ldots,\sample_N\}$ from $\P$, called scenarios, and returns the solution of the program
\begin{equation}\label{eq:scenario-program}
  \begin{aligned}
    \theta_\dataset\in\argmin_{\theta\in\Theta}\quad & J(\theta)\\
    \text{s.t.}\quad & g(\theta,\sample_i)\le0,\quad i=1,\ldots,N.
  \end{aligned}
\end{equation}
As common in this literature, we assume that $\Theta$ is closed and convex, that $J$ is convex, that $g(\cdot,\sample)$ is convex for every $\sample\in\sampleSpace$, and that the program~\eqref{eq:scenario-program} admits a unique solution for every finite multiset of scenarios.\footnote{We also assume that $g$ and the map $\dataset\mapsto\theta_\dataset$ are Borel measurable.}
Under these assumptions, classical results in scenario optimization bound the probability that $\theta_\dataset$ violates the constraint when the uncertainty is drawn from the same distribution $\P$ that generated the scenarios~\cite{campi2018wait}.
Our goal is instead to certify the decision $\theta_\dataset$ when it is deployed under a distribution that differs from $\P$.
We do so by bounding the worst-case violation probability
\begin{equation}\label{eq:worst-case-violation}
  \sup_{\Q\in\ambiguitySet}\Q\{g(\theta_\dataset,\sample)>0\},
\end{equation}
relying solely on the available samples in $\dataset$, i.e., without the use of a held-out dataset.
Specifically, our next result provides upper and lower certificates for~\eqref{eq:worst-case-violation}, which hold with probability at least $1-\beta$ over the draw of $\dataset$, simultaneously for all radii.
To state our result, and in parallel to the cost to failure in~\eqref{eq:minimum-cost-to-failure}, we define the cost to violation of a decision $\theta\in\Theta$ as the minimal cost required to transport a scenario $\sample$ into one that violates the constraint, i.e.,
\begin{equation*}
  \costToFailure[\theta][\sample]
  \coloneqq
  \inf_{\substack{\sample'\in\sampleSpace\\
    g(\theta,\sample')>0}}
  \transportationCost(\sample,\sample'),
\end{equation*}
with $\costToFailure[\theta][\sample]=+\infty$ if no such scenario exists. Further, we let $k$ be the number of active scenarios, i.e., those $\sample\in\dataset$ with $g(\theta_\dataset,\sample)=0$.\footnote{Under the usual non-degeneracy assumption, the following result also holds for support constraints, i.e., those whose removal changes the solution $\theta_\dataset$~\cite[Definition~2 and Assumption~2]{campi2018wait}. Every support constraint is active, but the converse need not hold. To simplify the presentation, we state our result in terms of active constraints.}
We let $d_1\le\cdots\le d_{N-k}$ be the costs to violation $\costToFailure[\theta_\dataset][\sample]$ of the remaining $N-k$ scenarios sorted in nondecreasing order, with $d_{N-k+1}\coloneqq+\infty$. We are now ready to state the result.

\begin{corollary}[Out-of-distribution guarantees for scenario optimization]
\label{cor:scenario}
  Let $\theta_\dataset$ be the solution of~\eqref{eq:scenario-program} and fix $\beta\in(0,1)$. Then, with probability at least $1-\beta$ over the draw of $\dataset$, simultaneously for all $\radius>0$, we have
  \begin{equation}\label{eq:scenario-certificate}
    \riskLower[\theta_\dataset]
    \le\sup_{\Q\in\ambiguitySet}
    \Q\{g(\theta_\dataset,\sample)>0\}
    \le\riskUpper[\theta_\dataset],
  \end{equation}
  where $\riskLower[\theta_\dataset]$ and $\riskUpper[\theta_\dataset]$
  are as in~\eqref{eq:compression-lower-dual} and~\eqref{eq:compression-upper-dual}, with $k$ and $d_1,\ldots,d_{N-k+1}$ as above.
\end{corollary}

\Cref{cor:scenario} follows from \cref{thm:no-held-out}, since scenario programs natively admit a stable compression. This consists of the active scenarios, counted with multiplicity,
\begin{equation}\label{eq:scenario-compression}
  \compression(\dataset)\coloneqq\{\sample\in\dataset:g(\theta_\dataset,\sample)=0\}.
\end{equation}
Indeed, by convexity and uniqueness of the solution, removing inactive constraints from~\eqref{eq:scenario-program} does not change its solution, so that $\compression$ is stable and satisfies reconstruction~\eqref{eq:reconstruction}. The result then follows by applying \cref{thm:no-held-out} to the algorithm that maps $\dataset$ to $\theta_\dataset$, with the loss $\loss[\theta]\coloneqq\ind\{g(\theta,\sample)>0\}$, which indicates a constraint violation. See \cref{app:proofs-applications} for a detailed proof.
\medskip

Two observations are in order.
First, if the inactive scenarios have positive costs to violation, the upper certificate in~\eqref{eq:scenario-certificate} tends to $\compressionBoundary_k=\compressionBoundary(k;N,\beta/2)$ as $\radius\to0$.
This is the in-distribution guarantee at the confidence level $1-\beta/2$ for scenario programs~\cite[Theorem~10]{campi2023compression}.
Second, the certificates hold simultaneously for all radii. Hence, with probability at least $1-\beta$, the decision $\theta_\dataset$ satisfies the chance constraint in~\eqref{eq:chance-constrained} under every $\Q\in\ambiguitySet$, for any radius $\radius$ such that $\riskUpper[\theta_\dataset]\le\tau$.

\subsection{Conformal prediction}
\label{sec:conformal}

Conformal prediction is a popular framework for constructing prediction sets with finite-sample coverage guarantees~\cite{vovk2005algorithmic}. Originating in the work of~\citet{vovk1999machine}, it has since found applications across, e.g., computer vision, medical diagnosis, and natural language processing~\cite{angelopoulos2023conformal}.
Given a miscoverage level $\alpha\in(0,1)$ and a calibration dataset $\dataset=\{\sample_i=(x_i,y_i)\}_{i=1}^N$ of i.i.d.\ samples from $\P$ on $\sampleSpace=\mathcal X\times\mathcal Y$, we aim to build a prediction set $\Ccal_\dataset(x)\subseteq\mathcal Y$ for each $x\in\mathcal X$ so that a test pair $(x,y)\sim\P$, independent of $\dataset$, satisfies $y\in\Ccal_\dataset(x)$ with probability at least $1-\alpha$.
To do so, split conformal prediction fixes a (measurable) nonconformity score $s:\mathcal X\times\mathcal Y\to\R$, chosen independently of $\dataset$, and defines the prediction set
\begin{equation}\label{eq:conformal-set}
\Ccal_\dataset(x)
\coloneqq
\bigl\{y\in\mathcal Y:s(x,y)\le\widehat q_\dataset\bigr\}
\qquad
\text{ with }
\qquad
\widehat q_\dataset
\coloneqq S_{\lceil(N+1)(1-\alpha)\rceil},
\end{equation}
where $S_1\le\cdots\le S_N$ are the calibration scores $s(x_i,y_i)$ sorted in nondecreasing order, and $\widehat q_\dataset\coloneqq+\infty$ if $\lceil(N+1)(1-\alpha)\rceil>N$.
With probability at least $1-\beta$ over the draw of $\dataset$, this set is known to satisfy
\begin{equation}\label{eq:conformal-nominal-coverage}
  \P\bigl\{y\in\Ccal_\dataset(x)\bigr\}\ge1-\alpha_\beta,
\end{equation}
where $\alpha_\beta$ is the $(1-\beta)$-quantile of $\mathrm{Beta}(\lfloor(N+1)\alpha\rfloor,N+1-\lfloor(N+1)\alpha\rfloor)$, see~\cite{vovk2013conditional}.
Our goal is to certify the coverage of $\Ccal_\dataset$ when test pairs are drawn from \emph{any} distribution $\Q\in\ambiguitySet$ rather than from $\P$, using only the calibration data.
To state our result, and again in parallel to the cost to failure in~\eqref{eq:minimum-cost-to-failure}, we define the cost to miscoverage of a prediction set $\Ccal$ as the minimal cost required to transport a pair $\sample=(x,y)$ into one whose label lies outside the prediction set, i.e.,
\begin{equation*}
  \costToFailure[\Ccal][\sample]
  \coloneqq
  \inf_{\substack{\sample'=(x',y')\in\sampleSpace\\
    y'\notin\Ccal(x')}}
  \transportationCost(\sample,\sample'),
\end{equation*}
with $\costToFailure[\Ccal][\sample]=+\infty$ if no such pair exists. Further, we let $k$ be the number of pairs $(x,y)\in\dataset$ with $s(x,y)\ge\widehat q_\dataset$, and let $d_1\le\cdots\le d_{N-k}$ be the costs to miscoverage $\costToFailure[\Ccal_\dataset][\sample]$ of the remaining $N-k$ pairs sorted in nondecreasing order, with $d_{N-k+1}\coloneqq+\infty$. We are now ready to state the result.

\begin{corollary}[Out-of-distribution coverage of split conformal prediction]
\label{cor:conformal}
  Let $\dataset$ be independent of the score $s$, let $\Ccal_\dataset$ be the split conformal prediction set in~\eqref{eq:conformal-set}, and fix $\beta\in(0,1)$. Then, with probability at least $1-\beta$ over the draw of $\dataset$, simultaneously for all $\radius>0$, we have
  \begin{equation}\label{eq:conformal-certificate}
    \riskLower[\Ccal_\dataset]
    \le\sup_{\Q\in\ambiguitySet}
    \Q\bigl\{y\notin\Ccal_\dataset(x)\bigr\}
    \le\riskUpper[\Ccal_\dataset],
  \end{equation}
  where $\riskLower[\Ccal_\dataset]$ and $\riskUpper[\Ccal_\dataset]$
  are as in~\eqref{eq:compression-lower-dual} and~\eqref{eq:compression-upper-dual}, with $k$ and $d_1,\ldots,d_{N-k+1}$ as above.
\end{corollary}

\Cref{cor:conformal} follows from \cref{thm:no-held-out}, since split conformal prediction natively admits a stable compression. This consists of the calibration pairs whose score is at least $\widehat q_\dataset$, counted with multiplicity,
\begin{equation}\label{eq:conformal-compression}
  \compression(\dataset)\coloneqq\{(x,y)\in\dataset:s(x,y)\ge\widehat q_\dataset\}.
\end{equation}
Indeed, $\widehat q_\dataset$ is the $\lfloor(N+1)\alpha\rfloor$-th largest calibration score, and removing pairs with a smaller score does not change it, so that $\compression$ is stable and satisfies reconstruction~\eqref{eq:reconstruction}. The result then follows by applying \cref{thm:no-held-out} to the algorithm that maps $\dataset$ to $\Ccal_\dataset$, with the loss $\loss[\Ccal][x,y]\coloneqq\ind\{y\notin\Ccal(x)\}$, which indicates a miscoverage. See \cref{app:proofs-applications} for a detailed proof.
\medskip

Two observations are in order.
First, split conformal prediction is often presented with a guarantee that integrates over both the calibration dataset and the test pair, i.e., $\Pr\{y\in\Ccal_\dataset(x)\}\ge1-\alpha$, where the probability is with respect to both $\dataset\sim\P^N$ and $(x,y)\sim\P$~\cite{lei2018distribution}. Our result is more fine-grained, in that we integrate over the test pair only, while we control the tail with respect to the draw of the calibration dataset, as in~\eqref{eq:conformal-nominal-coverage}. Nonetheless, our result can be modified to also provide certificates that hold in expectation over the calibration dataset.
Second, the certificates hold simultaneously for all radii. Hence, we can quantify the largest distribution shift for which $\Ccal_\dataset$ still ensures a coverage of $1-\alpha'$, using the expressions in \eqref{eq:tolerable-shift-certificate-compression} with $\tau=\alpha'$.

\subsection{Pick-to-Learn}
\label{sec:p2l}

Scenario optimization and split conformal prediction natively admit a stable compression, which allowed us to directly employ \cref{thm:no-held-out}. Not all learning algorithms, however, enjoy this structure. For example, when a neural network is trained by stochastic gradient descent, removing any of the samples typically changes the resulting network. Against this backdrop, Pick-to-Learn (P2L)~\cite{paccagnan2023p2l,paccagnan2025p2lcontrol} is a meta-algorithm that wraps any black-box learning algorithm, including those used to train neural networks, and endows it with a stable compression. It does so by feeding the learning algorithm with a carefully constructed subset of the original dataset $\dataset$. In this section, we leverage P2L to certify the resulting hypothesis under distribution shifts, without a held-out dataset.

Let $\baseLearner$ be the learning algorithm at hand, referred to as the base learner, which maps finite lists of samples to hypotheses in $\hypothesisSpace$.\footnote{A list accounts for both the multiplicity and the order of the samples. The latter is relevant, e.g., for stochastic gradient descent. As in~\cref{sec:scenario}, all maps involved are assumed to be Borel measurable.} As in \cref{sec:main-result}, we encode the property we wish to certify through a binary loss, with $\loss=1$ if the hypothesis $\hypothesis$ violates the property on the sample $\sample$, and $\loss=0$ otherwise. For example, in classification, the loss may indicate that $\hypothesis$ misclassifies $\sample$, whereas in control it may indicate that the controller $\hypothesis$ violates a safety constraint when facing the disturbance $\sample$. Denoting by $\hypothesis_\dataset$ the hypothesis returned by P2L, our goal is to bound its worst-case expected loss
\begin{equation*}
  \risk[\hypothesis_\dataset]=\sup_{\Q\in\ambiguitySet}\E_{\sample\sim\Q}\bigl[\loss[\hypothesis_\dataset]\bigr],
\end{equation*}
relying solely on the samples in $\dataset$.
\medskip

We consider P2L in the extended form of~\citet[Algorithm~2]{paccagnan2025p2lcontrol}, summarized in~\cref{alg:p2l}. Starting from an initial hypothesis $\hypothesis_0\in\hypothesisSpace$ and an empty list $T$, P2L ranks the samples that are not yet in $T$, appends the highest-ranked one to $T$, and retrains the base learner on $T$. The procedure is repeated until all samples outside $T$ rank below a threshold. Formally, the ranking is described by a total order $\preceq_T$ on $\sampleSpace\cup\{\stopElement\}$, which may depend on the current list $T$, and where the auxiliary element $\stopElement$ acts as the threshold. Upon termination, P2L returns the current hypothesis, which we denote by $\hypothesis_\dataset$, and the list $T$.
\medskip

\begin{pseudocode}[h!]
  \caption{Pick-to-Learn~\cite[Algorithm~2]{paccagnan2025p2lcontrol}}
  \label{alg:p2l}
  \begin{algorithmic}[1]
    \Require dataset $\dataset$, base learner $\baseLearner$, initial hypothesis $\hypothesis_0$, total orders $\preceq_T$ on $\sampleSpace\cup\{\stopElement\}$
    \Ensure hypothesis $\hypothesis_\dataset$ and list $T$ of picked samples
    \State $T\gets\emptyset$ and $\hypothesis\gets\hypothesis_0$
    \While{$\stopElement\preceq_T\sample$ for some $\sample\in\dataset\setminus T$}
      \State $\bar\sample\gets\max_{\preceq_T}(\dataset\setminus T)$
        \Comment{pick the highest-ranked remaining sample}
      \State append $\bar\sample$ to $T$
      \State $\hypothesis\gets\baseLearner(T)$
        \Comment{retrain the base learner}
    \EndWhile
    \State \Return $\hypothesis_\dataset\coloneqq\hypothesis$ and $T$
  \end{algorithmic}
\end{pseudocode}
\medskip

It is important to note that the total order $\preceq_T$ and the loss $\lossFunction$ play distinct roles. The former guides the training, whereas the latter encodes the property we certify. The two may be aligned, as in the original P2L~\cite{paccagnan2023p2l}, which terminates once the property holds on all samples outside $T$, but they need not be. For example, one may terminate P2L after a prescribed number of iterations, irrespective of the loss~\cite[Section~3.2]{paccagnan2025p2lcontrol}.
\medskip

To state our result, we let $\dataset$ consist of $N$ i.i.d. samples from $\P$, as before. Further, we let $k\coloneqq|T|$ be the number of samples picked by P2L, and let $d_1\le\cdots\le d_{N-k}$ be the costs to failure $\costToFailure[\hypothesis_\dataset][\sample]$ of the remaining $N-k$ samples sorted in nondecreasing order, with $d_{N-k+1}\coloneqq+\infty$. We are now ready to state the result.

\begin{corollary}[Out-of-distribution guarantees for Pick-to-Learn]
\label{cor:p2l}
  Let $\hypothesis_\dataset$ be the hypothesis returned by~\cref{alg:p2l} and fix $\beta\in(0,1)$. Then, with probability at least $1-\beta$ over the draw of $\dataset$, simultaneously for all $\radius>0$, we have
  \begin{equation}\label{eq:p2l-certificate}
    \riskLower[\hypothesis_\dataset]
    \le\sup_{\Q\in\ambiguitySet}
    \E_{\sample\sim\Q}\bigl[\loss[\hypothesis_\dataset]\bigr]
    \le\riskUpper[\hypothesis_\dataset],
  \end{equation}
  where $\riskLower[\hypothesis_\dataset]$ and $\riskUpper[\hypothesis_\dataset]$
  are as in~\eqref{eq:compression-lower-dual} and~\eqref{eq:compression-upper-dual}, with $k$ and $d_1,\ldots,d_{N-k+1}$ as above.
\end{corollary}

\Cref{cor:p2l} follows from \cref{thm:no-held-out}, since P2L endows the base learner with a stable compression~\cite[proof of Theorem~2]{paccagnan2025p2lcontrol}. This consists of the samples in $T$, counted with multiplicity. Indeed, removing samples that are never picked changes neither the picked samples nor the returned hypothesis, so that both stability~\eqref{eq:preference} and reconstruction~\eqref{eq:reconstruction} are satisfied. The result then follows by applying \cref{thm:no-held-out} to the algorithm that maps $\dataset$ to $\hypothesis_\dataset$, with the loss $\lossFunction$. See \cref{app:proofs-applications} for a detailed proof. Since the compression does not depend on the loss, \cref{cor:p2l} holds for any binary loss chosen independently of $\dataset$.

\begingroup
\setlength{\textfloatsep}{12pt plus 3pt minus 3pt}
\setlength{\floatsep}{10pt plus 3pt minus 2pt}
\setlength{\intextsep}{12pt plus 3pt minus 3pt}

\section{Experiments}
\label{sec:experiments}

We now illustrate our results on three classes of problems. We begin with neural networks (\cref{sec:classification-experiments}), which we certify against realistic distribution shifts, first using held-out data on CIFAR-10, and then using only the training data on MNIST. On CIFAR-10, we examine whether our certificates can be used to compare the robustness of two networks, while on MNIST we quantify how many held-out images would be needed to obtain the same certificates. We then turn to conformal prediction (\cref{sec:duffing-experiment}), where we study how the coverage of a prediction set changes under shift, and verify empirically that our bounds hold with the prescribed confidence. Finally, we consider scenario optimization (\cref{sec:portfolio-experiment}), where we compare our certificates with the state of the art, quantify the additional samples that held-out data would require, and examine the effect of the dimension of the uncertainty.
\medskip

Throughout, we use two-sided certificates with confidence $95\%$, i.e., $\beta=0.05$, split equally between the upper and lower bounds, which hold simultaneously for all values of the radius $\radius$.

\subsection{Neural networks}
\label{sec:classification-experiments}

\subsubsection{Held-out on CIFAR-10}
\label{sec:cifar10-experiment}

We begin with the setting where held-out data are available, and use them to certify trained neural networks against realistic distribution shifts. We consider two ResNet-18 classifiers for CIFAR-10, both trained on the $50{,}000$ training images of the dataset. The first, which we call vanilla, is trained with standard data augmentation, while the second, which we call robust, is trained with the PRIME augmentation scheme~\cite{modas2022prime}, designed to preserve accuracy under distribution shifts. Given a network $\hypothesis$ and a sample $z=(x,y)$, consisting of an image $x$ and its label $y$, we set $\loss=1$ if $h(x)\ne y$ and $\loss=0$ otherwise, so that~\eqref{eq:robust-risk} captures the worst-case error rate. \medskip

We consider two families of shifts, namely motion blur and contrast reduction. Specifically, motion blur maps an image $x$, with pixel values in $[0,1]$, to $(1-s)\,x+s\,(K_\theta*x)$, where $K_\theta*x$ is the convolution of $x$ with a seven-pixel line kernel oriented along $\theta\in\{0^\circ,45^\circ,90^\circ,135^\circ\}$. Contrast reduction maps $x$ to $(1-s)\,x+s\,\bar x$, where $\bar x$ is the mid-gray image with all pixel values equal to $1/2$. Each blur is thus determined by a strength $s$ and a direction $\theta$, which may differ across images, while contrast reduction is determined by $s$ alone. In both cases, the strength $s\in[0,1]$ quantifies the extent of the transformation, and the label is left unchanged. As for any stored image, the transformed image is then rounded to 8-bit pixel values, so that several values of $s$ may produce the same image. Accordingly, we set $\transportationCost(z,z')=\inf\{s: x \text{ is mapped to } x' \text{ at strength } s\}$ if $y'=y$, and $\transportationCost(z,z')=+\infty$ otherwise.\footnote{\label{fn:degenerate-cost}Note that $\transportationCost$ is not symmetric, since, e.g., a blurred image cannot be sharpened by further blurring. Our results allow for such costs, which are more expressive than the norms commonly used to define Wasserstein ambiguity sets.} With this choice, the radius $\radius$ is the average strength across images. We compute the cost to failure $\costToFailure$ exactly (\cref{sec:cifar10-experiment-details}). \medskip

We certify both networks against both shifts with our held-out method, by applying \cref{thm:held-out} to $1000$ images from the $10{,}000$ test images of CIFAR-10. To assess tightness, we compare the resulting bounds with the empirical worst-case expected loss, i.e., \eqref{eq:robust-risk} with $\P$ replaced by the empirical distribution of $9000$ further test images, which we use solely for this purpose. Finally, we compare with an attack operating at the same budget, which picks for each image the cheapest misclassifying transformation within a small set (\cref{sec:cifar10-experiment-details}). \Cref{fig:cifar10-risk} reports the worst-case error rate of both networks as a function of the average shift strength $\varepsilon$, while \cref{fig:cifar10-shift} illustrates both shifts on sample test images, together with the predictions of both networks.

\begin{figure}[H]
  \centering
  \includegraphics[width=\linewidth]{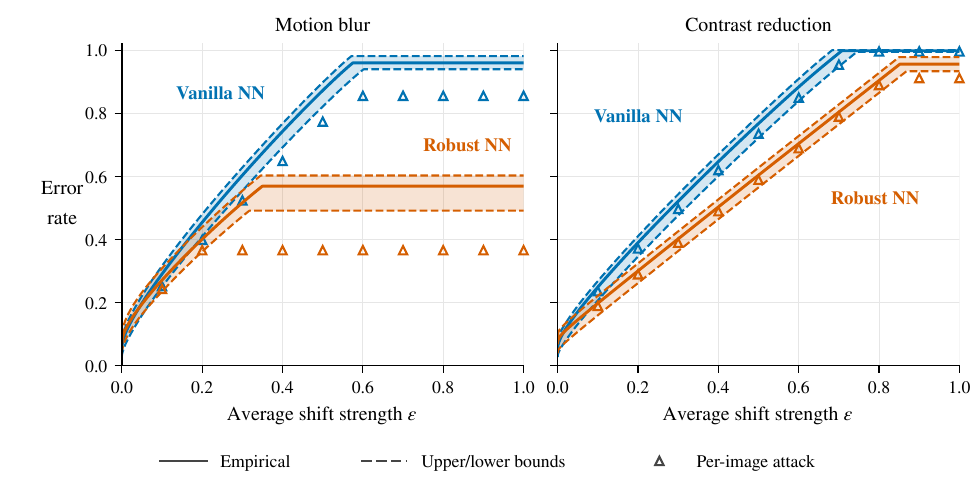}
  \caption{CIFAR-10 worst-case error rate of the vanilla and robust networks under motion blur and contrast reduction. All curves are obtained with our method. The dashed upper and lower bounds follow from \cref{thm:held-out} applied to $1000$ test images, while the solid empirical curve is the worst-case error rate on $9000$ further test images, computed in the same way. Triangles show the per-image attack.}
  \label{fig:cifar10-risk}
\end{figure}

\textbf{Certificates so tight they make it possible to compare neural networks.} \Cref{fig:cifar10-risk} shows, for each network and shift, how the worst-case error rate grows with the average shift strength $\varepsilon$. Every curve in the figure is computed with our method. The dashed curves are the upper and lower bounds certified from $1000$ test images, while the solid curve is the empirical worst-case error rate on $9000$ test images. Three comments are in order. First, the certified bounds we obtain tightly enclose the solid curve over the whole range of $\varepsilon$, despite relying on only $1000$ images. Second, the solid curve is also novel. Indeed, to the best of our knowledge, no existing method computes the empirical worst-case error rate of a neural network under such shifts. Third, the bounds are so tight that they can be used to compare the performance of the two networks under distribution shift. Without shift, the vanilla network has a lower error rate ($5.4\%$ vs $7.2\%$). As $\varepsilon$ grows, however, the ranking flips and the certified bands separate. For instance, at $\varepsilon = 0.6$ the certified error rate under blur lies in $[93.8\%, 98.1\%]$ for the vanilla network and in $[49.1\%, 60.3\%]$ for the robust one. Our method thus certifies that the network trained with PRIME is more robust to distribution shift. Finally, as expected, the per-image attack yields error rates below the empirical worst case, since the shift it produces is admissible but not necessarily worst-case. While the attack is fairly effective under contrast reduction, it is much less effective under motion blur, where it falls even below our certified lower bound.

\begin{figure}[H]
  \centering
  \includegraphics[width=.98\linewidth]{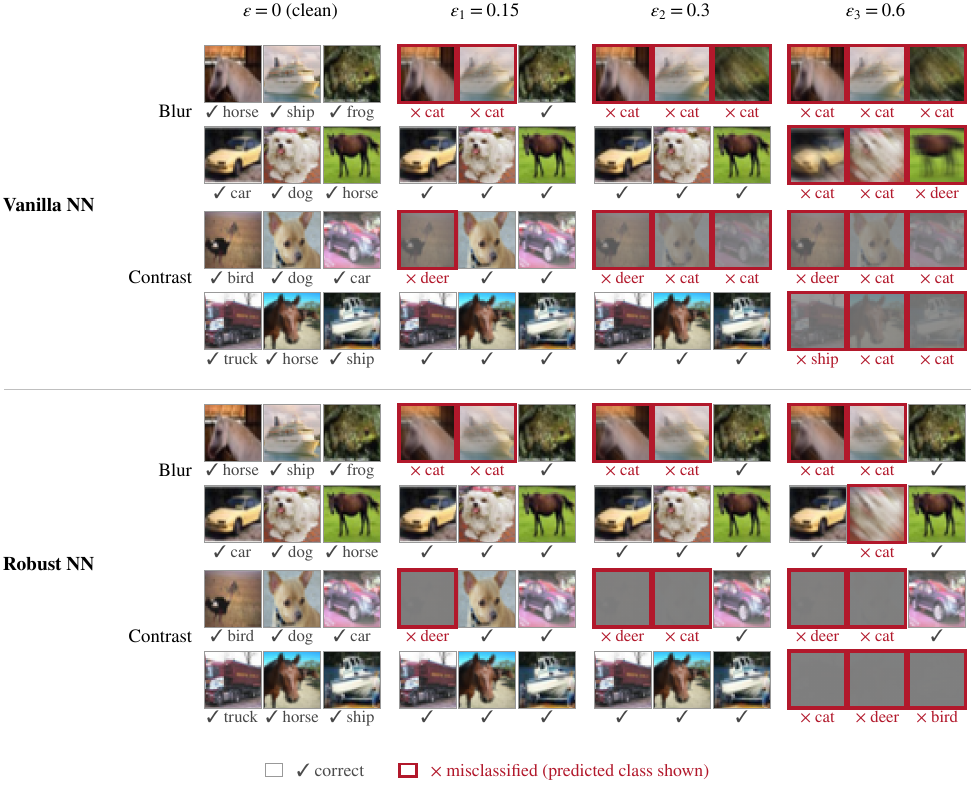}
  \caption{Examples of clean and worst-case test images under motion blur and contrast reduction, for the vanilla and robust networks at increasing values of $\varepsilon$. The clean images are the same for both networks, and each row follows them under the worst-case shift of the corresponding network.}
  \label{fig:cifar10-shift}
\end{figure}

\FloatBarrier

\subsubsection{No held-out on MNIST}
\label{sec:nn-experiment}

We now turn to the setting where no held-out data are available, so that the same images must serve both to train a neural network and to certify it. We consider a convolutional neural network for MNIST, trained on all $60{,}000$ training images with Pick-to-Learn~\cite{paccagnan2023p2l}. As for CIFAR-10, we set $\loss=1$ if $h(x)\ne y$ and $\loss=0$ otherwise, so that~\eqref{eq:robust-risk} captures the worst-case error rate. Details on the network and its training are given in \cref{sec:nn-experiment-details}. \medskip

We consider two families of shifts, namely rigid transformations and occlusion. Specifically, a rigid transformation rotates an image $x$ by an angle $\theta\in[-15^\circ,15^\circ]$, assigning to each pixel the value of the nearest pixel of $x$ after rotation, and then translates it by $(u,v)\in\{-3,\ldots,3\}^2$ pixels, at a cost equal to the largest distance, in pixels, traveled by any nonzero pixel of $x$. Occlusion covers a square of side at most four pixels with a black patch, at a cost equal to the sum of the occluded pixel values. In both cases, the label is left unchanged, and several transformations may produce the same image. %
Accordingly, we set $\transportationCost(z,z')=\inf\{a: x \text{ is mapped to } x' \text{ at cost } a\}$ if $y'=y$, and $\transportationCost(z,z')=+\infty$ otherwise.
We compute the cost to failure $\costToFailure$ exactly (\cref{sec:nn-experiment-details}). \medskip

\begin{figure}[h!]
  \centering
  \includegraphics[width=.86\linewidth]{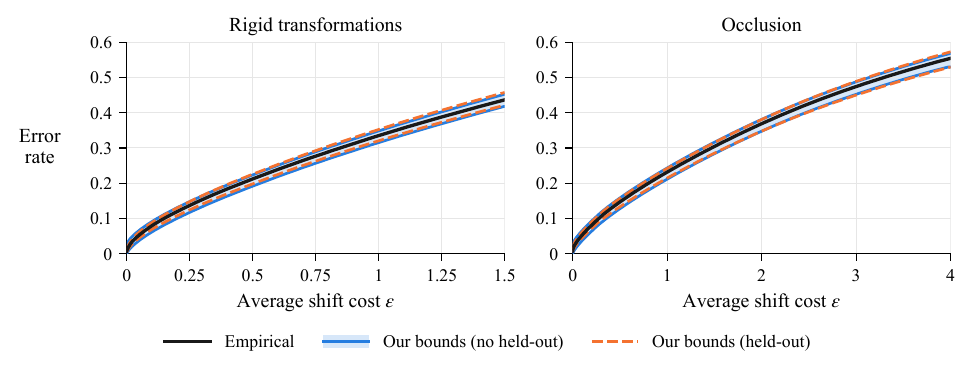}\par\smallskip
  \includegraphics[width=.86\linewidth]{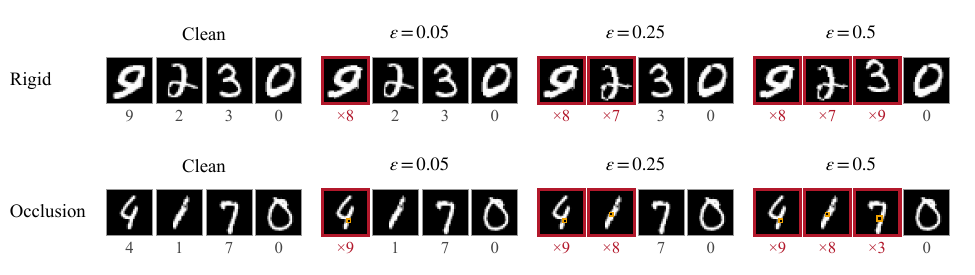}
  \caption{Worst-case error rate of the neural network trained on MNIST, under rigid transformations and occlusion. The top panels compare our bounds obtained from the training data alone (no held-out data) with our bounds obtained from $4000$ additional test images (held-out data). The solid black curve is the empirical worst-case error rate on $5000$ further test images. In the bottom panels, each row follows the same four test images under the worst-case shift at increasing budgets. Red frames and crosses mark misclassifications, with the predicted digit below.}
  \label{fig:nn-risk}
\end{figure}

We run Pick-to-Learn on the $60{,}000$ training images, which yields both the trained network and, through \cref{thm:no-held-out}, a certificate on its worst-case error rate, without any additional data. In the trial reported, Pick-to-Learn selects $1472$ of these images. For the sake of comparison only, we then certify the same network with our held-out method, by applying \cref{thm:held-out} to $4000$ additional images from the test set of MNIST. Finally, we compare both certificates with the empirical worst-case error rate on $5000$ further test images, which we use solely for this purpose. The top panels of \cref{fig:nn-risk} report the worst-case error rate of the network as a function of the average shift cost $\varepsilon$, while the bottom panels show the worst-case shift on sample test images, together with the predictions of the network.
\medskip

\textbf{Held-out data are not needed to obtain tight certificates.} The top panels of \cref{fig:nn-risk} show, for each family of shifts, how the worst-case error rate grows with the average shift cost $\varepsilon$. Two comments are due. First, the bounds obtained from the training data alone tightly enclose the empirical worst-case error rate over the whole range of $\varepsilon$, even though no image is held out from training. For example, at $\varepsilon=0.25$ under rigid transformations, our method produces bounds in $[11.7\%, 14.8\%]$, while the empirical worst case is $13.7\%$. Second, matching these bounds using the held-out method takes as many as $4000$ additional test images, as the same panels show. Again at $\varepsilon=0.25$, the held-out method produces bounds in $[12.4\%, 14.8\%]$. Our method thus certifies the network as tightly as $4000$ additional images would, without collecting any. Finally, the bottom panels of \cref{fig:nn-risk} illustrate the worst-case shift, which first moves the images that are cheapest to misclassify. Remarkably small transformations suffice, e.g., a rotation by $4.3^\circ$ turns a $9$ into an $8$.

\subsection{Conformal prediction}
\label{sec:duffing-experiment}

We now turn to conformal prediction, and certify the coverage of a prediction set when the distribution of the data shifts. We consider points $z\in\R^2$ drawn from an unknown distribution $\P$, and aim to construct a prediction set $\Ccal_\dataset\subseteq\R^2$ that contains a new point with probability at least $1-\alpha$. This is the setting of \cref{sec:conformal} without the features $x$, so that each sample $z$ consists of the label only, and the prediction set is the same for all samples. %
Following~\citet{tebjou23a}, we build $\Ccal_\dataset$ with split conformal prediction, which proceeds in two phases. First, we learn a nonconformity score $s$, based on Christoffel functions, from a training set of points, so that $s(z)$ is small where points are dense (\cref{sec:duffing-experiment-details}). The sublevel sets of $s$ thus determine the shape of $\Ccal_\dataset$. Second, we determine its size from a calibration dataset $\dataset$ of $N$ further points, by setting $\Ccal_\dataset=\{z\in\R^2: s(z)\le\widehat q_\dataset\}$, with $\widehat q_\dataset$ as in~\eqref{eq:conformal-set}. We use $2000$ training points and $N=1000$ calibration points, and set $\alpha=0.01$, so that $\widehat q_\dataset$ is the tenth-largest calibration score. With this choice, \cref{cor:conformal} guarantees that, without shift ($\varepsilon=0$), a new point lies outside $\Ccal_\dataset$ with probability at most $2.3\%$. We then ask how this probability changes when the distribution shifts. To this end, we consider the worst-case probability in~\eqref{eq:conformal-certificate}, which here reads $\sup_{\Q\in\ambiguitySet}\Pr_{z\sim\Q}\{z\notin\Ccal_\dataset\}$, i.e., the largest probability that a new point lies outside $\Ccal_\dataset$ over all distributions in the ambiguity set, which we refer to as the worst-case miscoverage. \medskip

We consider shifts that may move each point $z$ to any other point $z'$, at a cost equal to the Euclidean distance $\transportationCost(z,z')=\lVert z-z'\rVert_2$, so that the radius $\radius$ is the average displacement of the points, and the cost to miscoverage $\costToFailure[\Ccal_\dataset][z]$ is the distance of $z$ from the complement of $\Ccal_\dataset$. \medskip

We certify the coverage of $\Ccal_\dataset$ by applying \cref{cor:conformal} to the calibration dataset $\dataset$, i.e., to the same $1000$ points used to set the threshold $\widehat q_\dataset$. We compare the resulting bounds with the empirical worst-case miscoverage on $500{,}000$ further points, which we use solely for this purpose. The left panel of \cref{fig:duffing-risk} reports the worst-case miscoverage as a function of the average displacement $\varepsilon$, while the right panels show the corresponding worst-case shift of the points.

\begin{figure}[h]
  \centering
  \includegraphics[width=.96\linewidth]{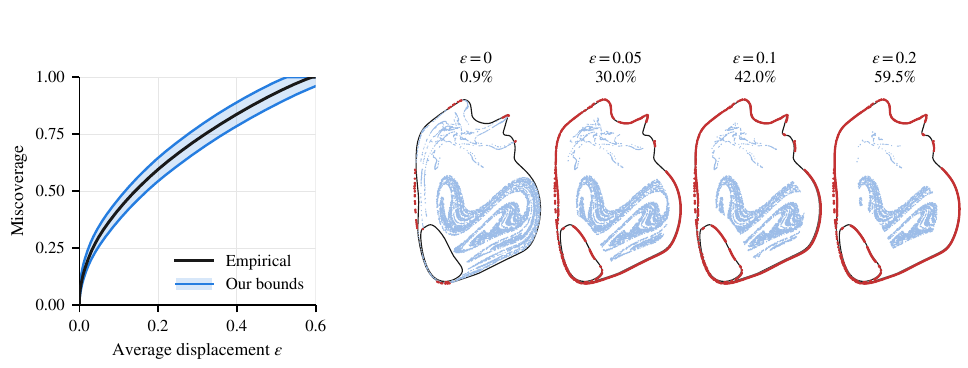}
  \caption{Worst-case miscoverage of the conformal prediction set under distribution shift. The left panel compares our bounds, certified from the calibration points through \cref{cor:conformal}, with the empirical worst-case miscoverage on $500{,}000$ further points. The right panels show $10{,}000$ of these points under the worst-case shift at increasing budgets. Blue points lie in $\Ccal_\dataset$, whose boundary is drawn in black. Red points lie outside $\Ccal_\dataset$, or are drawn on its boundary to represent moves just outside it. Percentages below each budget give the empirical worst-case miscoverage.}
  \label{fig:duffing-risk}
\end{figure}

\medskip
\textbf{Nominal coverage fails with distribution shift, and our certificates quantify by how much.} The left panel of \cref{fig:duffing-risk} shows how the worst-case miscoverage of $\Ccal_\dataset$ grows with the average displacement $\varepsilon$. When $\varepsilon=0$, the empirical miscoverage of $\Ccal_\dataset$ is $0.9\%$, below our certified upper bound of $2.3\%$. However, an average displacement of only $\varepsilon=0.05$, about $1\%$ of the extent of $\Ccal_\dataset$, already raises the worst-case miscoverage to $30.0\%$. The right panels illustrate why. Many points lie close to the boundary of $\Ccal_\dataset$, particularly in its thinner parts, so that small displacements suffice to move them outside. Our bounds capture this behavior precisely, using only the calibration points that determine $\Ccal_\dataset$. For instance, at $\varepsilon=0.05$ they certify that the worst-case miscoverage lies in $[25.9\%, 34.6\%]$, and they remain within about five percentage points of the empirical curve over the whole range of $\varepsilon$.
\medskip

\textbf{Our bounds hold with the prescribed confidence.} We conclude by verifying empirically that our bounds hold with the prescribed confidence. To this end, we draw a calibration dataset $\dataset$ of $N=1000$ points, construct $\Ccal_\dataset$, and compute our upper and lower bounds on its worst-case miscoverage over the whole range of $\varepsilon$. We then compute the empirical worst-case miscoverage on the $500{,}000$ further points, which we use as a proxy for the true worst-case miscoverage, and check whether it lies between our bounds for all values of $\varepsilon$ simultaneously. If it leaves this region at any value of $\varepsilon$, we record an error. We repeat this procedure over $200$ independent calibration datasets, keeping the score $s$ and the $500{,}000$ points fixed, and count the fraction of calibration datasets without error. Since our bounds hold simultaneously for all $\varepsilon$ with confidence $95\%$, \cref{cor:conformal} ensures that this fraction is at least $95\%$. \Cref{tab:duffing-coverage} compares this guaranteed value with the empirical one. Our bounds hold for all $200$ calibration datasets, in line with the guarantee.

\begin{table}[H]
  \centering\small
  \begin{tabular}{@{}lcc@{}}
    \toprule
     & Empirical confidence & Guaranteed confidence\\
    \midrule
    Our bounds & $100\%$ & $\ge 95\%$\\
    \bottomrule
  \end{tabular}
  \caption{Fraction of the $200$ calibration datasets for which the bounds enclose the empirical worst-case miscoverage over the whole range of $\varepsilon$, i.e., empirical confidence of the bounds.}
  \label{tab:duffing-coverage}
\end{table}

\FloatBarrier

\subsection{Scenario optimization}
\label{sec:portfolio-experiment}

We now turn to scenario optimization, and certify the probability that a decision computed from data violates its constraint when the distribution of the data shifts. We consider an investor who purchases a portfolio of $K$ funds, each of which holds a basket of $d$ stocks. The stocks have random returns $z\in\R^d$, drawn from an unknown distribution $\P$, to which we have access through a dataset $\dataset=\{z_1,\ldots,z_N\}$ of $N$ i.i.d.\ samples. Fund $j$ holds stock $l$ with weight $H_{jl}\ge0$, where $\sum_{l}H_{jl}=1$, so that the vector of returns of the funds is $r=Hz\in\R^K$, with one entry per fund. The investor chooses how many units $\theta\in\R^K$, with $\theta\ge0$, to buy of each fund, so as to minimize the cost $p^\top\theta$ of the portfolio, where $p\in\R^K$ collects the prices of the funds, while ensuring that its return $r^\top\theta$ exceeds a prescribed value $\underline r$ with high probability. Following~\eqref{eq:scenario-program}, we replace this chance constraint with one constraint for each sample, obtaining
\begin{equation}\label{eq:portfolio-program}
  \begin{aligned}
    \min_{\theta\ge0}\ \ & p^\top\theta\\
    \text{s.t.}\ \ & (Hz_i)^\top\theta\ge \underline r,\quad i=1,\ldots,N.
  \end{aligned}
\end{equation}
This is an instance of~\eqref{eq:scenario-program}, with $J(\theta)=p^\top\theta$, $g(\theta,z)=\underline r-(Hz)^\top\theta$ and $\Theta=\R^K_{\ge0}$. We denote its solution by $\theta_\dataset$.\footnote{Since the returns of the stocks are continuously distributed and no two funds hold the same basket, two different portfolios are both optimal only with probability zero. Hence, this solution is unique with probability one, as required in \cref{sec:applications}.} Note that, when $K=d$ and $H$ is the identity, the investor buys the stocks directly, and~\eqref{eq:portfolio-program} reduces to the scenario counterpart of the portfolio problem studied in~\citet{chen2024data}. As there, the returns of the stocks are independent and uniform on $[0.8,1.5]$, and $\underline r=1$, while the prices are drawn uniformly from $\{95,\ldots,105\}$. We consider $K=10$ funds investing in $d=50$ stocks, and use $N=1000$ samples (\cref{sec:portfolio-experiment-details}). In this setting, the worst-case violation probability~\eqref{eq:worst-case-violation} becomes $\sup_{\Q\in\ambiguitySet}\Pr_{z\sim\Q}\{(Hz)^\top\theta_\dataset<\underline r\}$, i.e., the largest probability that the return of the portfolio falls below $\underline r$ over all distributions in the ambiguity set, which we refer to as the worst-case \mbox{shortfall probability.}%
\medskip

We consider shifts that may move the returns of the stocks $z$ to any other $z'$, at a cost $\transportationCost(z,z')=\lVert z-z'\rVert_2$, so that the radius $\radius$ is the average change in the returns of the stocks, and the cost to violation $\costToFailure[\theta_\dataset][z]$ is the distance of $z$ from the set of stock returns for which the return of the portfolio falls below $\underline r$. \medskip

\begin{figure}[b!]
  \centering
  \input{figures/portfolio/styles}
  \begin{tikzpicture}[trim axis group left,trim axis group right]
    \begin{groupplot}[
      portfolio axes,width=.33\linewidth,height=3.6cm,scale only axis,
      group style={group size=2 by 1,horizontal sep=2.2cm},
      ymin=0,ymax=1,ytick={0,0.25,0.5,0.75,1},
      ylabel style={align=center}
    ]
      \nextgroupplot[xmin=0,xmax=0.7,xtick distance=0.1,
        xlabel={Average change in returns \(\varepsilon\)},ylabel={Shortfall\\probability},
        legend style={at={(1.21,1.06)},anchor=south,legend columns=3,
          /tikz/every even column/.append style={column sep=10pt}}]
      \addplot[draw=none,forget plot,name path=pfLow] table[x=x,y=compression_lower,col sep=comma] {figures/portfolio/data/risk_curves.csv};
      \addplot[draw=none,forget plot,name path=pfHigh] table[x=x,y=compression_upper,col sep=comma] {figures/portfolio/data/risk_curves.csv};
      \addplot[fill=portfolioCompression,fill opacity=.18,draw=none,forget plot] fill between[of=pfLow and pfHigh];
      \addplot[portfolio compression,forget plot] table[x=x,y=compression_lower,col sep=comma] {figures/portfolio/data/risk_curves.csv};
      \addplot[portfolio compression,forget plot] table[x=x,y=compression_upper,col sep=comma] {figures/portfolio/data/risk_curves.csv};
      \addplot[portfolio campi,forget plot] table[x=x,y=campi,col sep=comma] {figures/portfolio/data/risk_curves.csv};
      \addplot[portfolio population,forget plot] table[x=x,y=reference,col sep=comma] {figures/portfolio/data/risk_curves.csv};
      \addlegendimage{portfolio population}\addlegendentry{Empirical}
      \addlegendimage{area legend,draw=portfolioCompression,fill=portfolioCompression,fill opacity=.18}\addlegendentry{Our bounds}
      \addlegendimage{portfolio campi}\addlegendentry{\citet{campi2025risk}}

      \nextgroupplot[xmin=0,xmax=1.5,xtick distance=0.25,
        xlabel={Cost to violation},ylabel={Cumulative\\probability}]
      \addplot[draw=none,forget plot,name path=cdfLow] table[x=x,y=compression_lower,col sep=comma] {figures/portfolio/data/cdf.csv};
      \addplot[draw=none,forget plot,name path=cdfHigh] table[x=x,y=compression_upper,col sep=comma] {figures/portfolio/data/cdf.csv};
      \addplot[fill=portfolioCompression,fill opacity=.18,draw=none,forget plot,const plot] fill between[of=cdfLow and cdfHigh];
      \addplot[portfolio compression,const plot,forget plot] table[x=x,y=compression_lower,col sep=comma] {figures/portfolio/data/cdf.csv};
      \addplot[portfolio compression,const plot,forget plot] table[x=x,y=compression_upper,col sep=comma] {figures/portfolio/data/cdf.csv};
      \addplot[portfolio population,const plot,forget plot] table[x=x,y=reference,col sep=comma] {figures/portfolio/data/cdf.csv};

    \end{groupplot}
  \end{tikzpicture}

  \vspace{.8\baselineskip}
  \small
  \begin{tabular}{@{}lccc@{}}
    \toprule
    Radius \(\varepsilon\) & Gap of \citet{campi2025risk} & Gap of our bounds & Improvement \\
    \midrule
    {\(0.025\)} & {0.075} & {0.018} & {\(4.1\times\)} \\
    {\(0.05\)} & {0.110} & {0.022} & {\(5.1\times\)} \\
    {\(0.10\)} & {0.168} & {0.026} & {\(6.5\times\)} \\
    {\(0.20\)} & {0.262} & {0.030} & {\(8.6\times\)} \\
    \midrule
    Mean & {0.154} & {0.024} & {\(6.4\times\)} \\
    \bottomrule
  \end{tabular}
  \vspace{.6\baselineskip}
  \caption{Worst-case shortfall probability of the portfolio under distribution shift. The top left panel compares our bounds, certified through \cref{cor:scenario} from the $N=1000$ samples used to compute the portfolio, with the state-of-the-art bound of~\citet{campi2025risk} and with the empirical worst-case shortfall probability, for one draw of the samples. The top right panel shows the corresponding bounds on the cumulative distribution function of the cost to violation $\costToFailure[\theta_\dataset][z]$, from which those on the worst-case shortfall probability follow. The bottom table reports the gap between each upper bound and the empirical worst case, averaged over $200$ trials, together with the factor by which we reduce it.}
  \label{fig:portfolio-bounds}
\end{figure}

We certify the portfolio by applying \cref{cor:scenario} to the same $N=1000$ samples used to compute it, without any additional data. For the sake of comparison, we also report the state-of-the-art bound of~\citet[Theorem~5]{campi2025risk} for the out-of-distribution performance of scenario programs, which holds for all radii simultaneously and depends on a free parameter.
We evaluate this bound on a grid of $40$ values of the parameter and take the smallest, using a union bound so that the result holds with the prescribed confidence (\cref{sec:portfolio-campi-markov}).\footnote{This bound is one-sided. We assign to it the full confidence budget $\beta=0.05$, twice the budget that each side of our certificate receives, which favors their method.} Finally, we compare both with the empirical worst-case shortfall probability on $500{,}000$ further samples, which we use solely for this purpose. The top left panel of \cref{fig:portfolio-bounds} reports the worst-case shortfall probability as a function of $\radius$, for one draw of the samples. \medskip

\textbf{Our bounds are on average more than six times tighter than the state of the art.} The top left panel of \cref{fig:portfolio-bounds} shows how the worst-case shortfall probability of the portfolio grows with the average change in returns $\radius$. Our bounds tightly enclose the empirical curve over the whole range of $\radius$, while the bound of~\citet{campi2025risk} lies well above it. The bottom table quantifies this gap over $200$ independent trials. Averaged over the trials and the radii considered, our upper bound exceeds the empirical worst case by $0.024$, against $0.154$ for the bound of~\citet{campi2025risk}, i.e., our gap is $6.4$ times smaller. Moreover, the improvement grows with the radius, from a factor of $4.1$ at $\radius=0.025$ to $8.6$ at $\radius=0.20$. We ascribe this improvement to two features of our approach. First, our certificate holds simultaneously for all values of the cost to violation, whereas the bound of~\citet{campi2025risk} must be optimized over its free parameter at the price of a union bound. Second, we compute the worst-case shift exactly, whereas their bound relies on Markov's inequality, which grows linearly with $\radius$. \medskip

\textbf{Matching our certificate with held-out data requires twice as many samples.} The results presented thus far rely on \cref{cor:scenario}, which at its core is based on compression, and thus uses the same samples both to compute the portfolio and to certify it. Alternatively, one could apply our held-out method (\cref{thm:held-out}), which however requires additional held-out samples. We now quantify how many additional samples are needed to match the certificate of \cref{cor:scenario}. To this end, within each of the $200$ trials, we certify the same portfolio, at the same confidence level, using $M\in\{400,600,\ldots,1400\}$ additional samples. \Cref{fig:portfolio-test-size} reports the largest gap between the resulting bounds and the empirical curve over all values of $\radius$, as a function of the total number of samples used. The held-out method matches our certificate only with {$M=1000$} additional samples, i.e., {$2000$} in total, where its largest gap is {$0.041$} in the median, against {$0.042$} for ours. Our method thus certifies the portfolio as tightly as {$1000$} additional samples would, without collecting any. \medskip

\begin{figure}[H]
  \centering
  \input{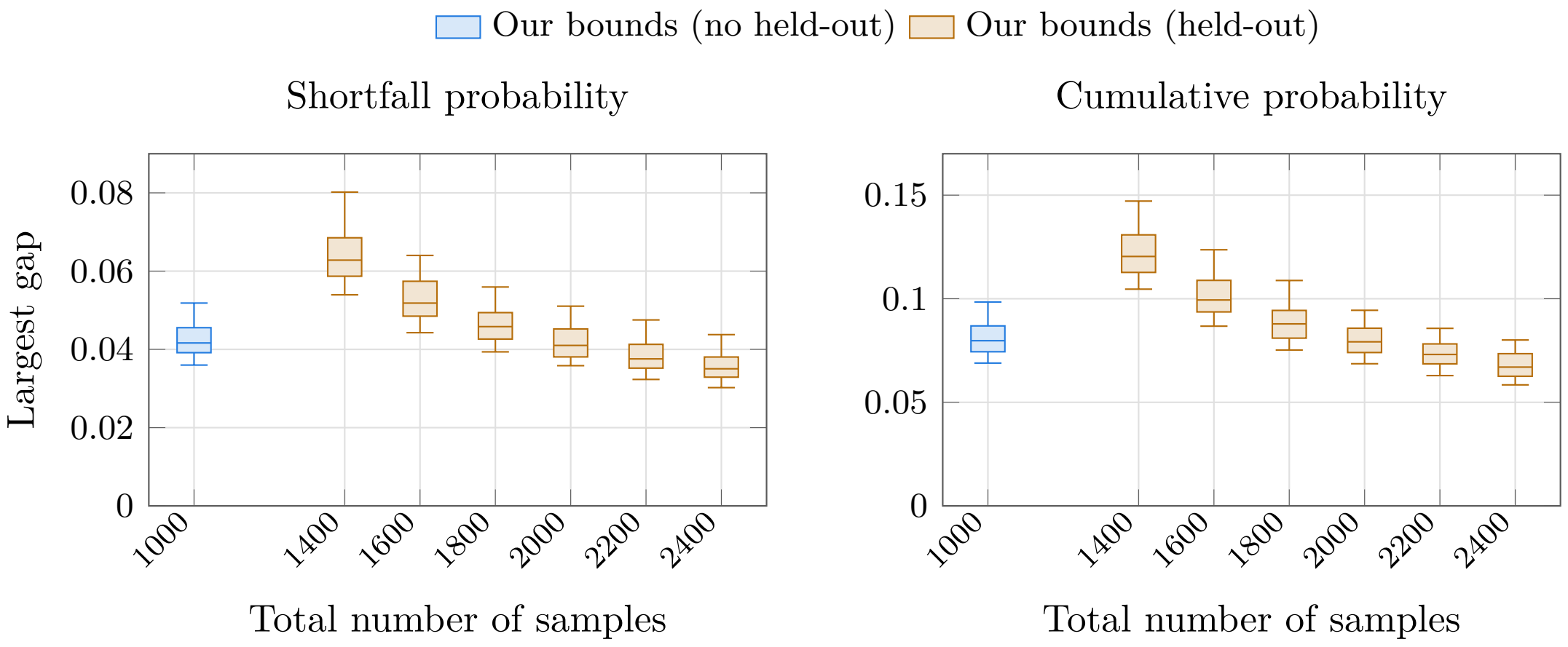}
  \begin{tikzpicture}[trim axis group left,trim axis group right]
    \begin{groupplot}[
      portfolio axes,width=.33\linewidth,height=3.2cm,scale only axis,
      group style={group size=2 by 1,horizontal sep=1.6cm},
      xmin=880,xmax=2520,ymin=0,xtick={1000,1400,1600,1800,2000,2200,2400},
      xticklabels={1000,1400,1600,1800,2000,2200,2400},
      scaled x ticks=false,xticklabel style={rotate=45,anchor=east,font=\scriptsize},
      xlabel={Total number of samples},title style={font=\small},
      boxplot/draw direction=y,boxplot/box extend=90
    ]
      \nextgroupplot[title={Shortfall probability},ymax=0.09,ylabel={Largest gap}]
      \addplot[portfolioTest,fill=portfolioTest!18,boxplot prepared={
        draw position=1400, lower whisker=0.05394293, lower quartile=0.05869400, median=0.06280664, upper quartile=0.06851844, upper whisker=0.08019228
      }] coordinates {};
      \addplot[portfolioTest,fill=portfolioTest!18,boxplot prepared={
        draw position=1600, lower whisker=0.04426719, lower quartile=0.04849092, median=0.05182974, upper quartile=0.05740672, upper whisker=0.06400789
      }] coordinates {};
      \addplot[portfolioTest,fill=portfolioTest!18,boxplot prepared={
        draw position=1800, lower whisker=0.03936372, lower quartile=0.04263044, median=0.04581470, upper quartile=0.04939529, upper whisker=0.05594294
      }] coordinates {};
      \addplot[portfolioTest,fill=portfolioTest!18,boxplot prepared={
        draw position=2000, lower whisker=0.03583449, lower quartile=0.03807207, median=0.04100878, upper quartile=0.04522626, upper whisker=0.05104603
      }] coordinates {};
      \addplot[portfolioTest,fill=portfolioTest!18,boxplot prepared={
        draw position=2200, lower whisker=0.03231715, lower quartile=0.03520554, median=0.03757180, upper quartile=0.04128502, upper whisker=0.04752449
      }] coordinates {};
      \addplot[portfolioTest,fill=portfolioTest!18,boxplot prepared={
        draw position=2400, lower whisker=0.03022725, lower quartile=0.03289870, median=0.03503961, upper quartile=0.03805054, upper whisker=0.04376980
      }] coordinates {};
      \addplot[portfolioCompression,fill=portfolioCompression!18,boxplot prepared={
        draw position=1000, lower whisker=0.03598998, lower quartile=0.03915533, median=0.04163960, upper quartile=0.04554287, upper whisker=0.05183876
      }] coordinates {};
      \nextgroupplot[title={Cumulative probability},ymax=0.17]
      \addplot[portfolioTest,fill=portfolioTest!18,boxplot prepared={
        draw position=1400, lower whisker=0.10462989, lower quartile=0.11271085, median=0.12041076, upper quartile=0.13083028, upper whisker=0.14714443
      }] coordinates {};
      \addplot[portfolioTest,fill=portfolioTest!18,boxplot prepared={
        draw position=1600, lower whisker=0.08675891, lower quartile=0.09363680, median=0.09940445, upper quartile=0.10887462, upper whisker=0.12363659
      }] coordinates {};
      \addplot[portfolioTest,fill=portfolioTest!18,boxplot prepared={
        draw position=1800, lower whisker=0.07523142, lower quartile=0.08097399, median=0.08786578, upper quartile=0.09436102, upper whisker=0.10881305
      }] coordinates {};
      \addplot[portfolioTest,fill=portfolioTest!18,boxplot prepared={
        draw position=2000, lower whisker=0.06862202, lower quartile=0.07403654, median=0.07920485, upper quartile=0.08576878, upper whisker=0.09442156
      }] coordinates {};
      \addplot[portfolioTest,fill=portfolioTest!18,boxplot prepared={
        draw position=2200, lower whisker=0.06290239, lower quartile=0.06856846, median=0.07310266, upper quartile=0.07819273, upper whisker=0.08570435
      }] coordinates {};
      \addplot[portfolioTest,fill=portfolioTest!18,boxplot prepared={
        draw position=2400, lower whisker=0.05842087, lower quartile=0.06257108, median=0.06700279, upper quartile=0.07348101, upper whisker=0.08009158
      }] coordinates {};
      \addplot[portfolioCompression,fill=portfolioCompression!18,boxplot prepared={
        draw position=1000, lower whisker=0.06893343, lower quartile=0.07440566, median=0.07974284, upper quartile=0.08688736, upper whisker=0.09840338
      }] coordinates {};
    \end{groupplot}
    \path (group c1r1.north east) -- (group c2r1.north west) coordinate[midway] (legmid);
    \coordinate (L) at ([yshift=1.05cm]legmid);
    \draw[portfolioCompression,fill=portfolioCompression!18] ([xshift=-3.8cm]L) rectangle ++(0.4cm,0.2cm);
    \node[anchor=west,font=\footnotesize,inner sep=0pt] at ([xshift=-3.3cm,yshift=0.1cm]L) {Our bounds (no held-out)};
    \draw[portfolioTest,fill=portfolioTest!18] ([xshift=0.5cm]L) rectangle ++(0.4cm,0.2cm);
    \node[anchor=west,font=\footnotesize,inner sep=0pt] at ([xshift=1cm,yshift=0.1cm]L) {Our bounds (held-out)};
  \end{tikzpicture}
  \caption{Accuracy of our bounds on the portfolio, with and without held-out data. Each box reports the largest gap between our bounds and the empirical curve, over all values of $\radius$ for the worst-case shortfall probability (left), and over all values of the cost to violation for its cumulative distribution function (right). Without held-out data, our bounds use only the $N=1000$ samples used to compute the portfolio. With held-out data, they use $M\in\{400,\ldots,1400\}$ additional samples, so that the horizontal axis reports $N+M$. Boxes show the median and interquartile range over $200$ trials, with whiskers at the 5th and 95th percentiles.}
  \label{fig:portfolio-test-size}
\end{figure}

\textbf{Our bounds are dimension free and remain tight in high dimension.} Finally, we assess the quality of our bounds as the dimension of the uncertainty grows. To this end, we keep the $K$ funds fixed and let them invest in an increasing number of stocks {$d\in\{2,5,10,20,50,100,200,500\}$}, so that the dimension of the uncertainty grows while that of the decision does not. We compare our upper bound with that of~\citet{campi2025risk} and with the bound obtained from Wasserstein distributionally robust optimization (DRO), which evaluates the worst case over a ball centered at the empirical distribution of the samples, with radius enlarged so as to contain $\P$ with high confidence~\cite{esfahani2018data}. This enlargement relies on the concentration of the empirical distribution, which scales as $N^{-1/d}$~\cite{fournier2015rate}. Refined analyses avoid this dependence~\cite{gao2023finite,azizian2023exact,yang2022wasserstein}, but involve constants that, in general, depend on the unknown $\P$, and thus do not readily yield a computable bound. \Cref{fig:synthetic-dimension} reports the three upper bounds at $\radius={0.1}$ as $d$ grows.
Remarkably, the gap between our upper bound and the empirical worst-case shortfall probability, averaged over $100$ trials for each $d$, reaches a maximum of $0.032$ at $d=2$ and, in particular, does not grow with $d$.
The bound of~\citet{campi2025risk} does not grow with $d$ either, but it remains well above ours. In contrast, the Wasserstein DRO bound equals one, and is thus uninformative, for every $d\ge{5}$.

\begin{figure}[H]
  \centering
  \input{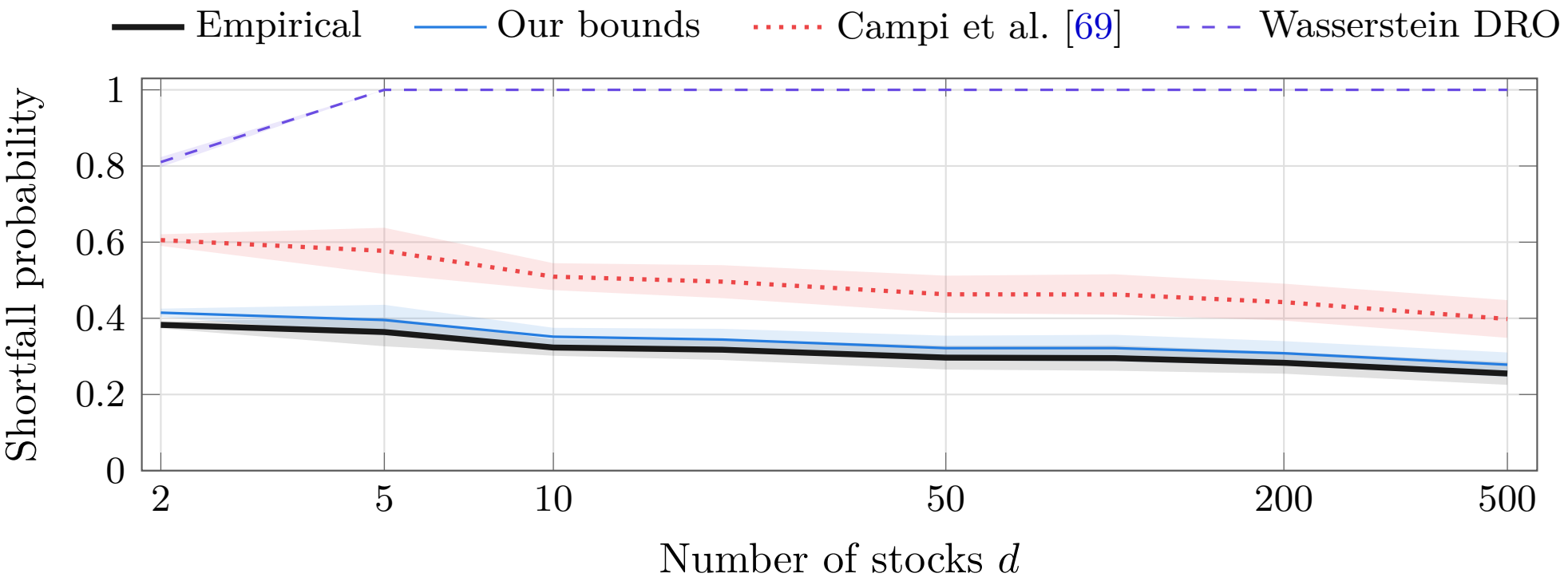}
  \begin{tikzpicture}[trim axis left,trim axis right]
    \begin{axis}[
      portfolio axes,width=.68\linewidth,height=3.25cm,scale only axis,
      xmode=log,log basis x=10,xtick={2,5,10,50,200,500},
      xticklabels={2,5,10,50,200,500},xmin=1.85,xmax=565,ymin=0,ymax=1.03,
      xlabel={Number of stocks \(d\)},ylabel={Shortfall probability},
      legend style={at={(0.5,1.04)},anchor=south,legend columns=4,
        /tikz/every even column/.append style={column sep=10pt}}
    ]
      \dimensionBand{figures/synthetic_lp/data/w1.csv}{population}{portfolioPopulation}
      \dimensionBand{figures/synthetic_lp/data/w1.csv}{compression}{portfolioCompression}
      \dimensionBand{figures/synthetic_lp/data/w1.csv}{campi}{portfolioCampi}
      \dimensionBand{figures/synthetic_lp/data/w1.csv}{inflated}{portfolioInflated}
      \dimensionCurve{figures/synthetic_lp/data/w1.csv}{population}
      \dimensionCurve{figures/synthetic_lp/data/w1.csv}{compression}
      \dimensionCurve{figures/synthetic_lp/data/w1.csv}{campi}
      \dimensionCurve{figures/synthetic_lp/data/w1.csv}{inflated}
      \addlegendimage{portfolio population}\addlegendentry{Empirical}
      \addlegendimage{portfolio compression}\addlegendentry{Our bounds}
      \addlegendimage{portfolio campi}\addlegendentry{\citet{campi2025risk}}
      \addlegendimage{portfolio inflated}\addlegendentry{Wasserstein DRO}
    \end{axis}
  \end{tikzpicture}
  \caption{Worst-case shortfall probability of the portfolio at $\radius=0.1$, as the number of stocks $d$ grows while the number of funds stays fixed. Our bounds are compared with the state-of-the-art bound of~\citet{campi2025risk}, with the Wasserstein DRO bound, and with the empirical worst-case shortfall probability. Lines show means over $100$ trials for each $d$, and shading shows one standard deviation.}
  \label{fig:synthetic-dimension}
\end{figure}

\FloatBarrier

\endgroup

\section*{Declaration of AI use}

In preparing this paper, we used Claude (Anthropic) and ChatGPT (OpenAI) as
assistants for the proofs and the numerical experiments, and to refine the
writing. We take full responsibility for the contents of this paper.

\bibliographystyle{unsrtnat}
\bibliography{references}

\begin{thebibliography}{94}
\providecommand{\natexlab}[1]{#1}
\providecommand{\url}[1]{\texttt{#1}}
\expandafter\ifx\csname urlstyle\endcsname\relax
  \providecommand{\doi}[1]{doi: #1}\else
  \providecommand{\doi}{doi: \begingroup \urlstyle{rm}\Url}\fi

\bibitem[Zhao et~al.(2020)Zhao, Pe{\~n}a~Queralta, and
  Westerlund]{zhao2020sim2real}
Wenshuai Zhao, Jorge Pe{\~n}a~Queralta, and Tomi Westerlund.
\newblock Sim-to-real transfer in deep reinforcement learning for robotics: a
  survey.
\newblock In \emph{2020 IEEE Symposium Series on Computational Intelligence
  (SSCI)}, pages 737--744. IEEE, 2020.
\newblock \doi{10.1109/SSCI47803.2020.9308468}.

\bibitem[Kumar et~al.(2021)Kumar, Fu, Pathak, and Malik]{kumar2021rma}
Ashish Kumar, Zipeng Fu, Deepak Pathak, and Jitendra Malik.
\newblock {RMA}: Rapid motor adaptation for legged robots.
\newblock In \emph{Proceedings of Robotics: Science and Systems}, 2021.
\newblock \doi{10.15607/RSS.2021.XVII.011}.

\bibitem[Hendrycks and Dietterich(2019)]{hendrycks2019benchmarking}
Dan Hendrycks and Thomas Dietterich.
\newblock Benchmarking neural network robustness to common corruptions and
  perturbations.
\newblock In \emph{International Conference on Learning Representations}, 2019.
\newblock URL \url{https://openreview.net/forum?id=HJz6tiCqYm}.

\bibitem[Szegedy et~al.(2014)Szegedy, Zaremba, Sutskever, Bruna, Erhan,
  Goodfellow, and Fergus]{szegedy2014intriguing}
Christian Szegedy, Wojciech Zaremba, Ilya Sutskever, Joan Bruna, Dumitru Erhan,
  Ian Goodfellow, and Rob Fergus.
\newblock Intriguing properties of neural networks.
\newblock In \emph{International Conference on Learning Representations}, 2014.
\newblock URL \url{https://arxiv.org/abs/1312.6199}.

\bibitem[{European Union Aviation Safety Agency}(2026)]{easa2026concept}
{European Union Aviation Safety Agency}.
\newblock {EASA} concept paper: Guidance for safety-related artificial
  intelligence applications.
\newblock Concept Paper Proposed Issue 03, European Union Aviation Safety
  Agency, June 2026.
\newblock URL
  \url{https://www.easa.europa.eu/en/document-library/general-publications/easa-artificial-intelligence-concept-paper-proposed-issue-3}.

\bibitem[Koh et~al.(2021)Koh, Sagawa, Marklund, Xie, Zhang, Balsubramani, Hu,
  Yasunaga, Phillips, Gao, Lee, David, Stavness, Guo, Earnshaw, Haque, Beery,
  Leskovec, Kundaje, Pierson, Levine, Finn, and Liang]{koh2021wilds}
Pang~Wei Koh, Shiori Sagawa, Henrik Marklund, Sang~Michael Xie, Marvin Zhang,
  Akshay Balsubramani, Weihua Hu, Michihiro Yasunaga, Richard~Lanas Phillips,
  Irena Gao, Tony Lee, Etienne David, Ian Stavness, Wei Guo, Berton Earnshaw,
  Imran Haque, Sara~M. Beery, Jure Leskovec, Anshul Kundaje, Emma Pierson,
  Sergey Levine, Chelsea Finn, and Percy Liang.
\newblock {WILDS}: A benchmark of in-the-wild distribution shifts.
\newblock In \emph{International Conference on Machine Learning}, volume 139 of
  \emph{Proceedings of Machine Learning Research}, pages 5637--5664, 2021.
\newblock URL \url{https://proceedings.mlr.press/v139/koh21a.html}.

\bibitem[Garg et~al.(2022)Garg, Balakrishnan, Lipton, Neyshabur, and
  Sedghi]{garg2022leveraging}
Saurabh Garg, Sivaraman Balakrishnan, Zachary~C. Lipton, Behnam Neyshabur, and
  Hanie Sedghi.
\newblock Leveraging unlabeled data to predict out-of-distribution performance.
\newblock In \emph{International Conference on Learning Representations}, 2022.
\newblock URL \url{https://openreview.net/forum?id=o_HsiMPYh_x}.

\bibitem[Madry et~al.(2018)Madry, Makelov, Schmidt, Tsipras, and
  Vladu]{madry2018towards}
Aleksander Madry, Aleksandar Makelov, Ludwig Schmidt, Dimitris Tsipras, and
  Adrian Vladu.
\newblock Towards deep learning models resistant to adversarial attacks.
\newblock In \emph{International Conference on Learning Representations}, 2018.
\newblock URL \url{https://openreview.net/forum?id=rJzIBfZAb}.

\bibitem[Katz et~al.(2017)Katz, Barrett, Dill, Julian, and
  Kochenderfer]{katz2017reluplex}
Guy Katz, Clark Barrett, David~L. Dill, Kyle Julian, and Mykel~J. Kochenderfer.
\newblock {Reluplex}: An efficient {SMT} solver for verifying deep neural
  networks.
\newblock In \emph{Computer Aided Verification}, volume 10426 of \emph{Lecture
  Notes in Computer Science}, pages 97--117. Springer, 2017.
\newblock \doi{10.1007/978-3-319-63387-9_5}.

\bibitem[Tibshirani et~al.(2019)Tibshirani, Barber, Cand{\`e}s, and
  Ramdas]{tibshirani2019conformal}
Ryan~J. Tibshirani, Rina~Foygel Barber, Emmanuel~J. Cand{\`e}s, and Aaditya
  Ramdas.
\newblock Conformal prediction under covariate shift.
\newblock In \emph{Advances in Neural Information Processing Systems},
  volume~32, pages 2519--2529, 2019.
\newblock URL
  \url{https://papers.nips.cc/paper_files/paper/2019/hash/8fb21ee7a2207526da55a679f0332de2-Abstract.html}.

\bibitem[Kuhn et~al.(2025)Kuhn, Shafiee, and Wiesemann]{kuhn2025dro}
Daniel Kuhn, Soroosh Shafiee, and Wolfram Wiesemann.
\newblock Distributionally robust optimization.
\newblock \emph{Acta Numerica}, 34:\penalty0 579--804, 2025.
\newblock \doi{10.1017/S0962492924000084}.

\bibitem[Sinha et~al.(2018)Sinha, Namkoong, and Duchi]{sinha2018certifying}
Aman Sinha, Hongseok Namkoong, and John Duchi.
\newblock Certifying some distributional robustness with principled adversarial
  training.
\newblock In \emph{International Conference on Learning Representations}, 2018.
\newblock URL \url{https://openreview.net/forum?id=Hk6kPgZA-}.

\bibitem[Mohajerin~Esfahani and Kuhn(2018)]{esfahani2018data}
Peyman Mohajerin~Esfahani and Daniel Kuhn.
\newblock Data-driven distributionally robust optimization using the
  {Wasserstein} metric: performance guarantees and tractable reformulations.
\newblock \emph{Mathematical Programming}, 171\penalty0 (1--2):\penalty0
  115--166, 2018.
\newblock \doi{10.1007/s10107-017-1172-1}.

\bibitem[Kuhn et~al.(2019)Kuhn, Mohajerin~Esfahani, Nguyen, and
  Shafieezadeh-Abadeh]{kuhn2019wasserstein}
Daniel Kuhn, Peyman Mohajerin~Esfahani, Viet~Anh Nguyen, and Soroosh
  Shafieezadeh-Abadeh.
\newblock {Wasserstein} distributionally robust optimization: Theory and
  applications in machine learning.
\newblock In \emph{Operations Research \& Management Science in the Age of
  Analytics}, pages 130--166. INFORMS, 2019.
\newblock \doi{10.1287/educ.2019.0198}.

\bibitem[Volpi et~al.(2018)Volpi, Namkoong, Sener, Duchi, Murino, and
  Savarese]{volpi2018generalizing}
Riccardo Volpi, Hongseok Namkoong, Ozan Sener, John Duchi, Vittorio Murino, and
  Silvio Savarese.
\newblock Generalizing to unseen domains via adversarial data augmentation.
\newblock In \emph{Advances in Neural Information Processing Systems},
  volume~31, pages 5334--5344, 2018.
\newblock URL
  \url{https://papers.nips.cc/paper_files/paper/2018/hash/1d94108e907bb8311d8802b48fd54b4a-Abstract.html}.

\bibitem[Vapnik and Chervonenkis(1971)]{vapnik1971uniform}
V.~N. Vapnik and A.~Ya. Chervonenkis.
\newblock On the uniform convergence of relative frequencies of events to their
  probabilities.
\newblock \emph{Theory of Probability \& Its Applications}, 16\penalty0
  (2):\penalty0 264--280, 1971.
\newblock \doi{10.1137/1116025}.

\bibitem[Bartlett and Mendelson(2002)]{bartlett2002rademacher}
Peter~L. Bartlett and Shahar Mendelson.
\newblock {Rademacher} and {Gaussian} complexities: Risk bounds and structural
  results.
\newblock \emph{Journal of Machine Learning Research}, 3:\penalty0 463--482,
  2002.
\newblock URL \url{https://www.jmlr.org/papers/v3/bartlett02a.html}.

\bibitem[McAllester(1998)]{mcallester1998some}
David~A. McAllester.
\newblock Some {PAC-Bayesian} theorems.
\newblock In \emph{Proceedings of the Eleventh Annual Conference on
  Computational Learning Theory}, pages 230--234. ACM, 1998.
\newblock \doi{10.1145/279943.279989}.

\bibitem[McAllester(1999)]{mcallester1999pac}
David~A. McAllester.
\newblock {PAC-Bayesian} model averaging.
\newblock In \emph{Proceedings of the Twelfth Annual Conference on
  Computational Learning Theory}, pages 164--170. ACM, 1999.
\newblock \doi{10.1145/307400.307435}.

\bibitem[Dziugaite and Roy(2017)]{dziugaite2017computing}
Gintare~Karolina Dziugaite and Daniel~M. Roy.
\newblock Computing nonvacuous generalization bounds for deep (stochastic)
  neural networks with many more parameters than training data.
\newblock In \emph{Conference on Uncertainty in Artificial Intelligence},
  volume R15 of \emph{Proceedings of Machine Learning Research}, pages
  201--210, 2017.
\newblock URL \url{https://proceedings.mlr.press/r15/dziugaite17a.html}.

\bibitem[Bousquet et~al.(2020)Bousquet, Hanneke, Moran, and
  Zhivotovskiy]{bousquet2020proper}
Olivier Bousquet, Steve Hanneke, Shay Moran, and Nikita Zhivotovskiy.
\newblock Proper learning, {Helly} number, and an optimal {SVM} bound.
\newblock In \emph{Proceedings of the Thirty-Third Conference on Learning
  Theory}, volume 125 of \emph{Proceedings of Machine Learning Research}, pages
  582--609, 2020.
\newblock URL \url{https://proceedings.mlr.press/v125/bousquet20a.html}.

\bibitem[Paccagnan et~al.(2023)Paccagnan, Campi, and Garatti]{paccagnan2023p2l}
Dario Paccagnan, Marco~C. Campi, and Simone Garatti.
\newblock The {Pick-to-Learn} algorithm: Empowering compression for tight
  generalization bounds and improved post-training performance.
\newblock In \emph{Advances in Neural Information Processing Systems},
  volume~36, pages 18165--18185, 2023.
\newblock \doi{10.52202/075280-0799}.

\bibitem[Paccagnan and Tirlea(2026)]{paccagnan2026preferent}
Dario Paccagnan and Marius Tirlea.
\newblock Preferent compression bounds are tight.
\newblock In \emph{65th IEEE Conference on Decision and Control (CDC)}, 2026.
\newblock URL \url{https://arxiv.org/abs/2609.36030}.
\newblock To appear, arXiv:2609.36030.

\bibitem[Littlestone and Warmuth(1986)]{littlestone1986relating}
Nick Littlestone and Manfred~K. Warmuth.
\newblock Relating data compression and learnability.
\newblock Technical report, University of California, Santa Cruz, June 1986.
\newblock URL \url{https://mwarmuth.bitbucket.io/pubs/T1.pdf}.

\bibitem[Campi and Garatti(2018)]{campi2018wait}
Marco~C. Campi and Simone Garatti.
\newblock Wait-and-judge scenario optimization.
\newblock \emph{Mathematical Programming}, 167\penalty0 (1):\penalty0 155--189,
  2018.
\newblock \doi{10.1007/s10107-016-1056-9}.

\bibitem[Vovk et~al.(2005)Vovk, Gammerman, and Shafer]{vovk2005algorithmic}
Vladimir Vovk, Alexander Gammerman, and Glenn Shafer.
\newblock \emph{Algorithmic Learning in a Random World}.
\newblock Springer, 2005.
\newblock \doi{10.1007/b106715}.

\bibitem[Paccagnan et~al.(2026)Paccagnan, Marks, Campi, and
  Garatti]{paccagnan2025p2lcontrol}
Dario Paccagnan, Daniel Marks, Marco~C. Campi, and Simone Garatti.
\newblock {Pick-to-Learn} for systems and control: Data-driven synthesis with
  state-of-the-art safety guarantees.
\newblock \emph{IEEE Control Systems Magazine}, 46\penalty0 (6):\penalty0
  66--94, 2026.
\newblock \doi{10.1109/MCS.2026.3733943}.

\bibitem[Marks and Paccagnan(2025)]{marks2025p2l}
Daniel Marks and Dario Paccagnan.
\newblock {Pick-to-Learn} and self-certified {Gaussian} process approximations.
\newblock In \emph{International Conference on Artificial Intelligence and
  Statistics}, volume 258 of \emph{Proceedings of Machine Learning Research},
  pages 2656--2664, 2025.
\newblock URL \url{https://proceedings.mlr.press/v258/marks25a.html}.

\bibitem[Bai et~al.(2023)Bai, He, Jiang, and Ob{\l}{\'o}j]{bai2023wasserstein}
Xingjian Bai, Guangyi He, Yifan Jiang, and Jan Ob{\l}{\'o}j.
\newblock {Wasserstein} distributional robustness of neural networks.
\newblock In \emph{Advances in Neural Information Processing Systems},
  volume~36, pages 26322--26347, 2023.
\newblock \doi{10.52202/075280-1145}.

\bibitem[Fournier and Guillin(2015)]{fournier2015rate}
Nicolas Fournier and Arnaud Guillin.
\newblock On the rate of convergence in {Wasserstein} distance of the empirical
  measure.
\newblock \emph{Probability Theory and Related Fields}, 162\penalty0
  (3--4):\penalty0 707--738, 2015.
\newblock \doi{10.1007/s00440-014-0583-7}.

\bibitem[Gao(2023)]{gao2023finite}
Rui Gao.
\newblock Finite-sample guarantees for {Wasserstein} distributionally robust
  optimization: Breaking the curse of dimensionality.
\newblock \emph{Operations Research}, 71\penalty0 (6):\penalty0 2291--2306,
  2023.
\newblock \doi{10.1287/opre.2022.2326}.

\bibitem[Azizian et~al.(2023)Azizian, Iutzeler, and Malick]{azizian2023exact}
Wa{\"i}ss Azizian, Franck Iutzeler, and J{\'e}r{\^o}me Malick.
\newblock Exact generalization guarantees for (regularized) {Wasserstein}
  distributionally robust models.
\newblock In \emph{Advances in Neural Information Processing Systems},
  volume~36, pages 14584--14596, 2023.
\newblock \doi{10.52202/075280-0641}.

\bibitem[Le and Malick(2025)]{le2025universal}
Tam Le and J{\'e}r{\^o}me Malick.
\newblock Universal generalization guarantees for {Wasserstein}
  distributionally robust models.
\newblock In \emph{International Conference on Learning Representations}, 2025.
\newblock URL \url{https://openreview.net/forum?id=0h6v4SpLCY}.

\bibitem[Yang and Gao(2022)]{yang2022wasserstein}
Zhen Yang and Rui Gao.
\newblock {Wasserstein} regularization for 0-1 loss.
\newblock Optimization Online preprint, 2022.
\newblock URL
  \url{https://optimization-online.org/2022/10/wasserstein-regularization-for-0-1-loss/}.

\bibitem[Shorack and Wellner(2009)]{shorack-wellner1986}
Galen~R. Shorack and Jon~A. Wellner.
\newblock \emph{Empirical Processes with Applications to Statistics}.
\newblock Society for Industrial and Applied Mathematics, 2009.
\newblock \doi{10.1137/1.9780898719017}.

\bibitem[Tjeng et~al.(2019)Tjeng, Xiao, and Tedrake]{tjeng2019evaluating}
Vincent Tjeng, Kai Xiao, and Russ Tedrake.
\newblock Evaluating robustness of neural networks with mixed integer
  programming.
\newblock In \emph{International Conference on Learning Representations}, 2019.
\newblock URL \url{https://openreview.net/forum?id=HyGIdiRqtm}.

\bibitem[Recht et~al.(2019)Recht, Roelofs, Schmidt, and
  Shankar]{recht2019imagenet}
Benjamin Recht, Rebecca Roelofs, Ludwig Schmidt, and Vaishaal Shankar.
\newblock Do {ImageNet} classifiers generalize to {ImageNet}?
\newblock In \emph{International Conference on Machine Learning}, volume~97 of
  \emph{Proceedings of Machine Learning Research}, pages 5389--5400, 2019.
\newblock URL \url{https://proceedings.mlr.press/v97/recht19a.html}.

\bibitem[Taori et~al.(2020)Taori, Dave, Shankar, Carlini, Recht, and
  Schmidt]{taori2020measuring}
Rohan Taori, Achal Dave, Vaishaal Shankar, Nicholas Carlini, Benjamin Recht,
  and Ludwig Schmidt.
\newblock Measuring robustness to natural distribution shifts in image
  classification.
\newblock In \emph{Advances in Neural Information Processing Systems},
  volume~33, pages 18583--18599, 2020.
\newblock URL
  \url{https://papers.nips.cc/paper_files/paper/2020/hash/d8330f857a17c53d217014ee776bfd50-Abstract.html}.

\bibitem[Croce et~al.(2021)Croce, Andriushchenko, Sehwag, Debenedetti,
  Flammarion, Chiang, Mittal, and Hein]{croce2021robustbench}
Francesco Croce, Maksym Andriushchenko, Vikash Sehwag, Edoardo Debenedetti,
  Nicolas Flammarion, Mung Chiang, Prateek Mittal, and Matthias Hein.
\newblock {RobustBench}: A standardized adversarial robustness benchmark.
\newblock In \emph{Proceedings of the Neural Information Processing Systems
  Track on Datasets and Benchmarks}, volume~1, 2021.
\newblock URL
  \url{https://datasets-benchmarks-proceedings.neurips.cc/paper_files/paper/2021/hash/a3c65c2974270fd093ee8a9bf8ae7d0b-Abstract-round2.html}.

\bibitem[Rosenfeld and Garg(2023)]{rosenfeld2023almost}
Elan Rosenfeld and Saurabh Garg.
\newblock {(Almost) Provable} error bounds under distribution shift via
  disagreement discrepancy.
\newblock In \emph{Advances in Neural Information Processing Systems},
  volume~36, pages 28761--28784, 2023.
\newblock \doi{10.52202/075280-1252}.

\bibitem[Ben-Tal et~al.(2013)Ben-Tal, den Hertog, De~Waegenaere, Melenberg, and
  Rennen]{bental2013robust}
Aharon Ben-Tal, Dick den Hertog, Anja De~Waegenaere, Bertrand Melenberg, and
  Gijs Rennen.
\newblock Robust solutions of optimization problems affected by uncertain
  probabilities.
\newblock \emph{Management Science}, 59\penalty0 (2):\penalty0 341--357, 2013.
\newblock \doi{10.1287/mnsc.1120.1641}.

\bibitem[Blanchet and Murthy(2019)]{blanchet2019quantifying}
Jose Blanchet and Karthyek Murthy.
\newblock Quantifying distributional model risk via optimal transport.
\newblock \emph{Mathematics of Operations Research}, 44\penalty0 (2):\penalty0
  565--600, 2019.
\newblock \doi{10.1287/moor.2018.0936}.

\bibitem[Gao and Kleywegt(2023)]{gao2023distributionally}
Rui Gao and Anton Kleywegt.
\newblock Distributionally robust stochastic optimization with {Wasserstein}
  distance.
\newblock \emph{Mathematics of Operations Research}, 48\penalty0 (2):\penalty0
  603--655, 2023.
\newblock \doi{10.1287/moor.2022.1275}.

\bibitem[Zhang et~al.(2025)Zhang, Yang, and Gao]{zhang-yang-gao}
Luhao Zhang, Jincheng Yang, and Rui Gao.
\newblock A short and general duality proof for {Wasserstein} distributionally
  robust optimization.
\newblock \emph{Operations Research}, 73\penalty0 (4):\penalty0 2146--2155,
  2025.
\newblock \doi{10.1287/opre.2023.0135}.

\bibitem[Huang et~al.(2020)Huang, Kroening, Ruan, Sharp, Sun, Thamo, Wu, and
  Yi]{huang2020survey}
Xiaowei Huang, Daniel Kroening, Wenjie Ruan, James Sharp, Youcheng Sun, Emese
  Thamo, Min Wu, and Xinping Yi.
\newblock A survey of safety and trustworthiness of deep neural networks:
  Verification, testing, adversarial attack and defence, and interpretability.
\newblock \emph{Computer Science Review}, 37:\penalty0 100270, 2020.
\newblock \doi{10.1016/j.cosrev.2020.100270}.

\bibitem[Liu et~al.(2021)Liu, Arnon, Lazarus, Strong, Barrett, and
  Kochenderfer]{liu2021algorithms}
Changliu Liu, Tomer Arnon, Christopher Lazarus, Christopher Strong, Clark
  Barrett, and Mykel~J. Kochenderfer.
\newblock Algorithms for verifying deep neural networks.
\newblock \emph{Foundations and Trends in Optimization}, 4\penalty0
  (3--4):\penalty0 244--404, 2021.
\newblock \doi{10.1561/2400000035}.

\bibitem[Balunovi{\'c} et~al.(2019)Balunovi{\'c}, Baader, Singh, Gehr, and
  Vechev]{balunovic2019certifying}
Mislav Balunovi{\'c}, Maximilian Baader, Gagandeep Singh, Timon Gehr, and
  Martin Vechev.
\newblock Certifying geometric robustness of neural networks.
\newblock In \emph{Advances in Neural Information Processing Systems},
  volume~32, pages 15234--15244, 2019.
\newblock URL
  \url{https://proceedings.neurips.cc/paper/2019/hash/f7fa6aca028e7ff4ef62d75ed025fe76-Abstract.html}.

\bibitem[Batten et~al.(2024)Batten, Zheng, De~Palma, Kouvaros, and
  Lomuscio]{batten2024verification}
Ben Batten, Yang Zheng, Alessandro De~Palma, Panagiotis Kouvaros, and Alessio
  Lomuscio.
\newblock Verification of geometric robustness of neural networks via piecewise
  linear approximation and {Lipschitz} optimisation.
\newblock In \emph{ECAI 2024}, volume 392 of \emph{Frontiers in Artificial
  Intelligence and Applications}, pages 2362--2369, 2024.
\newblock \doi{10.3233/FAIA240761}.

\bibitem[Lomuscio and Maganti(2017)]{lomuscio2017approach}
Alessio Lomuscio and Lalit Maganti.
\newblock An approach to reachability analysis for feed-forward {ReLU} neural
  networks.
\newblock \emph{arXiv preprint arXiv:1706.07351}, 2017.
\newblock URL \url{https://arxiv.org/abs/1706.07351}.

\bibitem[Botoeva et~al.(2020)Botoeva, Kouvaros, Kronqvist, Lomuscio, and
  Misener]{botoeva2020efficient}
Elena Botoeva, Panagiotis Kouvaros, Jan Kronqvist, Alessio Lomuscio, and Ruth
  Misener.
\newblock Efficient verification of {ReLU}-based neural networks via dependency
  analysis.
\newblock In \emph{Proceedings of the AAAI Conference on Artificial
  Intelligence}, volume~34, pages 3291--3299, 2020.
\newblock \doi{10.1609/aaai.v34i04.5729}.

\bibitem[Bunel et~al.(2020)Bunel, Lu, Turkaslan, Torr, Kohli, and
  Kumar]{bunel2020branch}
Rudy Bunel, Jingyue Lu, Ilker Turkaslan, Philip H.~S. Torr, Pushmeet Kohli, and
  M.~Pawan Kumar.
\newblock Branch and bound for piecewise linear neural network verification.
\newblock \emph{Journal of Machine Learning Research}, 21\penalty0
  (42):\penalty0 1--39, 2020.
\newblock URL \url{https://jmlr.org/papers/v21/19-468.html}.

\bibitem[Henriksen and Lomuscio(2021)]{henriksen2021deepsplit}
Patrick Henriksen and Alessio Lomuscio.
\newblock {DEEPSPLIT}: An efficient splitting method for neural network
  verification via indirect effect analysis.
\newblock In \emph{Proceedings of the Thirtieth International Joint Conference
  on Artificial Intelligence}, pages 2549--2555, 2021.
\newblock \doi{10.24963/ijcai.2021/351}.

\bibitem[Zhang et~al.(2018)Zhang, Weng, Chen, Hsieh, and
  Daniel]{zhang2018efficient}
Huan Zhang, Tsui-Wei Weng, Pin-Yu Chen, Cho-Jui Hsieh, and Luca Daniel.
\newblock Efficient neural network robustness certification with general
  activation functions.
\newblock In \emph{Advances in Neural Information Processing Systems},
  volume~31, pages 4939--4948, 2018.
\newblock URL
  \url{https://papers.nips.cc/paper_files/paper/2018/hash/d04863f100d59b3eb688a11f95b0ae60-Abstract.html}.

\bibitem[Xu et~al.(2021)Xu, Zhang, Wang, Wang, Jana, Lin, and
  Hsieh]{xu2021fast}
Kaidi Xu, Huan Zhang, Shiqi Wang, Yihan Wang, Suman Jana, Xue Lin, and Cho-Jui
  Hsieh.
\newblock {Fast and Complete}: Enabling complete neural network verification
  with rapid and massively parallel incomplete verifiers.
\newblock In \emph{International Conference on Learning Representations}, 2021.
\newblock URL \url{https://openreview.net/forum?id=nVZtXBI6LNn}.

\bibitem[Wang et~al.(2021)Wang, Zhang, Xu, Lin, Jana, Hsieh, and
  Kolter]{wang2021beta}
Shiqi Wang, Huan Zhang, Kaidi Xu, Xue Lin, Suman Jana, Cho-Jui Hsieh, and
  J.~Zico Kolter.
\newblock {Beta-CROWN}: Efficient bound propagation with per-neuron split
  constraints for neural network robustness verification.
\newblock In \emph{Advances in Neural Information Processing Systems},
  volume~34, pages 29909--29921, 2021.
\newblock URL
  \url{https://proceedings.neurips.cc/paper_files/paper/2021/hash/fac7fead96dafceaf80c1daffeae82a4-Abstract.html}.

\bibitem[Ladner et~al.(2026)Ladner, Kaulen, Bak, Girard-Satabin, Johnson,
  Manino, Nguyen, Wooding, and Wu]{ladner2026vnncomp}
Tobias Ladner, Konstantin Kaulen, Stanley Bak, Julien Girard-Satabin, Taylor~T.
  Johnson, Edoardo Manino, ThanhVu~H. Nguyen, Ben Wooding, and Haoze Wu.
\newblock The 7th {International Verification of Neural Networks Competition}
  ({VNN-COMP} 2026): Summary and results.
\newblock \emph{arXiv preprint arXiv:2611.24114}, 2026.
\newblock URL \url{https://arxiv.org/abs/2611.24114}.

\bibitem[Croce and Hein(2020)]{croce2020reliable}
Francesco Croce and Matthias Hein.
\newblock Reliable evaluation of adversarial robustness with an ensemble of
  diverse parameter-free attacks.
\newblock In \emph{International Conference on Machine Learning}, volume 119 of
  \emph{Proceedings of Machine Learning Research}, pages 2206--2216, 2020.
\newblock URL \url{https://proceedings.mlr.press/v119/croce20b.html}.

\bibitem[Yin et~al.(2019)Yin, Ramchandran, and Bartlett]{yin2019rademacher}
Dong Yin, Kannan Ramchandran, and Peter Bartlett.
\newblock Rademacher complexity for adversarially robust generalization.
\newblock In \emph{International Conference on Machine Learning}, volume~97 of
  \emph{Proceedings of Machine Learning Research}, pages 7085--7094, 2019.
\newblock URL \url{https://proceedings.mlr.press/v97/yin19b.html}.

\bibitem[Mustafa et~al.(2024)Mustafa, Liznerski, Ledent, Wagner, Wang, and
  Kloft]{mustafa2024nonvacuous}
Waleed Mustafa, Philipp Liznerski, Antoine Ledent, Dennis Wagner, Puyu Wang,
  and Marius Kloft.
\newblock Non-vacuous generalization bounds for adversarial risk in stochastic
  neural networks.
\newblock In \emph{International Conference on Artificial Intelligence and
  Statistics}, volume 238 of \emph{Proceedings of Machine Learning Research},
  pages 4528--4536, 2024.
\newblock URL \url{https://proceedings.mlr.press/v238/mustafa24a.html}.

\bibitem[Weber et~al.(2022)Weber, Li, Wang, Zhao, Li, and
  Zhang]{weber2022certifying}
Maurice~G. Weber, Linyi Li, Boxin Wang, Zhikuan Zhao, Bo~Li, and Ce~Zhang.
\newblock Certifying out-of-domain generalization for blackbox functions.
\newblock In \emph{International Conference on Machine Learning}, volume 162 of
  \emph{Proceedings of Machine Learning Research}, pages 23527--23548, 2022.
\newblock URL \url{https://proceedings.mlr.press/v162/weber22a.html}.

\bibitem[Kumar et~al.(2023)Kumar, Levine, Goldstein, and
  Feizi]{kumar2023provable}
Aounon Kumar, Alexander Levine, Tom Goldstein, and Soheil Feizi.
\newblock Provable robustness against {Wasserstein} distribution shifts via
  input randomization.
\newblock In \emph{International Conference on Learning Representations}, 2023.
\newblock URL \url{https://openreview.net/forum?id=HJFVrpCaGE}.

\bibitem[Floyd and Warmuth(1995)]{floyd1995sample}
Sally Floyd and Manfred Warmuth.
\newblock Sample compression, learnability, and the {Vapnik-Chervonenkis}
  dimension.
\newblock \emph{Machine Learning}, 21\penalty0 (3):\penalty0 269--304, 1995.
\newblock \doi{10.1007/BF00993593}.

\bibitem[Campi and Garatti(2023)]{campi2023compression}
Marco~C. Campi and Simone Garatti.
\newblock Compression, generalization and learning.
\newblock \emph{Journal of Machine Learning Research}, 24\penalty0
  (339):\penalty0 1--74, 2023.
\newblock URL \url{https://jmlr.org/papers/v24/22-0605.html}.

\bibitem[Erdo{\u{g}}an and Iyengar(2006)]{erdogan2006ambiguous}
E.~Erdo{\u{g}}an and G.~Iyengar.
\newblock Ambiguous chance constrained problems and robust optimization.
\newblock \emph{Mathematical Programming}, 107\penalty0 (1--2):\penalty0
  37--61, 2006.
\newblock \doi{10.1007/s10107-005-0678-0}.

\bibitem[Tseng et~al.(2016)Tseng, Bitar, and Tang]{tseng2016random}
Shih-Hao Tseng, Eilyan Bitar, and Ao~Tang.
\newblock Random convex approximations of ambiguous chance constrained
  programs.
\newblock In \emph{55th IEEE Conference on Decision and Control (CDC)}, pages
  6210--6215, 2016.
\newblock \doi{10.1109/CDC.2016.7799224}.

\bibitem[Yan et~al.(2022)Yan, Parise, and Bitar]{yan2022data}
Shuhao Yan, Francesca Parise, and Eilyan Bitar.
\newblock Data-driven approximations of chance constrained programs in
  nonstationary environments.
\newblock \emph{IEEE Control Systems Letters}, 6:\penalty0 2671--2676, 2022.
\newblock \doi{10.1109/LCSYS.2022.3174132}.

\bibitem[Jiang and Guan(2016)]{jiang2016data}
Ruiwei Jiang and Yongpei Guan.
\newblock Data-driven chance constrained stochastic program.
\newblock \emph{Mathematical Programming}, 158\penalty0 (1--2):\penalty0
  291--327, 2016.
\newblock \doi{10.1007/s10107-015-0929-7}.

\bibitem[Heinlein et~al.(2025)Heinlein, Alamo, and Lucia]{heinlein2025risk}
Moritz Heinlein, Teodoro Alamo, and Sergio Lucia.
\newblock On the risk levels of distributionally robust chance constrained
  problems.
\newblock In \emph{64th IEEE Conference on Decision and Control (CDC)}, pages
  3577--3582, 2025.
\newblock \doi{10.1109/CDC57313.2025.11312341}.

\bibitem[Campi et~al.(2025)Campi, Car{\`e}, Crespo, Garatti, and
  Ramponi]{campi2025risk}
Marco~C. Campi, Algo Car{\`e}, Luis~G. Crespo, Simone Garatti, and Federico~A.
  Ramponi.
\newblock Risk analysis and design against adversarial actions.
\newblock \emph{arXiv preprint arXiv:2505.01130}, 2025.
\newblock URL \url{https://arxiv.org/abs/2505.01130}.

\bibitem[Barber et~al.(2023)Barber, Cand{\`e}s, Ramdas, and
  Tibshirani]{barber2023conformal}
Rina~Foygel Barber, Emmanuel~J. Cand{\`e}s, Aaditya Ramdas, and Ryan~J.
  Tibshirani.
\newblock Conformal prediction beyond exchangeability.
\newblock \emph{The Annals of Statistics}, 51\penalty0 (2):\penalty0 816--845,
  2023.
\newblock \doi{10.1214/23-AOS2276}.

\bibitem[Correia and Louizos(2025)]{correia2025nonexchangeable}
Alvaro H.~C. Correia and Christos Louizos.
\newblock Non-exchangeable conformal prediction with optimal transport:
  Tackling distribution shift with unlabeled data.
\newblock In \emph{Advances in Neural Information Processing Systems},
  volume~38, pages 175380--175416, 2025.
\newblock \doi{10.52202/085713-5278}.

\bibitem[Cauchois et~al.(2024)Cauchois, Gupta, Ali, and
  Duchi]{cauchois2024robust}
Maxime Cauchois, Suyash Gupta, Alnur Ali, and John~C. Duchi.
\newblock Robust validation: Confident predictions even when distributions
  shift.
\newblock \emph{Journal of the American Statistical Association}, 119\penalty0
  (548):\penalty0 3033--3044, 2024.
\newblock \doi{10.1080/01621459.2023.2298037}.

\bibitem[Aolaritei et~al.(2025)Aolaritei, Zhu, Wang, Jordan, and
  Marzouk]{aolaritei2025conformal}
Liviu Aolaritei, Julie Zhu, Oliver Wang, Michael~I. Jordan, and Youssef
  Marzouk.
\newblock Conformal prediction under {L{\'e}vy--Prokhorov} distribution shifts:
  Robustness to local and global perturbations.
\newblock In \emph{Advances in Neural Information Processing Systems},
  volume~38, pages 71172--71201, 2025.
\newblock \doi{10.52202/085713-2142}.

\bibitem[Gendler et~al.(2022)Gendler, Weng, Daniel, and
  Romano]{gendler2022adversarially}
Asaf Gendler, Tsui-Wei Weng, Luca Daniel, and Yaniv Romano.
\newblock Adversarially robust conformal prediction.
\newblock In \emph{International Conference on Learning Representations}, 2022.
\newblock URL \url{https://openreview.net/forum?id=9L1BsI4wP1H}.

\bibitem[Yan et~al.(2024)Yan, Romano, and Weng]{yan2024provably}
Ge~Yan, Yaniv Romano, and Tsui-Wei Weng.
\newblock Provably robust conformal prediction with improved efficiency.
\newblock In \emph{International Conference on Learning Representations}, 2024.
\newblock URL \url{https://openreview.net/forum?id=BWAhEjXjeG}.

\bibitem[Jeary et~al.(2024)Jeary, Kuipers, Hosseini, and
  Paoletti]{jeary2024verifiably}
Linus Jeary, Tom Kuipers, Mehran Hosseini, and Nicola Paoletti.
\newblock Verifiably robust conformal prediction.
\newblock In \emph{Advances in Neural Information Processing Systems},
  volume~37, pages 4295--4314, 2024.
\newblock \doi{10.52202/079017-0140}.

\bibitem[Cortes and Vapnik(1995)]{cortes1995support}
Corinna Cortes and Vladimir Vapnik.
\newblock Support-vector networks.
\newblock \emph{Machine Learning}, 20\penalty0 (3):\penalty0 273--297, 1995.
\newblock \doi{10.1007/BF00994018}.

\bibitem[Margellos et~al.(2015)Margellos, Prandini, and
  Lygeros]{margellos2015connection}
Kostas Margellos, Maria Prandini, and John Lygeros.
\newblock On the connection between compression learning and scenario based
  single-stage and cascading optimization problems.
\newblock \emph{IEEE Transactions on Automatic Control}, 60\penalty0
  (10):\penalty0 2716--2721, 2015.
\newblock \doi{10.1109/TAC.2015.2394874}.

\bibitem[Chen et~al.(2024)Chen, Kuhn, and Wiesemann]{chen2024data}
Zhi Chen, Daniel Kuhn, and Wolfram Wiesemann.
\newblock Technical note---data-driven chance constrained programs over
  {Wasserstein} balls.
\newblock \emph{Operations Research}, 72\penalty0 (1):\penalty0 410--424, 2024.
\newblock \doi{10.1287/opre.2022.2330}.

\bibitem[Vovk et~al.(1999)Vovk, Gammerman, and Saunders]{vovk1999machine}
Vladimir Vovk, Alexander Gammerman, and Craig Saunders.
\newblock Machine-learning applications of algorithmic randomness.
\newblock In \emph{International Conference on Machine Learning}, pages
  444--453. Morgan Kaufmann, 1999.
\newblock URL \url{https://dl.acm.org/doi/10.5555/645528.657641}.

\bibitem[Angelopoulos and Bates(2023)]{angelopoulos2023conformal}
Anastasios~N. Angelopoulos and Stephen Bates.
\newblock Conformal prediction: A gentle introduction.
\newblock \emph{Foundations and Trends in Machine Learning}, 16\penalty0
  (4):\penalty0 494--591, 2023.
\newblock \doi{10.1561/2200000101}.

\bibitem[Vovk(2013)]{vovk2013conditional}
Vladimir Vovk.
\newblock Conditional validity of inductive conformal predictors.
\newblock \emph{Machine Learning}, 92\penalty0 (2--3):\penalty0 349--376, 2013.
\newblock \doi{10.1007/s10994-013-5355-6}.

\bibitem[Lei et~al.(2018)Lei, G'Sell, Rinaldo, Tibshirani, and
  Wasserman]{lei2018distribution}
Jing Lei, Max G'Sell, Alessandro Rinaldo, Ryan~J. Tibshirani, and Larry
  Wasserman.
\newblock Distribution-free predictive inference for regression.
\newblock \emph{Journal of the American Statistical Association}, 113\penalty0
  (523):\penalty0 1094--1111, 2018.
\newblock \doi{10.1080/01621459.2017.1307116}.

\bibitem[Modas et~al.(2022)Modas, Rade, Ortiz-Jim{\'e}nez, Moosavi-Dezfooli,
  and Frossard]{modas2022prime}
Apostolos Modas, Rahul Rade, Guillermo Ortiz-Jim{\'e}nez, Seyed-Mohsen
  Moosavi-Dezfooli, and Pascal Frossard.
\newblock {PRIME}: A few primitives can boost robustness to common corruptions.
\newblock In \emph{Computer Vision -- {ECCV} 2022}, volume 13685 of
  \emph{Lecture Notes in Computer Science}, pages 623--640. Springer, 2022.
\newblock \doi{10.1007/978-3-031-19806-9_36}.

\bibitem[Tebjou et~al.(2023)Tebjou, Frehse, and Chamroukhi]{tebjou23a}
Abdelmouaiz Tebjou, Goran Frehse, and Fa{\"\i}cel Chamroukhi.
\newblock Data-driven reachability using {Christoffel} functions and conformal
  prediction.
\newblock In \emph{Proceedings of the Twelfth Symposium on Conformal and
  Probabilistic Prediction with Applications}, volume 204 of \emph{Proceedings
  of Machine Learning Research}, pages 194--213, 2023.
\newblock URL \url{https://proceedings.mlr.press/v204/tebjou23a.html}.

\bibitem[Bertsekas and Shreve(1978)]{bertsekas1978stochastic}
Dimitri~P. Bertsekas and Steven~E. Shreve.
\newblock \emph{Stochastic Optimal Control: The Discrete-Time Case}.
\newblock Academic Press, 1978.
\newblock URL \url{https://www.mit.edu/~dimitrib/soc.html}.

\bibitem[Wald and Wolfowitz(1939)]{wald1939confidence}
Abraham Wald and Jacob Wolfowitz.
\newblock Confidence limits for continuous distribution functions.
\newblock \emph{The Annals of Mathematical Statistics}, 10\penalty0
  (2):\penalty0 105--118, 1939.
\newblock \doi{10.1214/aoms/1177732209}.

\bibitem[van~der Vaart(1998)]{vandervaart1998asymptotic}
A.~W. van~der Vaart.
\newblock \emph{Asymptotic Statistics}, volume~3 of \emph{Cambridge Series in
  Statistical and Probabilistic Mathematics}.
\newblock Cambridge University Press, 1998.
\newblock \doi{10.1017/CBO9780511802256}.

\bibitem[Durrett(2019)]{durrett2019probability}
Rick Durrett.
\newblock \emph{Probability: Theory and Examples}, volume~49 of \emph{Cambridge
  Series in Statistical and Probabilistic Mathematics}.
\newblock Cambridge University Press, 5th edition, 2019.
\newblock \doi{10.1017/9781108591034}.

\bibitem[Hoeffding(1963)]{hoeffding1963probability}
Wassily Hoeffding.
\newblock Probability inequalities for sums of bounded random variables.
\newblock \emph{Journal of the American Statistical Association}, 58\penalty0
  (301):\penalty0 13--30, 1963.
\newblock \doi{10.1080/01621459.1963.10500830}.

\bibitem[Hu et~al.(2018)Hu, Niu, Sato, and Sugiyama]{hu2018does}
Weihua Hu, Gang Niu, Issei Sato, and Masashi Sugiyama.
\newblock Does distributionally robust supervised learning give robust
  classifiers?
\newblock In \emph{International Conference on Machine Learning}, volume~80 of
  \emph{Proceedings of Machine Learning Research}, pages 2029--2037, 2018.
\newblock URL \url{https://proceedings.mlr.press/v80/hu18a.html}.

\bibitem[Devonport et~al.(2021)Devonport, Yang, El~Ghaoui, and
  Arcak]{devonport2021christoffel}
Alex Devonport, Forest Yang, Laurent El~Ghaoui, and Murat Arcak.
\newblock Data-driven reachability analysis with {Christoffel} functions.
\newblock In \emph{60th IEEE Conference on Decision and Control (CDC)}, pages
  5067--5072, 2021.
\newblock \doi{10.1109/CDC45484.2021.9682860}.

\bibitem[Fournier(2023)]{fournier2023explicit}
Nicolas Fournier.
\newblock Convergence of the empirical measure in expected {Wasserstein}
  distance: Non-asymptotic explicit bounds in {$\mathbb{R}^d$}.
\newblock \emph{ESAIM: Probability and Statistics}, 27:\penalty0 749--775,
  2023.
\newblock \doi{10.1051/ps/2023011}.

\bibitem[McDiarmid(1989)]{mcdiarmid1989bounded}
Colin McDiarmid.
\newblock On the method of bounded differences.
\newblock In \emph{Surveys in Combinatorics, 1989}, pages 148--188. Cambridge
  University Press, 1989.
\newblock \doi{10.1017/CBO9781107359949.008}.

\end{thebibliography}

\newpage
\appendix
\section{Proofs}

\subsection{Preliminary technical results}
\label{app:preliminaries}

\subsubsection{Setting and notation}
\label{app:setting}
We recall the setting used throughout the proofs. The sample space
$\sampleSpace$ is Polish, $\P$ is a Borel probability measure on
$\sampleSpace$, and
$\transportationCost:\sampleSpace\times\sampleSpace\to[0,+\infty]$
is a lower semicontinuous transportation cost satisfying
$\transportationCost(\sample,\sample)=0$ for every
$\sample\in\sampleSpace$.
We use the conventions $\inf\varnothing=+\infty$ and
$\lambda(+\infty)=+\infty$, including
when $\lambda=0$. Thus $\positivePart{1-0u}=\ind\{u<+\infty\}$
for $u\in[0,+\infty]$. For a nondecreasing function
$F:[0,+\infty)\to[0,1]$, we define the integral expression at
$\lambda=0$ by its limit as $\lambda\downarrow0$:
\[
  \left.\lambda\int_0^{1/\lambda}F(t)\,\dd t\right|_{\lambda=0}
  \coloneqq\lim_{\lambda\downarrow0}\lambda\int_0^{1/\lambda}F(t)\,\dd t
  =\lim_{t\to\infty}F(t).
\]
Both limits exist because $F$ is nondecreasing and bounded, and they
agree because $\lambda\int_0^{1/\lambda}F(t)\,\dd t$ is the average of
$F$ over $[0,1/\lambda]$.

\subsubsection{Well-posedness of $b(k;N,\beta)$}
\label{app:well-posedness}
The coefficients $b(k;N,\beta)$ defined in~\eqref{eq:boundary} coincide
with the quantities $\varepsilon_k$
in~\citet[Eq.~(1)]{campi2023compression}, with $\beta$ in place of their
confidence parameter $\delta$. The next lemma recalls from~\citet{campi2023compression} their properties.

\begin{lemma}[Existence, uniqueness, and monotonicity]
\label{lem:boundary-well-posed}
  Let $N\ge1$ and $\beta\in(0,1)$. For every $k=0,\ldots,N-1$,
  equation~\eqref{eq:boundary} admits a unique solution
  $b(k;N,\beta)\in(0,1)$. Moreover, the coefficients are strictly
  increasing in $k$.
\end{lemma}
\begin{proof}
  Existence and uniqueness are established
  in~\citet[Section~2]{campi2023compression}; see the discussion preceding
  Eq.~(1) therein. That the coefficients are increasing in $k$ is noted
  in~\citet[Remark~23]{campi2023compression}, and the strict inequality
  $b(k;N,\beta)<b(k+1;N,\beta)$ is proved
  in~\citet[Section~4.2, Footnote~3]{paccagnan2026preferent} for
  $k\le N-2$ (for $k=N-1$, it holds by definition, since
  $b(N;N,\beta)=1$).
\end{proof}

\subsubsection{Measurability}
\label{app:measurability}
The hypothesis space $\hypothesisSpace$ is standard Borel and the binary
loss $\lossFunction$ is jointly Borel measurable. These assumptions do
not, however, ensure Borel measurability of the map
$(\hypothesis,\sample)\mapsto\costToFailure$.
We therefore use universal measurability, established
below, and evaluate probabilities and expectations in the completion
of the relevant Borel probability
measure~\citep[Sections~7.6.2 and~7.7]{bertsekas1978stochastic}.

\begin{lemma}[Measurability of the cost to failure]
\label{lem:risk-profile-measurability}
  The following properties hold:
  \begin{enumerate}[leftmargin=*]
  \item The map
    $(\hypothesis,\sample)\mapsto\costToFailure$
    is jointly universally measurable on
    $\hypothesisSpace\times\sampleSpace$.
  \item Define the risk profile
    \begin{equation}\label{eq:risk-profile-definition}
      G_{\hypothesis}(t)
      \coloneqq\P\{\costToFailure\le t\},
      \qquad t\ge0.
    \end{equation}
    The map $(\hypothesis,t)\mapsto G_{\hypothesis}(t)$ is jointly
    universally measurable on $\hypothesisSpace\times[0,+\infty)$.
    For each fixed $\hypothesis$, $G_{\hypothesis}$ is nondecreasing
    and right-continuous, and hence Borel measurable in $t$.
  \end{enumerate}
\end{lemma}
\begin{proof}
  For every real $a$, the strict sublevel set in~(i) is the projection
  onto $(\hypothesis,\sample)$ of the Borel set
  \[
    \big\{(\hypothesis,\sample,\sample'):
      \loss[\hypothesis][\sample']=1,\quad
      \transportationCost(\sample,\sample')<a\big\}.
  \]
  This projection is therefore analytic and hence universally
  measurable~\citep[Propositions~7.36 and~7.39 and
  Corollary~7.42.1]{bertsekas1978stochastic}, proving~(i).
  By~(i) and closure under
  composition~\citep[Proposition~7.44]{bertsekas1978stochastic}, the
  indicator in~\eqref{eq:risk-profile-definition} is jointly universally
  measurable in $(\hypothesis,\sample,t)$.
  Integrating it with respect to $\sample\sim\P$ proves the joint
  universal measurability
  in~(ii)~\citep[Proposition~7.46]{bertsekas1978stochastic}.
  Monotonicity follows from inclusion of sublevel sets, and
  right-continuity follows from continuity of probability for decreasing
  sequences of these sets.
\end{proof}

\subsection{Reformulation of the worst-case expected loss}
\label{app:reformulation}
We now express the worst-case expected loss exactly in terms of the risk profile $G_{\hypothesis}$
in~\eqref{eq:risk-profile-definition}.

\begin{proposition}[Exact risk-profile representation]
\label{prop:risk-profile-representation}
  For every $\hypothesis\in\hypothesisSpace$ and $\radius>0$,
  \begin{equation}\label{eq:risk-profile-representation}
    \begin{aligned}
      \risk
      &=\inf_{\lambda\ge0}\left\{
        \lambda\radius+
        \E_{\sample\sim\P}\!\left[
          \positivePart{1-\lambda\costToFailure}
        \right]\right\}\\
      &=\inf_{\lambda\ge0}\left\{
        \lambda\radius+
        \lambda\int_0^{1/\lambda}G_{\hypothesis}(t)\,\dd t
        \right\}.
    \end{aligned}
  \end{equation}
\end{proposition}

\begin{proof}
  We use \citet[Theorem~1]{zhang-yang-gao}.
  For this, we note that the interchangeability condition holds on Polish
  spaces~\citep[Proposition~1 and Example~2]{zhang-yang-gao}.
  Thus, applying \citet[Theorem~1]{zhang-yang-gao} to the bounded Borel
  measurable loss $\sample\mapsto\loss$ gives, for $\radius>0$,
  \begin{equation}\label{eq:risk-transport-dual}
    \risk
    =\inf_{\lambda\ge0}\left\{
      \lambda\radius+
      \E_{\sample\sim\P}\!\left[
        \sup_{\sample'\in\sampleSpace}
        \big\{\loss[\hypothesis][\sample']
          -\lambda\transportationCost(\sample,\sample')\big\}
      \right]\right\}.
  \end{equation}
  For $\lambda\ge0$, splitting the inner supremum according to whether
  $\loss[\hypothesis][\sample']=1$ yields
  \[
    \sup_{\sample'\in\sampleSpace}
      \big\{\loss[\hypothesis][\sample']
        -\lambda\transportationCost(\sample,\sample')\big\}
    =\positivePart{1-\lambda\costToFailure}.
  \]
  Substitution into~\eqref{eq:risk-transport-dual} proves the first
  equality in~\eqref{eq:risk-profile-representation}.
  Finally, for every $u\in[0,+\infty]$ and $\lambda\ge0$,
  \begin{equation}\label{eq:positive-part-integral}
    \positivePart{1-\lambda u}
    =\lambda\int_0^{1/\lambda}\ind\{u\le t\}\,\dd t.
  \end{equation}
  For $\lambda>0$, this follows by direct computation. For
  $\lambda=0$, the left-hand side equals $\ind\{u<+\infty\}$ by the
  convention $0\cdot(+\infty)=+\infty$, and the right-hand side equals
  $\lim_{t\to\infty}\ind\{u\le t\}=\ind\{u<+\infty\}$ by its definition
  in \cref{app:setting}.
  Applying~\eqref{eq:positive-part-integral} with $u=\costToFailure$
  and using Tonelli's theorem gives, for every $\lambda>0$,
  \[
    \E_{\sample\sim\P}\!\left[
      \positivePart{1-\lambda\costToFailure}\right]
    =\lambda\int_0^{1/\lambda}
      G_{\hypothesis}(t)\,\dd t.
  \]
  The same identity holds at $\lambda=0$. Indeed, the left-hand side
  equals $\P\{\costToFailure<+\infty\}$, and the right-hand side is
  defined in \cref{app:setting} as
  $\lim_{t\to\infty}G_{\hypothesis}(t)$, which equals
  $\P\{\costToFailure<+\infty\}$ by continuity of $\P$ from below.
  This proves the second equality.
\end{proof}

The representation transfers bounds on the risk profile into bounds on the worst-case expected loss for all radii.

\begin{corollary}[Transfer of risk-profile bounds]
\label{cor:risk-profile-bounds}
  Fix $\hypothesis\in\hypothesisSpace$, and let
  $L,U:[0,+\infty)\to[0,1]$ be nondecreasing functions satisfying
  $L(t)\le G_{\hypothesis}(t)\le U(t)$ for every $t\ge0$.
  Then, for every $\radius>0$,
  \begin{equation}\label{eq:risk-profile-envelope-bounds}
    \begin{aligned}
      \inf_{\lambda\ge0}\left\{
        \lambda\radius+\lambda\int_0^{1/\lambda}L(t)\,\dd t
        \right\}
      \le
      \risk
      \le\inf_{\lambda\ge0}\left\{
        \lambda\radius+\lambda\int_0^{1/\lambda}U(t)\,\dd t
        \right\}.
    \end{aligned}
  \end{equation}
\end{corollary}
\begin{proof}
  The statement follows from
  \cref{prop:risk-profile-representation}.
\end{proof}

When $L$ and $U$ are step functions, the bounds
in~\eqref{eq:risk-profile-envelope-bounds} admit a closed form.

\begin{proposition}[Closed form for step functions]
\label{prop:certificate-closed-form}
  Let
  $d_1\le\cdots\le d_s$ take values in $[0,+\infty]$, set
  $d_{s+1}\coloneqq+\infty$, let $0\le h_0\le\cdots\le h_s\le1$ be
  real numbers, and consider the step function
  $H(t)\coloneqq h_{\#\{i:d_i\le t\}}$ for $t\ge0$. Then, for every
  $\radius>0$,
  \begin{equation}\label{eq:certificate-breakpoints}
    \inf_{\lambda\ge0}\left\{
      \lambda\radius+\lambda\int_0^{1/\lambda}H(t)\,\dd t
      \right\}
    =\min_{\underline{j}\le j\le\overline{\jmath}}\biggl\{h_{j-1}
      +\frac{\radius-\sum_{i=1}^{j-1}(h_i-h_{i-1})\,d_i}{d_j}\biggr\},
  \end{equation}
  where $\underline{j}$ and $\overline{\jmath}$ are the
  smallest indices in $\{1,\ldots,s+1\}$ with $d_{\underline{j}}>0$ and
  $d_{\overline{\jmath}}=+\infty$, respectively.
\end{proposition}
\begin{proof}
  Let $f(\lambda)$ be the objective on the left-hand side
  of~\eqref{eq:certificate-breakpoints} and, for
  $j=\underline{j},\ldots,\overline{\jmath}$,
  let $f_j$ be the term with index $j$ in the
  minimum on the right-hand side.
  We need to show that
  $\inf_{\lambda\ge0}f(\lambda)
  =\min_{\underline{j}\le j\le\overline{\jmath}}f_j$.
  The step function reads
  $H(t)=h_0+\sum_{i=1}^{s}(h_i-h_{i-1})\ind\{d_i\le t\}$ for every
  $t\ge0$. Thus, applying~\eqref{eq:positive-part-integral} with
  $u=d_i$ to each term of the sum gives, for every $\lambda\ge0$,
  \begin{equation}\label{eq:certificate-objective}
    f(\lambda)
    =\lambda\radius+h_0
      +\sum_{i=1}^{s}(h_i-h_{i-1})\positivePart{1-\lambda d_i}.
  \end{equation}
  The function $f$ is continuous and piecewise affine on
  $[0,+\infty)$, its slope only changes at the points $1/d_j$ with
  $0<d_j<+\infty$, and $f(\lambda)\to+\infty$ as
  $\lambda\to+\infty$ since $\radius>0$.
  Since the $d_j$ are sorted, (i) $d_j$ is
  finite if and only if $j<\overline{\jmath}$, and (ii) $0<d_j<+\infty$ if
  and only if $\underline{j}\le j<\overline{\jmath}$. Therefore, by~(ii),
  $\inf_{\lambda\ge0}f(\lambda)
  =\min\{f(0),f(1/d_{\underline{j}}),\ldots,f(1/d_{\overline{\jmath}-1})\}$.
  Moreover, by~(i),
  $f(0)=h_0+\sum_{i=1}^{\overline{\jmath}-1}(h_i-h_{i-1})
  =h_{\overline{\jmath}-1}$.
  We now relate the terms $f_j$ to $f(0)$ and to the values
  $f(1/d_j)$ with $0<d_j<+\infty$. To do so, we consider
  two cases.
  First, if $\underline{j}\le j<\overline{\jmath}$,
  then $0<d_j<+\infty$, the terms of the sum
  in~\eqref{eq:certificate-objective} with $i\ge j$
  vanish at $\lambda=1/d_j$ (since $d_i\ge d_j$) and thus
  \[
    f(1/d_j)
    =\frac{\radius}{d_j}+h_0
      +\sum_{i=1}^{j-1}(h_i-h_{i-1})\left(1-\frac{d_i}{d_j}\right)
    =h_{j-1}
      +\frac{\radius-\sum_{i=1}^{j-1}(h_i-h_{i-1})\,d_i}{d_j}
    =f_j.
  \]
  Second, if $j=\overline{\jmath}$, then
  $d_j=+\infty$ and the numerator of $f_j$ is finite, since $d_i$ is
  finite for every $i<\overline{\jmath}$. Thus,
  $f_{\overline{\jmath}}=h_{\overline{\jmath}-1}=f(0)$. Hence,
  $\min_{\underline{j}\le j\le\overline{\jmath}}f_j
  =\min\{f(0),f(1/d_{\underline{j}}),\ldots,f(1/d_{\overline{\jmath}-1})\}
  =\inf_{\lambda\ge0}f(\lambda)$.
\end{proof}

\subsection{Worst-case expected loss with held-out data}
\label{app:held-out}

Throughout this subsection, we condition on $\hypothesis$.
Since $\hypothesis$ is independent of $\dataset$, the costs to failure
$\costToFailure[\hypothesis][\sample_i]$, $i=1,\ldots,N$, are then
i.i.d.\ with cumulative distribution function (CDF)
given by~\eqref{eq:risk-profile-definition}, i.e.,
$G_{\hypothesis}(t)=\P\{\costToFailure\le t\}$ for $t\ge0$.

\subsubsection{Simultaneous CDF bounds}

To prove~\cref{thm:held-out}, we revisit the classical problem of
constructing simultaneous confidence bands for CDFs (see, e.g.,
\citet{wald1939confidence} for continuous CDFs). We require bands that
(i) are valid for arbitrary CDFs, since $G_{\hypothesis}$ may have atoms
(e.g., at $t=0$), and (ii) can be calibrated to be particularly tight at small and large values of the CDF (see the discussion after \cref{lem:held-out-cdf-bounds}).

To this end, we first show that the joint distribution
function of uniform order statistics, evaluated at prescribed
thresholds~\citep[Section~9.3]{shorack-wellner1986}, is at least
$1-\beta$ if and only if there exist weights satisfying a system of
linear inequalities (\cref{lem:signed-calibration}). A quantile
transform then turns this characterization into bands for arbitrary
CDFs (\cref{lem:held-out-cdf-bounds}).

\begin{lemma}[Equivalent conditions for bounds on uniform order statistics]
\label{lem:signed-calibration}
  Let $\P=\mathrm{Unif}(0,1)$ and let $U_{(1)}\le\cdots\le U_{(N)}$ be
  the order statistics of $N\ge1$ i.i.d.\ samples from $\P$. Fix
  $\beta\in(0,1)$, and let $0\le b_0\le\cdots\le b_N=1$ be
  deterministic coefficients. The following are equivalent:
  \begin{enumerate}[leftmargin=*]
  \item The coefficients satisfy
    \begin{equation}\label{eq:held-out-cdf-calibration}
      \P^N\!\left\{
        U_{(k+1)}\le b_k
        \text{ for every }k=0,\ldots,N-1
      \right\}\ge1-\beta.
    \end{equation}
  \item There exist deterministic weights
    $a_0,\ldots,a_{N-1}\in\R$ satisfying
    \begin{equation}\label{eq:general-calibration-weights}
      \sum_{m=0}^{N-1}a_m\le\beta
      \qquad\text{and}\qquad
      a_m\ge0\quad\text{whenever }b_m=1,
    \end{equation}
    as well as
    \begin{equation}\label{eq:general-calibration}
      \sum_{m=k}^{N-1}a_m
      \frac{\binom mk}{\binom Nk}
      (1-b_k)^{-(N-m)}\ge1
      \quad\text{for every }k=0,\ldots,N-1\text{ with }b_k<1.
    \end{equation}
  \end{enumerate}
\end{lemma}
\begin{proof}
  For $m=1,\ldots,N$, let $U_{(1)}^{(m)}\le\cdots\le U_{(m)}^{(m)}$
  be the order statistics of $m$ independent $\mathrm{Unif}(0,1)$ random
  variables. Set $p_0=1$ and
  \[
    p_m\coloneqq\P^m\!\left\{U_{(k+1)}^{(m)}\le b_k
      \text{ for every }k=0,\ldots,m-1\right\},\qquad m=1,\ldots,N,
  \]
  so that~\eqref{eq:held-out-cdf-calibration} reads $p_N\ge1-\beta$.
  By Bolshev's recursion~\citep[p.~366, Eq.~(33)]{shorack-wellner1986},
  \begin{equation}\label{eq:bolshev-recursion}
    \sum_{k=0}^m\binom mk(1-b_k)^{m-k}p_k=1,
    \qquad m=0,\ldots,N,
  \end{equation}
  where we use the convention $0^0=1$.

  \textbf{Proof of (ii) $\Rightarrow$ (i).}
  To start, note that, for $m=N$, the term with $k=N$ in~\eqref{eq:bolshev-recursion}
  equals $p_N$ since $b_N=1$, and thus
  \begin{equation}\label{eq:bolshev-recursion-N}
    1-p_N=\sum_{k=0}^{N-1}\binom Nk(1-b_k)^{N-k}p_k.
  \end{equation}
  Suppose now that~(ii) holds. Then,
  \begin{align}
    \sum_{k=0}^{N-1}\binom Nk(1-b_k)^{N-k}p_k
    &\le\sum_{k=0}^{N-1}p_k
      \sum_{m=k}^{N-1}a_m\binom mk(1-b_k)^{m-k}
      \label{eq:calibration-comparison}\\
    &=\sum_{m=0}^{N-1}a_m
      \underbrace{\sum_{k=0}^m\binom mk(1-b_k)^{m-k}p_k}_{%
        =1\text{ by~\eqref{eq:bolshev-recursion}}}
      =\sum_{m=0}^{N-1}a_m\le\beta. \notag
  \end{align}
  For the inequality, we compare the coefficients of each $p_k$:
  when $b_k<1$, we multiply~\eqref{eq:general-calibration} by
  $\binom Nk(1-b_k)^{N-k}$; when $b_k=1$, the comparison reduces to
  $0\le a_k$ by~\eqref{eq:general-calibration-weights}.
  Thus,
  by~\eqref{eq:bolshev-recursion-N}, $1-p_N\le\beta$, which
  proves~(i).

  \textbf{Proof of (i) $\Rightarrow$ (ii).}
  Conversely, suppose that~(i) holds. Choose $a_0,\ldots,a_{N-1}$
  as the unique solution of the triangular system
  \[
    \sum_{m=k}^{N-1}a_m\binom mk(1-b_k)^{m-k}
    =\binom Nk(1-b_k)^{N-k},
    \qquad k=0,\ldots,N-1.
  \]
  The system has unit diagonal and gives $a_k=0$ whenever $b_k=1$.
  For $b_k<1$, it gives equality in~\eqref{eq:general-calibration}.
  Thus, the inequality in \eqref{eq:calibration-comparison} holds with equality, and the
  derivation in the proof of~(ii) $\Rightarrow$ (i) yields
  \[
    \sum_{m=0}^{N-1}a_m=1-p_N\overset{\text{(i)}}{\le}\beta.
  \]
  This proves~(ii).
\end{proof}

\medskip

Armed with \cref{lem:signed-calibration}, we now show that any coefficients
satisfying its conditions yield simultaneous upper and lower confidence
bands for an arbitrary distribution function.

\begin{lemma}[Simultaneous CDF bounds]
\label{lem:held-out-cdf-bounds}
  For $N\ge1$, let $X_1,\ldots,X_N$ be i.i.d.\ random variables with distribution $\P$ on $[0,+\infty]$, and define
  \[
    F(t)\coloneqq\P\{X_1\le t\},
    \qquad
    n(t)\coloneqq\sum_{i=1}^N\ind\{X_i\le t\},
    \qquad t\ge0.
  \]
  Fix $\beta\in(0,1)$, and let $0\le b_0\le\cdots\le b_N=1$ be
  deterministic coefficients. Suppose that there exist deterministic
  weights $a_0,\ldots,a_{N-1}\in\R$
  satisfying~\eqref{eq:general-calibration-weights}
  and~\eqref{eq:general-calibration}.
  Then, the following two guarantees hold separately:
  \begin{align}
    \P^N\!\left\{F(t)\le b_{n(t)}
      \text{ for every }t\ge0\right\}&\ge1-\beta, \label{eq:held-out-cdf-upper}\\
    \P^N\!\left\{F(t)\ge1-b_{N-n(t)}
      \text{ for every }t\ge0\right\}&\ge1-\beta. \label{eq:held-out-cdf-lower}
  \end{align}
\end{lemma}

\begin{proof}
  The proof combines two ingredients. The first is the quantile
  transform, which reduces the statement to uniform random variables.
  The second is \cref{lem:signed-calibration}, which shows that
  \eqref{eq:general-calibration-weights}
  and~\eqref{eq:general-calibration} control the order statistics of
  uniform random variables.

  \medskip
  \textbf{Step 1: Quantile transform.}
  Let $U_1,\ldots,U_N$ be independent $\mathrm{Unif}(0,1)$ random
  variables and define
  \[
    F^{-1}(u)\coloneqq\inf\{t\ge0:F(t)\ge u\},
    \qquad u\in(0,1),
  \]
  with the convention $\inf\varnothing=+\infty$. By monotonicity and
  right-continuity of $F$, we have
  \[
    F^{-1}(u)\le t
    \quad\Longleftrightarrow\quad
    u\le F(t)
  \]
  for every $u\in(0,1)$ and $t\ge0$
  (see also~\citet[Lemma~21.1]{vandervaart1998asymptotic}).
  Thus, $F^{-1}(U_i)$ has distribution function $F$, and we may assume
  without loss of generality that $X_i=F^{-1}(U_i)$ for $i=1,\ldots,N$.
  Consequently,
  \begin{equation}\label{eq:quantile-count}
    n(t)=\sum_{i=1}^N\ind\{U_i\le F(t)\}
    \qquad\text{for every }t\ge0.
  \end{equation}

  \medskip
  \textbf{Step 2: Upper CDF bound.}
  Let $U_{(1)}\le\cdots\le U_{(N)}$ be the order statistics of
  $U_1,\ldots,U_N$. By the implication (ii)$\,\Rightarrow\,$(i) of
  \cref{lem:signed-calibration}, the event
  \[
    \mathcal E\coloneqq\left\{
      U_{(k+1)}\le b_k\text{ for every }k=0,\ldots,N-1\right\}
  \]
  has probability at least $1-\beta$. We claim that, on $\mathcal E$,
  $F(t)\le b_{n(t)}$ for every $t\ge0$. Indeed, fix $t\ge0$. If
  $n(t)=N$, then $b_{n(t)}=1\ge F(t)$. If $n(t)<N$,
  then, by~\eqref{eq:quantile-count}, exactly $n(t)$ of the uniform
  random variables are at most $F(t)$, so that $F(t)<U_{(n(t)+1)}$.
  On $\mathcal E$, we thus have
  $
    F(t)<U_{(n(t)+1)}\le b_{n(t)}.
  $
  This proves~\eqref{eq:held-out-cdf-upper}.

  \medskip
  \textbf{Step 3: Lower CDF bound.}
  The random variables $1-U_1,\ldots,1-U_N$ are also independent and
  $\mathrm{Unif}(0,1)$, and their order statistics are
  $1-U_{(N)}\le\cdots\le1-U_{(1)}$. Applying
  \cref{lem:signed-calibration} to them, the event
  \[
    \mathcal E'\coloneqq\left\{
      1-U_{(N-k)}\le b_k\text{ for every }k=0,\ldots,N-1\right\}
  \]
  has probability at least $1-\beta$. We claim that, on $\mathcal E'$,
  $F(t)\ge1-b_{N-n(t)}$ for every $t\ge0$. Indeed, fix $t\ge0$. If
  $n(t)=0$, then $1-b_{N-n(t)}=0\le F(t)$. If $n(t)\ge1$,
  then, by~\eqref{eq:quantile-count}, $U_{(n(t))}\le F(t)$. On
  $\mathcal E'$, the inequality with $k=N-n(t)$ thus gives
  $
    F(t)\ge U_{(n(t))}\ge1-b_{N-n(t)}.
  $
  This proves~\eqref{eq:held-out-cdf-lower} and concludes the proof.
\end{proof}

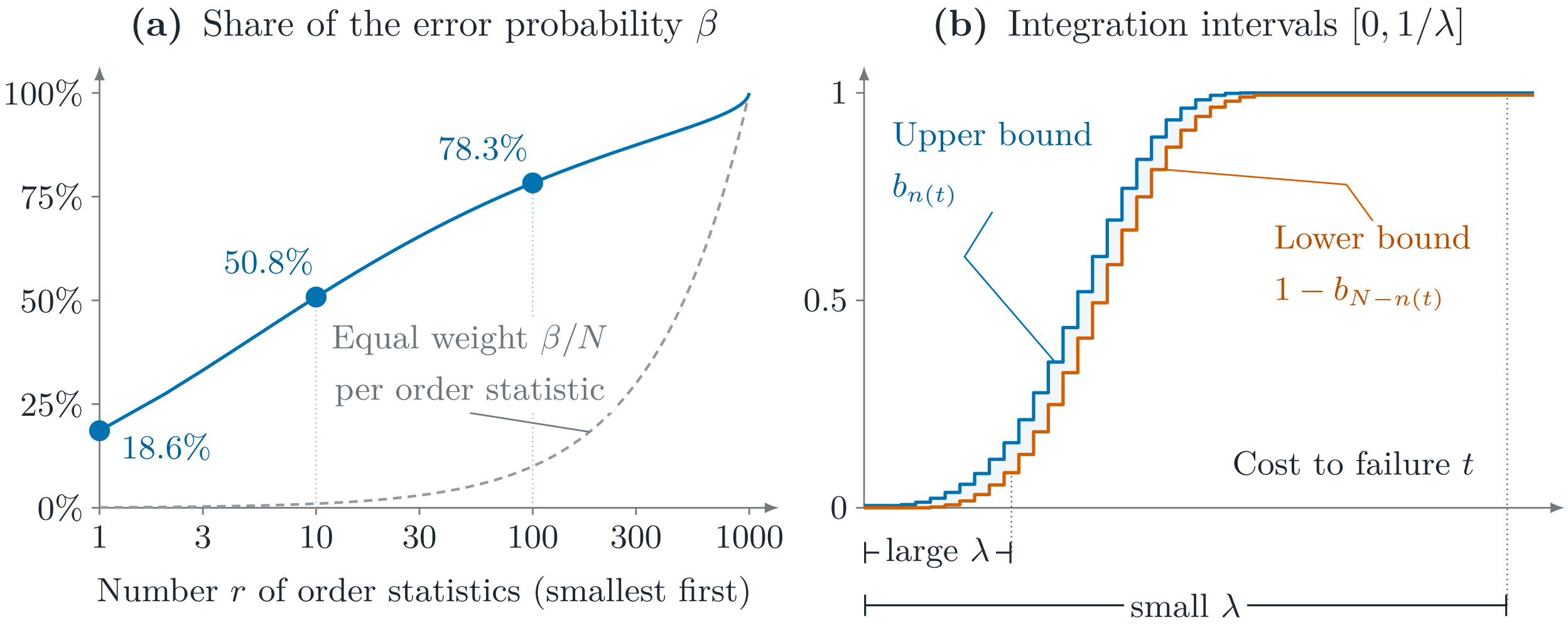
\begin{figure}[tb]
  \centering
  \begingroup
\colorlet{cxBlue}{0072B2}
\colorlet{cxStop}{D55E00}
\definecolor{cxInk}{HTML}{1D2832}
\definecolor{cxGray}{HTML}{69757F}
\tikzexternalenable
\tikzsetnextfilename{intuition_thresholds_and_integration}
\begin{tikzpicture}[
  x=1cm,y=1cm,scale=1.12,transform shape,font=\small,text=cxInk,
  cxBound/.style={line width=1pt,line join=round},
  cxGhost/.style={draw=cxGray!73,line width=.8pt,dash pattern=on 2.6pt off 1.8pt},
  cxTick/.style={font=\footnotesize,inner sep=1pt},
  cxGuide/.style={draw=cxInk!63,line width=.5pt},
  cxTag/.style={cxTick,fill=white,inner sep=1.6pt},
  cxSpan/.style={draw=cxInk,line width=.6pt,|-|}
]
\begin{scope}[xshift=.74cm,x=6.11cm,y=3.90cm]
  \node[anchor=base] at (.50,1.138)
    {\textbf{(a)}\enspace Share of the error probability $\beta$};
  \draw[cxGuide,-latex] (0,0) -- (1.046,0);
  \draw[cxGuide,-latex] (0,0) -- (0,1.065);
  \foreach \y/\pct in {0/0,.25/25,.50/50,.75/75,1/100}{
    \draw[cxGuide] (-.012,\y) -- (0,\y);
    \node[cxTick,anchor=east] at (-.018,\y) {$\pct\%$};
  }
  \foreach \x/\r in {0/1,.15904/3,.333333/10,.492374/30,.666667/100,.825707/300,1/1000}{
    \draw[cxGuide] (\x,0) -- (\x,-.017);
    \node[cxTick,anchor=north] at (\x,-.034) {$\r$};
  }
  \node[cxTick] at (.50,-.205) {Number $r$ of order statistics (smallest first)};
  \draw[cxGhost] plot[domain=0:1,samples=101] (\x,{10^(3*\x-3)});
  \draw[cxBlue!48,densely dotted] (.333333,0) -- (.333333,.50795)
    (.666667,0) -- (.666667,.782955);
  \draw[cxBound,cxBlue] plot coordinates {
      (0,0.185782) (0.100343,0.274189) (0.15904,0.331569) (0.200687,0.373637)
      (0.259384,0.433547) (0.281699,0.456231) (0.30103,0.475745) (0.318081,0.492817)
      (0.333333,0.50795) (0.347131,0.521513) (0.359727,0.533776) (0.371314,0.54495)
      (0.382043,0.555198) (0.39203,0.564649) (0.401373,0.57341) (0.41015,0.581565)
      (0.418424,0.589187) (0.426251,0.596334) (0.433677,0.603058) (0.447474,0.615401)
      (0.453909,0.62109) (0.46598,0.63164) (0.477121,0.641237) (0.487466,0.650025)
      (0.497121,0.658119) (0.506171,0.66561) (0.514689,0.672575) (0.526595,0.68217)
      (0.53402,0.688072) (0.544489,0.696286) (0.554253,0.703831) (0.566323,0.713008)
      (0.574759,0.719321) (0.585292,0.72709) (0.59511,0.734218) (0.604304,0.740794)
      (0.615033,0.748348) (0.62502,0.755266) (0.636162,0.762854) (0.646506,0.76978)
      (0.656161,0.776142) (0.666667,0.782955) (0.679142,0.7909) (0.689395,0.797314)
      (0.700124,0.803917) (0.71118,0.81061) (0.722439,0.817313) (0.733799,0.823964)
      (0.746015,0.830999) (0.758053,0.837817) (0.769165,0.844017) (0.781464,0.850782)
      (0.792799,0.856934) (0.806652,0.864356) (0.819294,0.871051) (0.83231,0.877881)
      (0.884726,0.905173) (0.897322,0.911828) (0.90918,0.918204) (0.921143,0.924803)
      (0.92773,0.928536) (0.932884,0.93152) (0.938083,0.934598) (0.942887,0.937514)
      (0.94712,0.94015) (0.951638,0.943046) (0.95758,0.947011) (0.962914,0.950758)
      (0.967697,0.954311) (0.969852,0.955985) (0.972327,0.957973) (0.974415,0.959714)
      (0.976643,0.961645) (0.978838,0.963633) (0.980504,0.965208) (0.982478,0.967161)
      (0.983941,0.968679) (0.98555,0.97043) (0.986982,0.972072) (0.988244,0.973596)
      (0.98965,0.975397) (0.991043,0.977309) (0.992117,0.978892) (0.993183,0.980578)
      (0.994241,0.982394) (0.995142,0.984084) (0.995889,0.985612) (0.996632,0.987283)
      (0.997223,0.988755) (0.997812,0.990389) (0.998106,0.991285) (0.998399,0.99225)
      (0.998837,0.993864) (0.999129,0.99509) (0.999274,0.995763) (0.99942,0.996486)
      (0.999565,0.997268) (0.99971,0.998117) (1,1)
  };
  \foreach \x/\y in {0/.185782,.333333/.50795,.666667/.782955}{
    \fill[cxBlue] (\x,\y) circle[radius=2.8pt];
  }
  \node[cxTag,text=cxBlue!86!black,anchor=west] at (.023,.147) {$18.6\%$};
  \node[cxTag,text=cxBlue!86!black,anchor=south east] at (.34,.545) {$50.8\%$};
  \node[cxTag,text=cxBlue!86!black,anchor=south east] at (.67,.819) {$78.3\%$};
  \node[cxTag,align=center,text=cxGray] (equal) at (.57,.345)
    {Equal weight $\beta/N$\\per order statistic};
  \draw[cxGuide] (equal.south) -- (.754,.183);
\end{scope}
\begin{scope}[xshift=7.93cm,x=6.30cm,y=3.90cm]
  \node[anchor=base] at (.50,1.138)
    {\textbf{(b)}\enspace Integration intervals $[0,1/\lambda]$};
  \draw[cxGuide,-latex] (0,0) -- (1.046,0);
  \draw[cxGuide,-latex] (0,0) -- (0,1.065);
  \foreach \y in {0,0.5,1}{
    \draw[cxGuide] (-.012,\y) -- (0,\y);
    \node[cxTick,anchor=east] at (-.018,\y) {$\y$};
  }
  \def\cxUpper{(0,0.00536) -| (0.055,0.00777) -| (0.077,0.01347) -|
      (0.099,0.02299) -| (0.121,0.0371) -| (0.143,0.05666) -|
      (0.165,0.08255) -| (0.187,0.1168) -| (0.209,0.1568) -|
      (0.231,0.21235) -| (0.253,0.27733) -| (0.275,0.35147) -|
      (0.297,0.43449) -| (0.319,0.52096) -| (0.341,0.60577) -|
      (0.363,0.69371) -| (0.385,0.77009) -| (0.407,0.83977) -|
      (0.429,0.89367) -| (0.451,0.93498) -| (0.473,0.96339) -|
      (0.495,0.98342) -| (0.517,0.99419) -| (0.539,0.99884) -|
      (0.561,0.99999) -| (0.583,1) -| (1,1)}
  \def\cxLower{(1,0.99464) -| (0.583,0.99018) -| (0.561,0.98004) -|
      (0.539,0.96562) -| (0.517,0.94334) -| (0.495,0.91025) -|
      (0.473,0.86935) -| (0.451,0.81523) -| (0.429,0.74956) -|
      (0.407,0.66955) -| (0.385,0.58611) -| (0.363,0.49418) -|
      (0.341,0.40908) -| (0.319,0.32566) -| (0.297,0.24883) -|
      (0.275,0.18322) -| (0.253,0.12855) -| (0.231,0.08456) -|
      (0.209,0.05507) -| (0.187,0.03197) -| (0.165,0.01658) -|
      (0.143,0.00695) -| (0.121,0.0019) -| (0.099,0.00016) -|
      (0.077,0) -| (0.055,0) -| (0,0)}
  \fill[cxBlue!6] \cxUpper -- \cxLower -- cycle;
  \draw[cxBound,cxBlue] \cxUpper;
  \draw[cxBound,cxStop] \cxLower;
  \node[cxTick,align=left,text=cxBlue!86!black,anchor=west] (upper)
    at (.035,.827) {Upper bound\\$b_{n(t)}$};
  \draw[cxBlue,line width=.5pt] (upper.south) -- (.15,.605) -- (.285,.35147);
  \node[cxTick,align=left,text=cxStop!85!black,anchor=west] (lower)
    at (.605,.578) {Lower bound\\$1-b_{N-n(t)}$};
  \draw[cxStop,line width=.5pt] (lower.north) -- (.72,.779) -- (.449,.81523);
  \node[cxTick,anchor=east] at (.918,.108) {Cost to failure $t$};
  \draw[cxGuide,densely dotted] (.22,-.108) -- (.22,.08456)
    (.96,-.235) -- (.96,.99464);
  \draw[cxSpan] (0,-.108) -- (.22,-.108) node[midway,cxTag] {large $\lambda$};
  \draw[cxSpan] (0,-.235) -- (.96,-.235) node[midway,cxTag] {small $\lambda$};
\end{scope}
\end{tikzpicture}
\tikzexternaldisable
\endgroup
  \caption{Choice of thresholds for $N=1000$ and $\beta=0.025$.
  In (a), the solid curve shows the probability that at least one of the
  $r$ smallest order statistics exceeds its threshold, divided by the total
  error probability $\beta$. The dashed curve shows the share $r/N$ that
  would result from allocating $\beta/N$ to each order statistic.
  Panel (b) illustrates the confidence band and, for two values of $\lambda$,
  the integration intervals in the dual representation of the worst-case
  expected loss given by~\eqref{eq:risk-profile-representation}.}
  \label{fig:thresholds-and-integration}
\end{figure}

Choosing $a_m=\beta/N$ for every $m$ in~\cref{lem:signed-calibration}
and imposing equality in~\eqref{eq:general-calibration}
recovers~\eqref{eq:boundary}.
Remarkably, although this choice assigns equal weights to all sample sizes,
it allocates a large share of the error probability $\beta$ to
the smallest order statistics.
Indeed, letting $b_k=b(k;N,\beta)$, we can combine~\eqref{eq:held-out-cdf-calibration}
with the binomial reformulation of~\eqref{eq:boundary} in the proof
of~\cref{lem:boundary-explicit} to obtain
\[
  1-\beta
  \le \P^N\!\left\{U_{(k+1)}\le b_k\right\}
  \le 1-\frac{\beta}{\beta+Nb_k},
  \qquad k=0,\ldots,N-1,
\]
where the upper bound increases with $k$ and holds with equality for $k=0$.
As illustrated in~\cref{fig:thresholds-and-integration}(a), for $N=1000$
and $\beta=0.025$, the smallest order statistic alone accounts for $18.6\%$
of the total error probability $\beta$, while the smallest $1\%$ and $10\%$
of the order statistics account for $50.8\%$ and $78.3\%$.

\medskip
As is apparent from~\eqref{eq:held-out-cdf-upper}--\eqref{eq:held-out-cdf-lower},
the upper and lower confidence bounds involve the same thresholds in \emph{reverse}
order. Consequently, choosing smaller thresholds for the smallest order
statistics simultaneously tightens the upper confidence bound at small
values of the CDF and the lower confidence bound at large ones. Both features
are particularly advantageous in view of the dual representation of the
worst-case expected loss in~\cref{prop:risk-profile-representation}.
Indeed, as illustrated in~\cref{fig:thresholds-and-integration}(b), the
smallest values of the CDF $G_h$ contribute to the dual objective for the widest
range of multipliers, since the integration interval in~\eqref{eq:risk-profile-representation}, $[0,1/\lambda]$,
starts at zero.
Conversely, for small multipliers, the term
$\lambda\varepsilon$ becomes negligible and large values of $G_h$ can
dominate the integral, making an accurate lower bound on these values important.

\FloatBarrier

\subsubsection{Proof of~\cref{thm:held-out}}

We are now ready to prove~\cref{thm:held-out}.

\begin{proof}[Proof of~\cref{thm:held-out}]
  We first show that the coefficients in the theorem satisfy the
  assumptions of \cref{lem:held-out-cdf-bounds} (Step~1). We then bound
  the risk profile (Step~2), transfer these bounds to the worst-case
  expected loss (Step~3), and evaluate them in closed form (Step~4).

  \medskip
  \textbf{Step 1: The coefficients in the theorem.}
  We verify that the coefficients $b_j=b(j;N,\beta/2)$, $j=0,\ldots,N$,
  satisfy the assumptions of \cref{lem:held-out-cdf-bounds} with
  $\beta/2$ in place of $\beta$ and with the weights
  $a_m=\beta/(2N)$ for $m=0,\ldots,N-1$.
  First, the weights sum to $\beta/2$, and $b_m<1$ for every $m<N$, so
  that~\eqref{eq:general-calibration-weights} holds. Second,
  by~\eqref{eq:boundary}, applied with $\beta/2$ in place of $\beta$,
  \eqref{eq:general-calibration} holds with equality for every
  $k<N$. Third, by \cref{lem:boundary-well-posed},
  the coefficients are increasing, with $b_0>0$ and $b_N=1$.

  \medskip
  \textbf{Step 2: Simultaneous bounds on the risk profile.}
  Recall that the costs to failure
  $\costToFailure[\hypothesis][\sample_i]$, $i=1,\ldots,N$, are
  i.i.d.\ with CDF $G_{\hypothesis}$, and let
  \[
    n(t)\coloneqq\sum_{i=1}^N
      \ind\{\costToFailure[\hypothesis][\sample_i]\le t\},
    \qquad t\ge0.
  \]
  By Step~1, \cref{lem:held-out-cdf-bounds} applies with $\beta/2$ in
  place of $\beta$. Hence, the upper bound
  $G_{\hypothesis}(t)\le b_{n(t)}$ holds for every $t\ge0$ with
  probability at least $1-\beta/2$, and so does the lower bound
  $G_{\hypothesis}(t)\ge1-b_{N-n(t)}$. By a union bound, the event
  \begin{equation}\label{eq:held-out-profile-event}
    \mathcal E\coloneqq\left\{
      1-b_{N-n(t)}\le G_{\hypothesis}(t)\le b_{n(t)}
      \text{ for every }t\ge0\right\}
  \end{equation}
  has probability at least $1-\beta$.

  \medskip
  \textbf{Step 3: From the risk profile to the worst-case expected loss.}
  Consider the functions
  \[
    L(t)\coloneqq1-b_{N-n(t)},
    \qquad
    U(t)\coloneqq b_{n(t)},
    \qquad t\ge0.
  \]
  Since $n$ and the coefficients $b_j$ are nondecreasing, $L$ and $U$ are
  nondecreasing. Moreover, they take values in $[0,1]$ and do not
  depend on $\radius$. On $\mathcal E$,
  \cref{cor:risk-profile-bounds} thus gives, for every $\radius>0$,
  \begin{equation}\label{eq:held-out-dual-bounds}
    \inf_{\lambda\ge0}\left\{
      \lambda\radius+\lambda\int_0^{1/\lambda}L(t)\,\dd t
      \right\}
    \le
    \risk
    \le\inf_{\lambda\ge0}\left\{
      \lambda\radius+\lambda\int_0^{1/\lambda}U(t)\,\dd t
      \right\}.
  \end{equation}

  \medskip
  \textbf{Step 4: Closed form.}
  Order the samples as in the theorem, so that
  $n(t)=\#\{i:d_i\le t\}$. Then, $U$ and $L$ are step functions of the
  form $H(t)=h_{\#\{i:d_i\le t\}}$ considered in
  \cref{prop:certificate-closed-form}, with $s=N$ and
  \[
    h_i=b_i\quad\text{for }U,
    \qquad
    h_i=1-b_{N-i}\quad\text{for }L,
    \qquad i=0,\ldots,N.
  \]
  In both cases, $0\le h_0\le\cdots\le h_N\le1$, and the definitions of $\underline{j}$ and
  $\overline{\jmath}$ coincide with those of the theorem.
  For $U$, the right-hand side of~\eqref{eq:certificate-breakpoints}
  is precisely $\riskUpper$ in~\eqref{eq:held-out-upper-dual}. For
  $L$, we have $h_{j-1}=1-b_{N-j+1}$ and
  $h_i-h_{i-1}=b_{N-i+1}-b_{N-i}$, so that the right-hand side
  of~\eqref{eq:certificate-breakpoints} is precisely $\riskLower$
  in~\eqref{eq:held-out-lower-dual}.
  Substituting these two expressions
  into~\eqref{eq:held-out-dual-bounds} shows that, on $\mathcal E$,
  $\riskLower\le\risk\le\riskUpper$ for every $\radius>0$. Since
  $\mathcal E$ has probability at least $1-\beta$, this
  proves~\eqref{eq:held-out-certificate}.
\end{proof}

\subsection{Worst-case expected loss without held-out data}
\label{app:no-held-out}

As in the proof of \cref{thm:held-out}, we first bound the order statistics
and then deduce simultaneous confidence bands for a distribution function.
In contrast to \cref{thm:held-out}, the hypothesis is learned from the \emph{same} samples used to construct
the bands.

\subsubsection{An auxiliary compression function}

Let $\dataset$ consist of $N\ge1$ i.i.d.\ samples from $\P$. Suppose
that $\compression$ is stable and
$\algorithm$ satisfies reconstruction~\eqref{eq:reconstruction}.
Consider a jointly universally measurable map $(h,\sample)\mapsto
X_h(\sample)$ from $\hypothesisSpace\times\sampleSpace$ to $[0,+\infty]$.
For $t\ge0$ and $u\in\R$, define
\[
  F_h(t)\coloneqq \P\{X_h(\sample)\le t\},
  \qquad
  F_h^{-1}(u)\coloneqq \inf\{t\ge0:F_h(t)\ge u\},
\]
where $\sample\sim\P$ is independent of $\dataset$ and $\inf\varnothing=+\infty$.
Our goal is to bound
$F_{h_\dataset}$, where $h_\dataset=\algorithm(\dataset)$.
For every finite $t\ge0$ and $u\in\R$, monotonicity and right-continuity
of $F_h$ give
\begin{equation}\label{eq:compression-quantile-equivalence}
  F_h^{-1}(u)\le t\quad\Longleftrightarrow\quad u\le F_h(t).
\end{equation}
As in \cref{lem:risk-profile-measurability}, integration with respect to
$\sample$ gives joint universal measurability of $(h,t)\mapsto F_h(t)$
and, together with~\eqref{eq:compression-quantile-equivalence}, of
$(h,u)\mapsto F_h^{-1}(u)$.

\paragraph{Probability of change of compression}
Let $C$ be a universally measurable compression function and let $\sample\sim\P$ be
independent of $\dataset$. Following~\citet{campi2023compression}, the probability of change of compression is
the probability that adding $\sample$ to $C(\dataset)$ and compressing
again changes the compressed multiset, i.e.,
\begin{equation}\label{eq:compression-change-probability}
  \phi_C(\dataset)
  \coloneqq
  \P\!\left\{
    C(C(\dataset)\uplus\{\sample\})\ne C(\dataset)
  \right\},
\end{equation}
where $\uplus$ denotes multiset addition.
\citet[Theorem~4]{campi2023compression} showed that, for stable compression functions, the probability of change of compression is
bounded, with high probability, by a function of the size of the
compression.
In the next lemma, we present a weighted version
of~\citet[Theorem~4]{campi2023compression}, which it recovers for the weights
$a_m=\beta/N$; see also~\citet[Eqs.~(46)--(47)]{campi2023compression}. We
prove it with the argument of~\citet[Section~4.1]{paccagnan2026preferent}.

\begin{lemma}[Weighted bound on the probability of change]\label{lem:weighted-scalar-bound}
  Fix $\beta\in(0,1)$ and let the deterministic coefficients
  $0\le b_0\le\cdots\le b_N=1$ satisfy~\eqref{eq:general-calibration}
  for some deterministic nonnegative weights $a_0,\ldots,a_{N-1}$ with
  $\sum_{m=0}^{N-1}a_m\le\beta$.
  For every universally measurable compression
  function $C$ satisfying
  stability~\eqref{eq:preference}, we have
  \begin{equation}\label{eq:weighted-scalar-bound}
    \P^N\{\phi_C(\dataset)>b_{|C(\dataset)|}\}\le\beta.
  \end{equation}
\end{lemma}

\begin{proof}
  We follow closely \citet[Section~4.1]{paccagnan2026preferent}, who prove the
  statement for $a_m=\beta/N$. We first consider distributions without
  atoms (Step~1) and then reduce the general case to this one
  (Step~2).

  \medskip
  \textbf{Step 1. Distributions without atoms.}
  Suppose that $\P(\{\sample\})=0$ for every $\sample\in\sampleSpace$.
  Let $\dataset_m\coloneqq\{\sample_1,\ldots,\sample_m\}$ for
  $m=0,\ldots,N$ and define
  \[
    p_{j,m}\coloneqq\P^m\!\left\{C(\dataset_m)=\dataset_j,\
      \phi_C(\dataset_m)>b_j\right\},
    \qquad 0\le j\le m\le N,
  \]
  with $\phi_C(\dataset_m)$ as
  in~\eqref{eq:compression-change-probability} for the multiset
  $\dataset_m$.
  \citet[Section~4.1 and Appendix~A]{paccagnan2026preferent} establish the
  following three relations for the coefficients $b_j=b(j;N,\beta)$
  in~\eqref{eq:boundary}. Their proofs use no property of
  $b_0,\ldots,b_N$ other than $b_N=1$ and thus apply verbatim, so that
  \[
    \P^N\{\phi_C(\dataset)>b_{|C(\dataset)|}\}
    =\sum_{j=0}^{N-1}\binom Nj p_{j,N},
    \qquad
    \sum_{j=0}^m\binom mj p_{j,m}\le1,
    \qquad
    p_{j,m+1}\le(1-b_j)\,p_{j,m},
  \]
  for all $0\le j\le m\le N$, with $m<N$ in the last inequality.
  Fix $j<N$. Iterating the last inequality gives
  $p_{j,N}\le(1-b_j)^{N-m}p_{j,m}$ for every $m=j,\ldots,N-1$.
  If $b_j<1$, multiplying~\eqref{eq:general-calibration} by
  $\binom Nj p_{j,N}$ and using $a_m\ge0$ thus yields
  \[
    \binom Nj p_{j,N}
    \le\sum_{m=j}^{N-1}a_m\binom mj(1-b_j)^{-(N-m)}p_{j,N}
    \le\sum_{m=j}^{N-1}a_m\binom mj p_{j,m}.
  \]
  If $b_j=1$, then $p_{j,N}=0$ and the same bound holds. Summing over
  $j$ and using $a_m\ge0$, we conclude that
  \[
    \P^N\{\phi_C(\dataset)>b_{|C(\dataset)|}\}
    =\sum_{j=0}^{N-1}\binom Nj p_{j,N}
    \le\sum_{m=0}^{N-1}a_m\sum_{j=0}^m\binom mj p_{j,m}
    \le\sum_{m=0}^{N-1}a_m\le\beta.
  \]

  \medskip
  \textbf{Step 2. Arbitrary distributions.}
  The reduction of the general case to Step~1 is identical to that
  in~\citet[Appendix~B]{paccagnan2026preferent}. This
  proves~\eqref{eq:weighted-scalar-bound}.
\end{proof}

\paragraph{Definition of an auxiliary compression}
We construct an auxiliary compression $C_\eta$.
To build $C_\eta(\dataset)$, we start with $\compression(\dataset)$
and consider the remaining samples in increasing order of $X_{h_\dataset}$.
If we have retained $j<N$ samples so far, we add the next sample
$\sample$ if $X_{h_\dataset}(\sample)\le F_{h_\dataset}^{-1}(b_j+\eta)$
and stop otherwise. Thus, $C_\eta(\dataset)=\dataset$ if and only if
all the quantile bounds hold.

Before formalizing the construction, we explain why this auxiliary
compression allows us to bound the probability of violating any of
the quantile bounds.
Suppose that $C_\eta(\dataset)$ contains exactly $j<N$ samples.
Then, by construction, the first discarded sample violates the quantile bound $F_{h_\dataset}^{-1}(b_j+\eta)$.
As we show below, if a
fresh sample $\sample\sim\P$ satisfies
$X_{h_\dataset}(\sample)\le F_{h_\dataset}^{-1}(b_j+\eta)$, then
compressing $C_\eta(\dataset)\uplus\{\sample\}$ yields a multiset
different from $C_\eta(\dataset)$.
Conditional on $\dataset$, this inequality holds with
probability at least $b_j+\eta$, so that
$\phi_{C_\eta}(\dataset)\ge b_j+\eta>b_j$. Since $C_\eta$ is
stable, \cref{lem:weighted-scalar-bound} then implies that the
probability of violating any of the quantile bounds is at most $\beta$.

\begin{figure}[tb]
  \centering
  \begingroup
\colorlet{cxBlue}{0072B2}
\colorlet{cxStop}{D55E00}
\definecolor{cxInk}{HTML}{1D2832}
\definecolor{cxGray}{HTML}{69757F}
\tikzexternalenable
\tikzsetnextfilename{intuition_compression_preference}
\begin{tikzpicture}[
  x=1cm,y=1cm,scale=1.12,transform shape,font=\small,text=cxInk,
  cxBound/.style={draw=cxInk,line width=1pt,line join=round},
  cxGhost/.style={draw=cxGray!73,line width=.8pt,dash pattern=on 2.6pt off 1.8pt},
  cxTick/.style={font=\footnotesize,anchor=base},
  cxGuide/.style={draw=cxInk!63,line width=.5pt}
]
\draw[cxBound] (.26,4.58) -- (.55,4.58) -- (.55,4.74) -- (.84,4.74);
\node[anchor=west] at (.92,4.66) {$F_h^{-1}(b_{k+i-1}+\eta)$};
\fill[cxBlue] (5.10,4.66) circle[radius=2.8pt];
\node[anchor=west] at (5.20,4.66) {Retained};
\fill[cxStop] (8.10,4.78) -- (8.22,4.66) -- (8.10,4.54) -- (7.98,4.66) -- cycle;
\node[anchor=west] at (8.22,4.66) {First violation};
\draw[cxGray,fill=white,line width=.9pt] (11.96,4.66) circle[radius=2.65pt];
\node[anchor=west] at (12.06,4.66) {Not tested};
\foreach \panel/\shift in {0/0,1/7.70}{
  \begin{scope}[xshift=\shift cm,x=.94cm]
    \node[anchor=base] at (3.5,3.87)
      {\ifnum\panel=0\relax\textbf{(a)}\enspace Original multiset $U$%
       \else\textbf{(b)}\enspace $V=U\setminus\{\sample_{(4)}\}$\fi};
    \fill[cxBlue!6] (0,0) -- (0,.82) -- (1,.82) -- (1,1.29)
      -- (2,1.29) -- (2,1.75) -- (3,1.75) -- (3,0) -- cycle;
    \draw[cxBound] (0,.82) -- (1,.82) -- (1,1.29) -- (2,1.29)
      -- (2,1.75) -- (3,1.75) -- (3,2.06) -- (4,2.06);
    \draw[cxGhost] (4,2.06) -- (4,3.06) -- (5,3.06) -- (5,3.34) -- (6,3.34);
    \ifnum\panel=0\relax
      \draw[cxGhost] (6,3.34) -- (6,3.60) -- (7,3.60);
    \fi
    \draw[cxGuide,-latex] (0,0) -- (7.22,0);
    \draw[cxGuide,-latex] (0,0) -- (0,3.60);
    \node[anchor=west] at (.06,3.23) {$X_h(\sample)$};
    \foreach \id/\y in {1/.38,2/.79,3/1.35}{
      \draw[cxBlue,line width=1.1pt] (\id-.5,0) -- (\id-.5,\y);
      \fill[cxBlue] (\id-.5,\y) circle[radius=2.8pt];
      \node[cxTick,text=cxBlue!86!black] at (\id-.5,-.39) {$\sample_{(\id)}$};
    }
    \ifnum\panel=0\relax
      \def\rejected{4}\def\heightval{2.34}
      \def\rest{5/4.5/2.62,6/5.5/2.84,7/6.5/3.09}
    \else
      \def\rejected{5}\def\heightval{2.62}
      \def\rest{6/4.5/2.84,7/5.5/3.09}
    \fi
    \draw[cxStop!65,line width=1pt] (3.5,0) -- (3.5,2.04);
    \draw[cxStop,line width=1.5pt] (3.5,2.08) -- (3.5,\heightval);
    \fill[cxStop] (3.5,\heightval) ++(0,.12)
       -- ++(.128,-.12) -- ++(-.128,-.12) -- ++(-.128,.12) -- cycle;
    \node[cxTick,text=cxStop!85!black] at (3.5,-.39) {$\sample_{(\rejected)}$};
    \foreach \id/\pos/\y in \rest{
      \draw[cxGray!50,line width=.75pt] (\pos,0) -- (\pos,\y);
      \draw[cxGray,fill=white,line width=.9pt] (\pos,\y) circle[radius=2.65pt];
      \node[cxTick,text=cxGray] at (\pos,-.39) {$\sample_{(\id)}$};
    }
    \draw[cxBlue,line width=.7pt] (.06,-.54)--(.06,-.68)--(2.94,-.68)--(2.94,-.54);
  \end{scope}
}
\node at (7.22,-1.21)
  {$C_\eta(U)=C_\eta(V)=\compression(U)\uplus
       \textcolor{cxBlue!86!black}{\{\sample_{(1)},\sample_{(2)},\sample_{(3)}\}}$};
\end{tikzpicture}
\tikzexternaldisable
\endgroup
  \caption{Auxiliary compression $C_\eta$ and stability for $N=|U|=9$ and $k=2$.
  In (a), the first three ordered values of $X_h$ outside $\compression(U)$
  satisfy their quantile bounds. The fourth exceeds $F_h^{-1}(b_5+\eta)$,
  so $C_\eta(U)$ contains $k+q=5$ samples. In (b), deleting $\sample_{(4)}$
  moves $\sample_{(5)}$ into the fourth position, where it exceeds the
  same bound. The compression is therefore unchanged. Sample labels
  refer to the original order in $U$, while $i$ denotes the current rank.
  Dashed steps show the bounds for the untested samples.}
  \label{fig:compression-preference}
\end{figure}
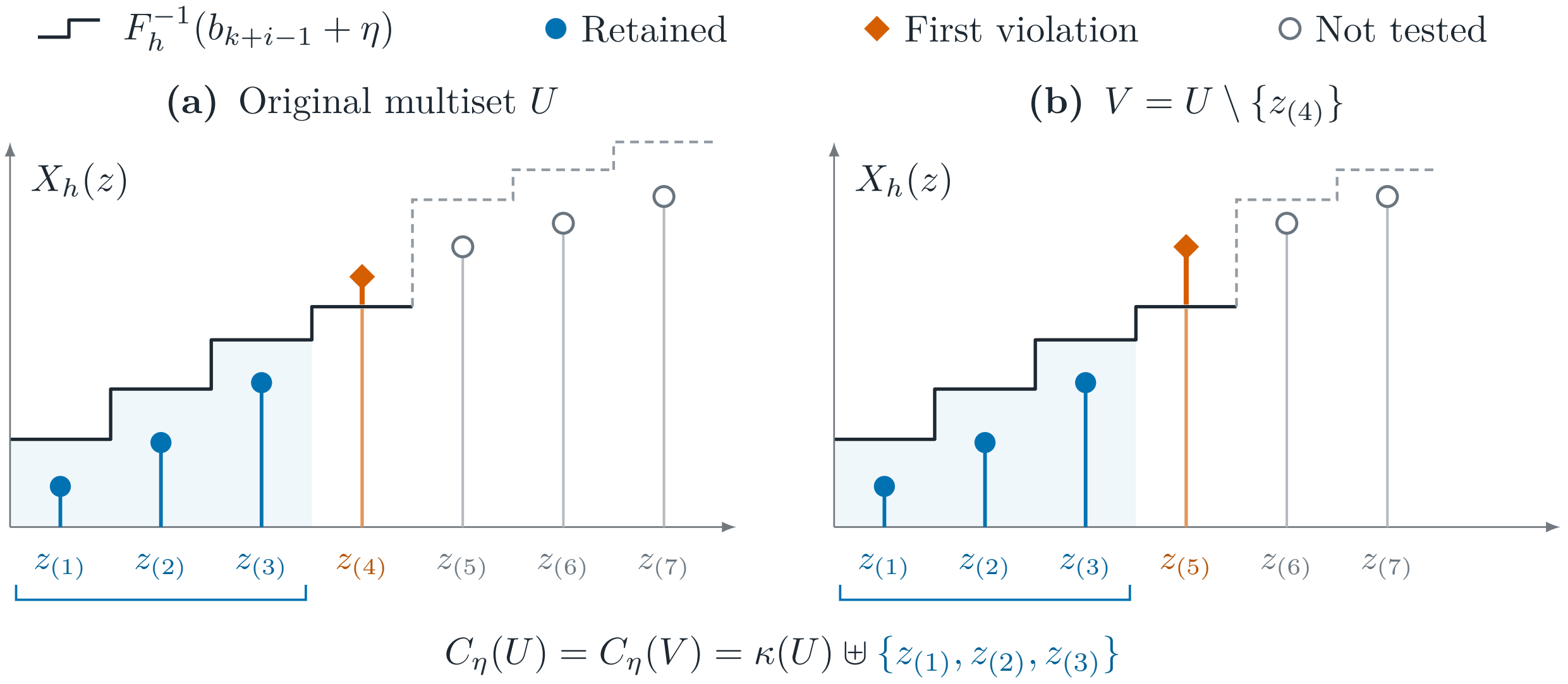

We are now ready to define $C_\eta(\dataset)$ formally.
Fix $N$, coefficients $b_0,\ldots,b_N$ as in
\cref{lem:weighted-scalar-bound}, and $\eta>0$.
Given a finite multiset $U$, set $h=\algorithm(U)$ and
$k=|\compression(U)|$, and define $C_\eta$ as follows.
If $k\ge N$, set $C_\eta(U)=U$. Otherwise, (i) order\footnote{Break ties by a fixed
measurable total order on $\sampleSpace$.}
the $|U|-k$ samples outside $\compression(U)$ as
$\sample_{(1)},\ldots,\sample_{(|U|-k)}$ so that
$X_h(\sample_{(1)})\le\cdots\le X_h(\sample_{(|U|-k)})$
and (ii) take the largest $q\in\{0,\ldots,\min(|U|-k,N-k)\}$ such that
\begin{equation}\label{eq:compression-quantile-bounds}
  X_h(\sample_{(i)})\le F_h^{-1}(b_{k+i-1}+\eta)
  \qquad\text{for every }i=1,\ldots,q.
\end{equation}
As illustrated in \cref{fig:compression-preference}(a), we extend
$\compression(U)$ by the first $q$ samples in this order and set
\[
  C_\eta(U)\coloneqq\compression(U)\uplus\{\sample_{(1)},\ldots,\sample_{(q)}\}.
\]
The map $C_\eta$ is universally measurable since, for each input size,
the ordering and the choice of $q$ require only finitely many
measurable comparisons.
We now study the properties of this compression function.

\Needspace{9\baselineskip}
\begin{lemma}[Stability and reconstruction]\label{lem:extended-preference}
  The auxiliary compression $C_\eta$ is stable and satisfies reconstruction.
\end{lemma}
\begin{proof}
  We prove the two properties separately.

  \textbf{Reconstruction}. Since $\compression(U)\subseteq C_\eta(U)\subseteq U$,
  stability of $\compression$ gives
  $\compression(C_\eta(U))=\compression(U)$. Hence, by
  reconstruction~\eqref{eq:reconstruction},
  \[
    \algorithm(C_\eta(U))
    =\algorithm(\compression(C_\eta(U)))
    =\algorithm(\compression(U))
    =\algorithm(U).
  \]

  \textbf{Stability}. Suppose $C_\eta(U)\subseteq V\subseteq U$.
  We seek to prove that $C_\eta(V)=C_\eta(U)$.
  Since $\compression(U)\subseteq V$, stability~\eqref{eq:preference}
  and reconstruction~\eqref{eq:reconstruction} give
  $\compression(V)=\compression(U)$ and $h=\algorithm(U)=\algorithm(V)$.
  In particular, $k=|\compression(U)|=|\compression(V)|$.
  If $C_\eta(U)=U$, then $V=U$. Otherwise, recall that
  $\sample_{(1)},\ldots,\sample_{(|U|-k)}$ are the ordered samples in
  $U\setminus\compression(U)$. Since
  $V\setminus\compression(V)\subseteq U\setminus\compression(U)$ and the
  ordering is unchanged, the ordered samples in $V\setminus\compression(V)$
  form a subsequence of this list. Moreover, since $C_\eta(U)\subseteq V$,
  the first $q$ elements of this subsequence are precisely
  $\sample_{(1)},\ldots,\sample_{(q)}$ and satisfy the quantile bounds
  in~\eqref{eq:compression-quantile-bounds} also for $V$.
  We now distinguish two cases.
  \begin{itemize}
  \item
  If $k+q=N$, then $q$ achieves its maximum admissible value $N-k$
  on both $U$ and $V$, so $C_\eta(V)=C_\eta(U)$.

  \item
  Suppose now that $k+q<N$. Since $C_\eta(U)\ne U$, we have $q<|U|-k$.
  If $V\setminus\compression(V)$ contains more than $q$ samples, then,
  by the subsequence property above, its sample at position $q+1$ is
  $\sample_{(r)}$ for some $r\ge q+1$. Thus,
  \[
    X_h(\sample_{(r)})\ge X_h(\sample_{(q+1)})
    > F_h^{-1}(b_{k+q}+\eta),
  \]
  where the first inequality follows from the ordering and the second
  from the maximality of $q$ in~\eqref{eq:compression-quantile-bounds}.
  Thus the ordered list of samples in $V\setminus\compression(V)$ either
  ends at position $q$ or violates the quantile bound at position $q+1$
  (see \cref{fig:compression-preference}(b)). In either case,
  \[
    C_\eta(V)=\compression(V)\uplus\{\sample_{(1)},\ldots,\sample_{(q)}\}
    =C_\eta(U).
  \]
  \end{itemize}
  This proves stability and concludes the proof.
\end{proof}

\FloatBarrier

\subsubsection{Simultaneous CDF bounds under compression}

We first bound the order statistics of $X_{h_\dataset}$ over the samples
outside $\compression(\dataset)$. Since $h_\dataset$ is learned from
$\dataset$, we cannot treat these values as independent draws from
$F_{h_\dataset}$. Instead, we use $C_\eta$ to relate the failure of
any of the quantile bounds in~\eqref{eq:compression-quantile-bounds}
to the probability of change of compression.

\begin{lemma}[Order statistics under compression]
\label{lem:compression-order-statistics}
  Let $k=|\compression(\dataset)|$ and let
  $X_{(1)}\le\cdots\le X_{(N-k)}$ be the ordered values of
  $X_{h_\dataset}(\sample_i)$ for
  $\sample_i\in\dataset\setminus\compression(\dataset)$.
  Fix $\beta\in(0,1)$ and let the deterministic coefficients
  $0\le b_0\le\cdots\le b_N=1$ satisfy~\eqref{eq:general-calibration}
  for some deterministic nonnegative weights $a_0,\ldots,a_{N-1}$ with
  $\sum_{m=0}^{N-1}a_m\le\beta$.
  Then the following two bounds hold separately:
  \begin{align}
    \P^N\!\left\{X_{(i)}\le F_{h_\dataset}^{-1}(b_{k+i-1}+\eta)
      \text{ for all }i=1,\ldots,N-k\text{ and }\eta>0\right\}
      &\ge1-\beta, \label{eq:compression-order-upper}\\
    \P^N\!\left\{X_{(i)}\ge F_{h_\dataset}^{-1}(1-b_{N-i}-\eta)
      \text{ for all }i=1,\ldots,N-k\text{ and }\eta>0\right\}
      &\ge1-\beta. \label{eq:compression-order-lower}
  \end{align}
\end{lemma}
\begin{proof}
  We divide the proof into three steps.

  \textbf{Step 1. Quantile bounds for a fresh sample.}
  For any fixed $h$ and $a\in[0,1]$, a fresh sample $\sample\sim\P$
  satisfies
  \begin{equation}\label{eq:compression-fresh-quantiles}
    \P\{X_h(\sample)\le F_h^{-1}(a)\}\ge a,
    \qquad
    \P\{X_h(\sample)\ge F_h^{-1}(1-a)\}\ge a.
  \end{equation}
  Indeed, by the quantile transform in the proof of
  \cref{lem:held-out-cdf-bounds}, $X_h(\sample)$ has the same distribution
  as $F_h^{-1}(W)$ for $W\sim\mathrm{Unif}(0,1)$. By monotonicity of
  $F_h^{-1}$, the two inequalities follow from the events $\{W\le a\}$
  and $\{W\ge1-a\}$, respectively.
  In particular, if $F_h^{-1}(1-a)=+\infty$, then $F_h^{-1}(W)=+\infty$
  on $\{W\ge1-a\}$, so $\P\{X_h(\sample)=+\infty\}\ge a$.

  \medskip
  \textbf{Step 2. Upper bound.}
  Fix $\eta>0$. We divide the proof into various steps.
  \begin{enumerate}[leftmargin=*,nosep,itemsep=\smallskipamount]
    \item By construction, $C_\eta(\dataset)=\dataset$ if and only if
      \[
        X_{(i)}\le F_{h_\dataset}^{-1}(b_{k+i-1}+\eta)
        \qquad\text{for every }i=1,\ldots,N-k.
      \]
      This includes the case $k=N$, when the inequalities hold vacuously.

    \item Suppose now that $V=C_\eta(\dataset)$ has size $j<N$.
      Since $j-k$ samples outside $\compression(\dataset)$ were retained,
      the first rejected sample satisfies
      \[
        X_{(j-k+1)}>F_{h_\dataset}^{-1}(b_j+\eta).
      \]
      In particular, $b_j+\eta\le1$, since otherwise the quantile would be
      $+\infty$. We claim that for every $\sample\in\sampleSpace$,
      \begin{equation}\label{eq:compression-fresh-change}
        X_{h_\dataset}(\sample)\le F_{h_\dataset}^{-1}(b_j+\eta)
        \quad\Longrightarrow\quad
        C_\eta(V\uplus\{\sample\})\ne V.
      \end{equation}

      We prove~\eqref{eq:compression-fresh-change} by contraposition.
      Suppose that $C_\eta(V\uplus\{\sample\})=V$.

      We first show that compressing $V\uplus\{\sample\}$ uses the same
      compression $\compression(\dataset)$ and the same hypothesis
      $h_\dataset$ as compressing $\dataset$.
      Indeed, by construction, $\compression(U)\subseteq C_\eta(U)$ for every
      finite multiset $U$. Hence,
      $\compression(V\uplus\{\sample\})\subseteq C_\eta(V\uplus\{\sample\})=V
      \subseteq V\uplus\{\sample\}$ and
      $\compression(\dataset)\subseteq C_\eta(\dataset)=V\subseteq\dataset$,
      so that stability~\eqref{eq:preference} gives
      $
        \compression(V\uplus\{\sample\})=\compression(V)=\compression(\dataset).
      $
      Thus, $|\compression(V\uplus\{\sample\})|=k$ and, by
      reconstruction~\eqref{eq:reconstruction},
      $\algorithm(V\uplus\{\sample\})=\algorithm(\dataset)=h_\dataset$.

      It remains to show that
      $X_{h_\dataset}(\sample)>F_{h_\dataset}^{-1}(b_j+\eta)$.
      Since \(C_\eta(V \uplus \{z\}) = V\) by assumption, \(z\) is the only
      discarded sample and therefore the last of the \(j+1-k\) ordered samples
      outside \(\kappa(V)\), which we denote by
      $\sample_{(1)},\ldots,\sample_{(j+1-k)}$. Since $C_\eta$ retains the
      first $j-k$ of these samples, they satisfy the bounds
      in~\eqref{eq:compression-quantile-bounds} for $i=1,\ldots,j-k$, i.e.,
      $X_{h_\dataset}(\sample_{(i)})\le F_{h_\dataset}^{-1}(b_{k+i-1}+\eta)$.
      If $\sample$ also satisfied
      $X_{h_\dataset}(\sample)\le F_{h_\dataset}^{-1}(b_{k+i-1}+\eta)$
      for $i=j-k+1$, then, since $j+1\le N$, $C_\eta$ would retain all of
      $V\uplus\{\sample\}$, contradicting $C_\eta(V\uplus\{\sample\})=V$.
      This shows that
      \[
        X_{h_\dataset}(\sample)
        > F_{h_\dataset}^{-1}\bigl(b_{k+(j-k+1)-1}+\eta\bigr)
        = F_{h_\dataset}^{-1}(b_j+\eta),
      \]
      and thus proves~\eqref{eq:compression-fresh-change}.

    \item We now show that if $|C_\eta(\dataset)|=j<N$, then the probability
      of change of compression satisfies $\phi_{C_\eta}(\dataset)\ge b_j+\eta>b_j$.
      Conditional on $\dataset$, the
      multiset $V=C_\eta(\dataset)$, the hypothesis $h_\dataset$ and the
      index $j$ are fixed. For a fresh sample $\sample\sim\P$ independent
      of $\dataset$, we obtain from~\eqref{eq:compression-change-probability} that
      \[
        \begin{aligned}
          \phi_{C_\eta}(\dataset)
          &=\P\!\left\{C_\eta(V\uplus\{\sample\})\ne V\right\}\\
          \overset{\mathclap{\text{\eqref{eq:compression-fresh-change}}}}&{\ge}
          \P\!\left\{X_{h_\dataset}(\sample)\le
            F_{h_\dataset}^{-1}(b_j+\eta)\right\}\\
          \overset{\mathclap{\text{\eqref{eq:compression-fresh-quantiles}}}}&{\ge}
          b_j+\eta>b_j.
        \end{aligned}
      \]

    \item Combining~(i) and~(iii), we have
      \[
        \begin{aligned}
          \MoveEqLeft[1]
            \left\{\dataset:\exists i\in\{1,\ldots,N-k\},\
            X_{(i)}>F_{h_\dataset}^{-1}(b_{k+i-1}+\eta)\right\}\\[3pt]
          \overset{\mathclap{\text{(i)}}}&{=}
            \left\{\dataset:C_\eta(\dataset)\ne\dataset\right\}\\[3pt]
          &=
            \left\{\dataset:|C_\eta(\dataset)|<N\right\}\\[3pt]
          \overset{\mathclap{\text{(iii)}}}&{\subseteq}
            \left\{\dataset:\phi_{C_\eta}(\dataset)
              \ge b_{|C_\eta(\dataset)|}+\eta\right\}\\[3pt]
          &\subseteq
            \left\{\dataset:\phi_{C_\eta}(\dataset)
              >b_{|C_\eta(\dataset)|}\right\}.
        \end{aligned}
      \]
      Since $C_\eta$ satisfies stability by \cref{lem:extended-preference},
      the above inclusions and \cref{lem:weighted-scalar-bound} give
      \[
        \P^N\!\left\{\exists i\in\{1,\ldots,N-k\},\
          X_{(i)}>F_{h_\dataset}^{-1}(b_{k+i-1}+\eta)\right\}
        \le \P^N\!\left\{\phi_{C_\eta}(\dataset)>b_{|C_\eta(\dataset)|}\right\}
        \le\beta.
      \]
      Taking complements thus gives
      \[
        \P^N\!\left\{
          X_{(i)}\le F_{h_\dataset}^{-1}(b_{k+i-1}+\eta)
          \quad\forall i=1,\ldots,N-k
        \right\}\ge1-\beta.
      \]

    \item It remains to show that the bounds hold simultaneously
      for all $\eta>0$. For every $\eta>0$, define
      \[
        A_\eta\coloneqq\{\dataset:C_\eta(\dataset)=\dataset\}
        \overset{\text{(i)}}{=}
        \left\{\dataset:
          X_{(i)}\le F_{h_\dataset}^{-1}(b_{k+i-1}+\eta)
          \quad\forall i=1,\ldots,N-k
        \right\}.
      \]
      By monotonicity of $F_{h_\dataset}^{-1}$, we have
      $A_{\eta'}\subseteq A_\eta$ whenever $0<\eta'\le\eta$. Hence,
      the sets $A_{1/l}$ decrease in $l$, and the event
      in~\eqref{eq:compression-order-upper} is
      $\bigcap_{\eta>0}A_\eta=\bigcap_{l=1}^\infty A_{1/l}$.
      By continuity of probability from
      above~\citep[Theorem~1.1.1(iv)]{durrett2019probability},
      \[
        \P^N\!\left(\bigcap_{\eta>0}A_\eta\right)
        =\lim_{l\to\infty}\P^N(A_{1/l})
        \overset{\text{(iv)}}{\ge}1-\beta,
      \]
      which proves~\eqref{eq:compression-order-upper}.
  \end{enumerate}

  \medskip
  \textbf{Step 3. Lower bound.}
  We prove~\eqref{eq:compression-order-lower} by applying
  \eqref{eq:compression-order-upper} to a strictly decreasing transformation
  of $X_h$. Specifically, to reverse the order, let $r(x)=1/(1+x)$
  for finite $x\ge0$ and
  $r(+\infty)=0$. Set $Y_h(\sample)=r(X_h(\sample))$ and denote its
  distribution function by $H_h$. Since $r$ is strictly decreasing,
  the ordered values of $Y_{h_\dataset}$ outside $\compression(\dataset)$
  are $r(X_{(N-k)}),\ldots,r(X_{(1)})$.
  Applying~\eqref{eq:compression-order-upper}
  to $Y_h$ gives, with probability at least $1-\beta$,
  \[
    r(X_{(i)})\le H_{h_\dataset}^{-1}(b_{N-i}+\eta)
    \qquad\text{for all }i=1,\ldots,N-k\text{ and }\eta>0.
  \]

  To relate the two quantiles, observe that for every $a\in[0,1]$,
  \[
    \begin{aligned}
      H_h\bigl(r(F_h^{-1}(1-a))\bigr)
      &=\P\!\left\{r(X_h(\sample))\le r(F_h^{-1}(1-a))\right\}\\
      &=\P\!\left\{X_h(\sample)\ge F_h^{-1}(1-a)\right\}\\
      \overset{\mathclap{\text{\eqref{eq:compression-fresh-quantiles}}}}&{\ge} a.
    \end{aligned}
  \]
  Thus $H_h^{-1}(a)\le r(F_h^{-1}(1-a))$.
  Now, set $a=b_{N-i}+\eta$. We may assume without loss of generality
  that $a<1$, since otherwise the corresponding inequality
  in~\eqref{eq:compression-order-lower} reduces to $X_{(i)}\ge0$. We then have
  \[
    r(X_{(i)})\le H_{h_\dataset}^{-1}(a)
      \le r\bigl(F_{h_\dataset}^{-1}(1-a)\bigr),
  \]
  so $X_{(i)}\ge F_{h_\dataset}^{-1}(1-a)=F_{h_\dataset}^{-1}(1-b_{N-i}-\eta)$.
  This proves~\eqref{eq:compression-order-lower}.
\end{proof}

\Needspace{13\baselineskip}
We now deduce simultaneous CDF bounds as in the proof of
\cref{lem:held-out-cdf-bounds}. At a threshold $t$, the first ordered
value strictly above $t$ gives the upper bound, and the last ordered
value at most $t$ gives the lower bound.

\begin{lemma}[Simultaneous CDF bounds under compression]
\label{lem:compression-cdf}
  With the notation of \cref{lem:compression-order-statistics}, define
  \[
    n(t)\coloneqq
    \sum_{\sample_i\in\dataset\setminus\compression(\dataset)}
      \ind\{X_{h_\dataset}(\sample_i)\le t\},\qquad t\ge0.
  \]
  Fix $\beta\in(0,1)$ and let the deterministic coefficients
  $0\le b_0\le\cdots\le b_N=1$ satisfy~\eqref{eq:general-calibration}
  for some deterministic nonnegative weights $a_0,\ldots,a_{N-1}$ with
  $\sum_{m=0}^{N-1}a_m\le\beta$.
  Then the following two bounds hold separately:
  \begin{align}
    \P^N\!\left\{F_{h_\dataset}(t)\le b_{k+n(t)}
      \text{ for every }t\ge0\right\}&\ge1-\beta, \label{eq:compression-cdf-upper}\\
    \P^N\!\left\{F_{h_\dataset}(t)\ge 1-b_{N-n(t)}
      \text{ for every }t\ge0\right\}&\ge1-\beta. \label{eq:compression-cdf-lower}
  \end{align}
\end{lemma}
\begin{proof}
  We prove the two bounds separately, using~\eqref{eq:compression-order-upper}
  and~\eqref{eq:compression-order-lower} of \cref{lem:compression-order-statistics},
  respectively.
  The two events are measurable since $F_{h_\dataset}$ and $n$ are
  right-continuous, so it suffices to check the bounds at nonnegative
  rational thresholds. We use the equivalence~\eqref{eq:compression-quantile-equivalence}
  in both directions.

  \textbf{Upper bound}. On the event in~\eqref{eq:compression-order-upper},
  fix $t\ge0$. If $n(t)=N-k$, then $b_{k+n(t)}=b_N=1$.
  Otherwise, taking $i=n(t)+1$ gives, for every $\eta>0$,
  \[
    t<X_{(n(t)+1)}\le F_{h_\dataset}^{-1}(b_{k+n(t)}+\eta),
    \qquad\text{so that}\qquad F_{h_\dataset}(t)<b_{k+n(t)}+\eta.
  \]
  Letting $\eta\downarrow0$ gives $F_{h_\dataset}(t)\le b_{k+n(t)}$
  for every $t\ge0$, proving~\eqref{eq:compression-cdf-upper}.

  \textbf{Lower bound}. On the event in~\eqref{eq:compression-order-lower},
  fix $t\ge0$. If $n(t)=0$, then $1-b_{N-n(t)}=1-b_N=0$.
  Otherwise, taking $i=n(t)$ gives, for every $\eta>0$,
  \[
    F_{h_\dataset}^{-1}(1-b_{N-n(t)}-\eta)\le X_{(n(t))}\le t,
    \qquad\text{so that}\qquad F_{h_\dataset}(t)\ge1-b_{N-n(t)}-\eta.
  \]
  Letting $\eta\downarrow0$ gives $F_{h_\dataset}(t)\ge1-b_{N-n(t)}$
  for every $t\ge0$, proving~\eqref{eq:compression-cdf-lower}.
\end{proof}

\subsubsection{Proof of~\cref{thm:no-held-out}}

\begin{proof}[Proof of~\cref{thm:no-held-out}]
  We follow the four steps of the proof of \cref{thm:held-out}.
  Step~1 is identical, and Steps~3 and~4 are identical up to changes
  in notation (with $N-k$ samples
  in place of $N$ and $U(t)=b_{k+n(t)}$ in place of $b_{n(t)}$, and with
  $L(t)=1-b_{N-n(t)}$ unchanged).
  We therefore only detail Step~2, where we apply
  \cref{lem:compression-cdf} in place of \cref{lem:held-out-cdf-bounds}.

  \medskip
  \textbf{Step 2. Simultaneous bounds on the risk profile.}
  Take $X_h(\sample)=\costToFailure$. By
  \cref{lem:risk-profile-measurability}, this map is jointly universally
  measurable and $F_h=G_h$. With the ordering in the theorem, we have
  $k=|\compression(\dataset)|$ and
  \[
    n(t)=\#\{i\in\{1,\ldots,N-k\}:d_i\le t\},\qquad t\ge0.
  \]
  By Step~1, we may apply both bounds in \cref{lem:compression-cdf}
  with $b_j=b(j;N,\beta/2)$ and failure probability $\beta/2$ for each
  bound. By a union bound, the event
  \begin{equation}\label{eq:compression-profile-event}
    \mathcal E\coloneqq\left\{
      1-b_{N-n(t)}\le G_{h_\dataset}(t)\le b_{k+n(t)}
      \text{ for every }t\ge0\right\}
  \end{equation}
  has probability at least $1-\beta$.
  For $k<N$, Steps~3 and~4 applied to the realized hypothesis
  $h_\dataset$ on $\mathcal E$ yield~\eqref{eq:compression-certificate}
  simultaneously for all $\radius>0$.
  If $k=N$, then $d_1=+\infty$ and $b_N=1$, so
  \eqref{eq:compression-certificate} reduces to
  $0\le\risk[h_\dataset]\le1$.
\end{proof}

\subsection{Certificates from bounds on the cost to failure}
\label{app:approximate-costs}

We prove the claim of \cref{sec:discussion} that bounds on the costs to
failure continue to deliver certificates.

\begin{proposition}[Certificates from bounds on the cost to failure]
\label{prop:approximate-costs}
\,
\begin{enumerate}
  \item With held-out data: In the setting of~\cref{thm:held-out},
  let $\underline d_i,\overline d_i\in[0,+\infty]$, possibly dependent
  on $\dataset$, satisfy $\underline d_i\le d_i\le\overline d_i$ for
  $i=1,\ldots,N$. Then, with probability at least $1-\beta$ over the
  draw of the dataset $\dataset$, \eqref{eq:held-out-certificate}
  holds simultaneously for all $\radius>0$ also when $\riskUpper$ is
  evaluated at the ordered values of
  $\underline d_1,\ldots,\underline d_N$ and $\riskLower$ at the ordered
  values of $\overline d_1,\ldots,\overline d_N$, in place of
  $d_1,\ldots,d_N$.

  \item Without held-out data: In the setting
  of~\cref{thm:no-held-out}, let
  $\underline d_i,\overline d_i\in[0,+\infty]$, possibly dependent on
  $\dataset$, satisfy $\underline d_i\le d_i\le\overline d_i$ for
  $i=1,\ldots,N-k$. Then, with probability at least $1-\beta$ over the
  draw of the dataset $\dataset$, \eqref{eq:compression-certificate}
  holds simultaneously for all $\radius>0$ also when
  $\riskUpper[\hypothesis_\dataset]$ is evaluated at the ordered values
  of $\underline d_1,\ldots,\underline d_{N-k}$ and
  $\riskLower[\hypothesis_\dataset]$ at the ordered values of
  $\overline d_1,\ldots,\overline d_{N-k}$, in place of
  $d_1,\ldots,d_{N-k}$.
\end{enumerate}
\end{proposition}
\begin{proof}
  We prove statement~(i); the proof of statement~(ii) is fully
  analogous. Let $n(t)\coloneqq\#\{i:d_i\le t\}$ for $t\ge0$. By
  \cref{prop:certificate-closed-form} with $s=N$, $\riskUpper$ and
  $\riskLower$ equal the left-hand side
  of~\eqref{eq:certificate-breakpoints} for the step functions
  $H(t)=b_{n(t)}$ and $H(t)=1-b_{N-n(t)}$, respectively. This
  left-hand side is nondecreasing in $H$ and, since $b_j$ is
  nondecreasing in $j$, both step functions are nondecreasing in $n(t)$.
  Since
  \[
    \#\{i:\overline d_i\le t\}\le n(t)\le\#\{i:\underline d_i\le t\}
    \qquad\text{for every }t\ge0,
  \]
  the replacement does not decrease $\riskUpper$ and does not increase
  $\riskLower$, for every realization of the dataset and every
  $\radius>0$. The statement thus follows from \cref{thm:held-out}.
\end{proof}

\subsection{Largest tolerable shift}
\label{app:tolerable-shift}

We derive the bounds of \cref{sec:discussion} on the largest tolerable
shift
$\radius^\star_{\hypothesis}(\tau)=\sup\{\radius>0:\risk\le\tau\}$.
Here and throughout, suprema over sets of radii are taken in
$[0,+\infty]$, so that $\sup\varnothing=0$.

\begin{proposition}[Largest tolerable shift]
\label{prop:tolerable-shift}
\,
\begin{enumerate}
  \item With held-out data: In the setting of~\cref{thm:held-out},
  with probability at least $1-\beta$ over the draw of the dataset
  $\dataset$, \eqref{eq:tolerable-shift-certificate} holds
  simultaneously for all
  $\tau\in(0,1-b_{N-\overline{\jmath}+1})$.

  \item Without held-out data: In the setting
  of~\cref{thm:no-held-out}, with probability at least $1-\beta$ over
  the draw of the dataset $\dataset$,
  \eqref{eq:tolerable-shift-certificate-compression} holds
  simultaneously for all
  $\tau\in(0,1-b_{N-\overline{\jmath}+1})$.
\end{enumerate}
\end{proposition}
\begin{proof}
  We prove statement~(i); the proof of statement~(ii) is
  analogous. By \cref{thm:held-out}, with probability at least
  $1-\beta$, the certificate~\eqref{eq:held-out-certificate} holds for
  all $\radius>0$. We work on this event.

  Fix $\tau\in(0,1-b_{N-\overline{\jmath}+1})$, and
  set $d_0\coloneqq0$.
  On the event, $\riskUpper\le\tau$ implies $\risk\le\tau$, which in
  turn implies $\riskLower\le\tau$. Hence,
  \[
    \sup\{\radius>0:\riskUpper\le\tau\}
    \le\radius^\star_{\hypothesis}(\tau)
    \le\sup\{\radius>0:\riskLower\le\tau\}.
  \]
  We evaluate the first supremum. We have that $\riskUpper$ is a minimum over $j\in\{\underline{j},\ldots,\overline{\jmath}\}$.
  Its term with $j=\overline{\jmath}$ equals $b_{\overline{\jmath}-1}$,
  since $d_{\overline{\jmath}}=+\infty$ and the numerator is finite. We
  claim that $b_{\overline{\jmath}-1}>\tau$. Indeed, the term with
  $j=\overline{\jmath}$ in $\riskLower$ equals
  $1-b_{N-\overline{\jmath}+1}$, and its other terms diverge as
  $\radius\to+\infty$, so that
  $\riskLower=1-b_{N-\overline{\jmath}+1}$ for all $\radius$ large
  enough. Since
  $\riskLower\le\riskUpper\le b_{\overline{\jmath}-1}$ for every
  $\radius>0$, we conclude that
  $b_{\overline{\jmath}-1}\ge1-b_{N-\overline{\jmath}+1}>\tau$.
  Therefore,
  $\riskUpper\le\tau$ if and only if, for some
  $j\in\{\underline{j},\ldots,\overline{\jmath}-1\}$,
  \[
    \radius
    \le(\tau-b_{j-1})\,d_j+\sum_{i=1}^{j-1}(b_i-b_{i-1})\,d_i
    =\sum_{i=0}^{j-1}(\tau-b_i)(d_{i+1}-d_i)
    \eqqcolon\psi_j,
  \]
  where we define $\psi_j$ by the same sum for every
  $j\in\{0,\ldots,\overline{\jmath}-1\}$.
  Since $\psi_j=0$ for every $j<\underline{j}$, where
  $d_1=\cdots=d_j=0$, the supremum equals
  $\max\{0,\psi_1,\ldots,\psi_{\overline{\jmath}-1}\}$.
  This is precisely the left-hand
  side of~\eqref{eq:tolerable-shift-certificate}, whose term with
  $j=0$ is an empty sum and thus equals zero. The evaluation of the
  second supremum is analogous.
\end{proof}

\subsection{Proofs for~\cref{sec:asymptotics}}
\label{app:rates}

Both proofs hinge on an explicit upper bound on the coefficients
$b(j;N,\beta)$ defined in~\eqref{eq:boundary}.
\citet[Proposition~8]{campi2023compression} derive bounds on
$b(j;N,\beta)-j/N$ that depend on $j$ and are of order
$\sqrt{\log(N)/N}$ uniformly in $j$ for fixed $\beta$.
We establish a simple uniform bound by combining the binomial
reformulation of~\eqref{eq:boundary} in
\citet[Appendix~B.1]{campi2023compression} with Hoeffding's inequality.

\begin{lemma}[Explicit bound on the coefficients]
\label{lem:boundary-explicit}
  For every $N\ge1$, $\beta\in(0,1)$, and $j=0,\ldots,N$,
  \begin{equation}\label{eq:boundary-explicit}
    b(j;N,\beta)\le\frac{j}{N}+\sqrt{\frac{\log(1+N/\beta)}{2N}}.
  \end{equation}
\end{lemma}
\begin{proof}
  The claim is immediate for $j=N$. Fix $j<N$, set $p=b(j;N,\beta)$,
  and let $X$ denote the number of successes in $N$ independent
  Bernoulli trials with success probability $p$, so that
  $X\sim\P=\mathrm{Bin}(N,p)$.
  Multiplying both sides of~\eqref{eq:boundary} by
  \mbox{$N\binom{N}{j}p^{j+1}(1-p)^{N-j}$} and using
  $(1-p)^{N-j}(1-p)^{-(N-m)}=(1-p)^{m-j}$ gives
  \[
    \beta\sum_{m=j}^{N-1}\binom{m}{j}p^{j+1}(1-p)^{m-j}
    =Np\binom{N}{j}p^{j}(1-p)^{N-j}
    =Np\,\P\{X=j\}.
  \]
  The $m$-th summand on the left is the probability that the first $m$
  trials contain exactly $j$ successes and trial $m+1$ is a success.
  For
  $m=j,\ldots,N-1$, these events are disjoint and their union is
  $\{X>j\}$. Hence, $Np\,\P\{X=j\}=\beta\,\P\{X>j\}$ (this is the
  binomial reformulation of~\eqref{eq:boundary}
  in~\citet[Appendix~B.1]{campi2023compression}).
  Consequently,
  \[
    1=\P\{X\le j\}+\frac{Np}{\beta}\P\{X=j\}
    \le\left(1+\frac{N}{\beta}\right)\P\{X\le j\}.
  \]
  Combining this inequality with Hoeffding's
  inequality~\citep{hoeffding1963probability} gives
  \[
    \frac{1}{1+N/\beta}
    \le\P\{X\le j\}
    \le\exp\left(-2N\left(p-\frac{j}{N}\right)_+^2\right).
  \]
  Rearranging proves~\eqref{eq:boundary-explicit}.
\end{proof}

\begin{proof}[Proof of~\cref{cor:rates}]
  We prove both statements simultaneously, for every realization of the
  dataset $\dataset$. Let $k=0$ in the setting of \cref{thm:held-out},
  and let $k=|\compression(\dataset)|$ and $\hypothesis=\hypothesis_\dataset$
  in the setting of \cref{thm:no-held-out}.

  In both settings, let $d_1\le\cdots\le d_{N-k}$ denote the ordered
  costs to failure of the respective theorem and define
  \[
    n(t)\coloneqq\#\{i\in\{1,\ldots,N-k\}:d_i\le t\},
    \qquad t\ge0.
  \]
  As shown in the proofs of \cref{thm:held-out,thm:no-held-out}, the
  certificates are obtained by evaluating the two sides
  of~\eqref{eq:risk-profile-envelope-bounds} at the step functions
  \[
    U(t)\coloneqq b_{k+n(t)},
    \qquad
    L(t)\coloneqq1-b_{N-n(t)},
    \qquad t\ge0.
  \]
  Since $b_j=b(j;N,\beta/2)$, \cref{lem:boundary-explicit} implies that
  \[
    b_j\le\frac{j}{N}+r,
    \qquad
    r\coloneqq\sqrt{\frac{\log(1+2N/\beta)}{2N}},
    \qquad j=0,\ldots,N.
  \]
  Hence, for every $t\ge0$,
  \[
    \begin{aligned}
      U(t)-L(t)
      &=b_{k+n(t)}+b_{N-n(t)}-1\\
      &\le\frac{k+n(t)}{N}+\frac{N-n(t)}{N}+2r-1\\
      &=\frac{k}{N}+2r.
    \end{aligned}
  \]
  Since the averaging operator in~\eqref{eq:risk-profile-envelope-bounds}
  preserves order and constants (including at $\lambda=0$ by the
  convention in \cref{app:setting}), taking the infima
  in~\eqref{eq:risk-profile-envelope-bounds} yields
  \[
    \sup_{\radius>0}\,\bigl(\riskUpper-\riskLower\bigr)
    \le\frac{k}{N}+2r
    =\frac{k}{N}+\sqrt{\frac{2\log(1+2N/\beta)}{N}}.
  \]
  Substituting the respective values of $k$ proves both statements.
\end{proof}

\begin{proof}[Proof of~\cref{cor:empirical-risk}]
  We prove~\eqref{eq:held-out-uniform-error} in Steps~1 and~2 and
  then establish~\eqref{eq:compression-uniform-error} in Step~3.

  \medskip
  \textbf{Step 1. Bounds on the empirical risk profile.}
  Define the empirical risk profile
  \begin{equation}\label{eq:empirical-profile-count}
    \widehat G_{\hypothesis}(t)\coloneqq
    \frac{1}{N}\sum_{i=1}^N
      \ind\{\costToFailure[\hypothesis][\sample_i]\le t\},
    \qquad t\ge0.
  \end{equation}
  Consider the event~\eqref{eq:held-out-profile-event}, which has
  probability at least $1-\beta$. Recalling that
  $n(t)=N\widehat G_{\hypothesis}(t)$ and $b_j=b(j;N,\beta/2)$,
  on this event we have, for every $t\ge0$,
  \begin{equation}\label{eq:empirical-profile-error}
    \widehat G_{\hypothesis}(t)-r
    \overset{\text{\eqref{eq:boundary-explicit}}}{\le} 1-b_{N-n(t)}
    \overset{\text{\eqref{eq:held-out-profile-event}}}{\le} G_{\hypothesis}(t)
    \overset{\text{\eqref{eq:held-out-profile-event}}}{\le} b_{n(t)}
    \overset{\text{\eqref{eq:boundary-explicit}}}{\le} \widehat G_{\hypothesis}(t)+r,
  \end{equation}
  where $r=\sqrt{\log(1+2N/\beta)/(2N)}$.

  \medskip
  \textbf{Step 2. Duality.}
  For functions $f$ and $g$ with finite infima, we have
  \begin{equation}\label{eq:difference-of-infima}
    \left|\inf_{\lambda>0}f(\lambda)-\inf_{\lambda>0}g(\lambda)\right|
    \le\sup_{\lambda>0}|f(\lambda)-g(\lambda)|.
  \end{equation}
  Applying~\eqref{eq:risk-profile-representation} to $\P_N$ and $\P$,
  we obtain
  \[
    \begin{aligned}
      \sup_{\radius>0}\bigl|\widehat{R}_{\hypothesis,\radius}-\risk\bigr|
      \overset{\text{\eqref{eq:risk-profile-representation}, \eqref{eq:difference-of-infima}}}&{\le}
      \sup_{\lambda>0}\left|\lambda\int_0^{1/\lambda}
        \bigl(\widehat G_{\hypothesis}(t)-G_{\hypothesis}(t)\bigr)\,\dd t\right|\\
      &\le\sup_{\lambda>0}\lambda\int_0^{1/\lambda}
        \bigl|\widehat G_{\hypothesis}(t)-G_{\hypothesis}(t)\bigr|\,\dd t\\
      &\le\sup_{t\ge0}\bigl|\widehat G_{\hypothesis}(t)-G_{\hypothesis}(t)\bigr|
      \overset{\text{\eqref{eq:empirical-profile-error}}}{\le}r,
    \end{aligned}
  \]
  proving~\eqref{eq:held-out-uniform-error}. We may restrict both infima
  to $\lambda>0$ since the value at $\lambda=0$ is the limit as
  $\lambda\downarrow0$ by the convention in \cref{app:setting}.

  \medskip
  \textbf{Step 3. Extension to compression.}
  Replace $\hypothesis$ by $\hypothesis_\dataset$ and the
  event~\eqref{eq:held-out-profile-event} by~\eqref{eq:compression-profile-event},
  which also has probability at least $1-\beta$. Since $n(t)$ now
  excludes the $k=|\compression(\dataset)|$ samples in the compression
  and~\eqref{eq:empirical-profile-count} includes all $N$ samples, we have
  \[
    n(t)\le N\widehat G_{\hypothesis_\dataset}(t)\le n(t)+k.
  \]
  Consequently, the argument in Step~1 gives, for every $t\ge0$,
  \[
    \widehat G_{\hypothesis_\dataset}(t)-\frac{k}{N}-r
    \overset{\text{\eqref{eq:boundary-explicit}}}{\le} 1-b_{N-n(t)}
    \overset{\text{\eqref{eq:compression-profile-event}}}{\le} G_{\hypothesis_\dataset}(t)
    \overset{\text{\eqref{eq:compression-profile-event}}}{\le} b_{k+n(t)}
    \overset{\text{\eqref{eq:boundary-explicit}}}{\le} \widehat G_{\hypothesis_\dataset}(t)+\frac{k}{N}+r.
  \]
  Repeating Step~2 with $k/N+r$ in place of $r$
  proves~\eqref{eq:compression-uniform-error}.
\end{proof}

In general, the term $k/N=|\compression(\dataset)|/N$ in~\eqref{eq:rate-compression} and~\eqref{eq:compression-uniform-error} cannot be avoided or improved.
To see this, fix $\alpha\in(0,1)$ and let $\sampleSpace=[0,1]$.
Set $\transportationCost(\sample,\sample)=0$ and $\transportationCost(\sample,\sample')=+\infty$ for $\sample\neq\sample'$, so that, for every $\hypothesis$ and every $\radius>0$, we have $\risk=\E_{\sample\sim\P}\big[\loss\big]$ and $\widehat{R}_{\hypothesis,\radius}=\E_{\sample\sim\P_N}\big[\loss\big]$.
For every finite multiset $U$, let $\compression(U)\coloneqq\{\sample\in U:\sample>1-\alpha\}$, with multiplicities, and $\algorithm(U)\coloneqq\compression(U)$.
It is easy to verify that this compression function is stable and satisfies reconstruction.
Finally, consider the loss
\[
  \loss\coloneqq\ind\{1-\alpha<\sample<1\text{ and }\sample\notin\hypothesis\}.
\]
By construction, every sample of $\dataset$ in $(1-\alpha,1)$ belongs to $\hypothesis_\dataset$.
Thus, for every realization of $\dataset$, all samples have zero loss and infinite cost to failure, and $\widehat{R}_{\hypothesis_\dataset,\radius}=0$ for every $\radius>0$.
Now let $\P_0\coloneqq(1-\alpha)\delta_0+\alpha\delta_1$, and let $\P_1$ be the uniform distribution on $[0,1]$.
Under both distributions, each sample exceeds $1-\alpha$ with probability $\alpha$, so that the compression size $k=|\compression(\dataset)|$ satisfies $k\sim\mathrm{Bin}(N,\alpha)$ and $k/N\to\alpha$ in probability, and all costs to failure equal $+\infty$.
The worst-case expected losses, however, differ: for every $\radius>0$ and every realization of $\dataset$, we have $\risk[\hypothesis_\dataset]=0$ under $\P_0$ (all samples equal $0$ or $1$, both outside $(1-\alpha,1)$) and $\risk[\hypothesis_\dataset]=\alpha$ under $\P_1$ (the learner fails on all of $(1-\alpha,1)$ except at the finitely many points of $\hypothesis_\dataset$).

\medskip

Consider first \cref{cor:rates} and, in particular,~\eqref{eq:rate-compression}.
Fix $\radius>0$ and $\beta\in(0,1/2)$, and let $L\le U$ be functions of $k$ and of the costs to failure of the samples in $\compression(\dataset)$ and in $\dataset\setminus\compression(\dataset)$ such that $\P^N\{L\le\risk[\hypothesis_\dataset]\le U\}\ge1-\beta$ for every distribution $\P$.
Since all costs to failure equal $+\infty$, $L$ and $U$ are functions of $k$ alone, and thus have the same distribution under $\P_0^N$ and $\P_1^N$.
Then,
\[
  \P_0^N\{U-L\ge\alpha\}
  =\P_1^N\{U-L\ge\alpha\}
  \ge\P_0^N\{L\le0\text{ and }\alpha\le U\}
  \ge1-2\beta.
\]
Assume now, for the sake of contradiction, that, for some $c\in[0,1)$ and some sequence $r_N\to0$, such intervals satisfy $U-L\le c\,k/N+r_N$ for every $N$. Then,
\[
  1-2\beta
  \le\P_0^N\{U-L\ge\alpha\}
  \le\P_0^N\Bigl\{c\,\frac{k}{N}+r_N\ge\alpha\Bigr\}
  \to0
  \quad\text{as }N\to\infty,
\]
where the limit holds since $k/N\to\alpha$ in probability and $c<1$. This contradicts $\beta<1/2$.
Thus, the coefficient of $k/N$ in~\eqref{eq:rate-compression} cannot be improved.

\medskip

Consider next \cref{cor:empirical-risk} and, in particular,~\eqref{eq:compression-uniform-error}.
Under $\P_1$, for every realization of $\dataset$,
$
  \sup_{\radius>0}\,\bigl|\widehat{R}_{\hypothesis_\dataset,\radius}-\risk[\hypothesis_\dataset]\bigr|=\alpha.
$
Assume now, for the sake of contradiction, that, for some $\beta\in(0,1)$, $c\in[0,1)$, and $r_N\to0$, the bound~\eqref{eq:compression-uniform-error} with $c\,k/N+r_N$ in place of its right-hand side holds with probability at least $1-\beta$ for every distribution and every $N$. Then, under $\P_1$,
\[
  1-\beta
  \le\P_1^N\biggl\{\sup_{\radius>0}\,\bigl|\widehat{R}_{\hypothesis_\dataset,\radius}-\risk[\hypothesis_\dataset]\bigr|\le c\,\frac{k}{N}+r_N\biggr\}
  =\P_1^N\Bigl\{c\,\frac{k}{N}+r_N\ge\alpha\Bigr\}
  \to0
  \quad\text{as }N\to\infty.
\]
This is a contradiction.
Thus, the coefficient of $k/N$ in~\eqref{eq:compression-uniform-error} cannot be lowered either.

\subsection{Proofs of~\cref{sec:applications}}
\label{app:proofs-applications}

\begin{proof}[Proof of~\cref{cor:scenario}]
  The statement follows from \cref{thm:no-held-out}, since the
  compression~\eqref{eq:scenario-compression} satisfies
  stability~\eqref{eq:preference} and reconstruction~\eqref{eq:reconstruction}, as we show next.

  Let $U$ and $V$ be finite multisets of scenarios with
  $\compression(U)\subseteq V\subseteq U$. We first show that $\theta_V=\theta_U$. Suppose not. Since $\theta_U$ is feasible for $V$, uniqueness gives $J(\theta_V)<J(\theta_U)$. By convexity, points on the segment from $\theta_U$ to $\theta_V$ sufficiently close to $\theta_U$ satisfy the constraints in $\compression(U)$, since both endpoints do, and those in $U\setminus\compression(U)$, since these are inactive at $\theta_U$. Such points are thus feasible for $U$ and have a lower cost than $\theta_U$, a contradiction. Hence, $\theta_V=\theta_U$, and since $V$ contains all scenarios of $U$ active at $\theta_U$, we have $\compression(V)=\compression(U)$. This proves stability, while reconstruction follows by taking $V=\compression(U)$.
\end{proof}

\begin{proof}[Proof of~\cref{cor:conformal}]
  Let $\widehat q_U$ be
  the $r$-th largest score in $U$, where $r=\lfloor(N+1)\alpha\rfloor$,
  with $\widehat q_U=+\infty$ if $r=0$ or $r>|U|$.
  By~\eqref{eq:conformal-compression}, whenever $\compression(U)\subseteq V\subseteq U$,
  we have $\widehat q_V=\widehat q_U$ and thus $\compression(V)=\compression(U)$.
  Hence, stability~\eqref{eq:preference} and reconstruction~\eqref{eq:reconstruction}
  hold, and the statement follows from \cref{thm:no-held-out}.
\end{proof}

\begin{proof}[Proof of~\cref{cor:p2l}]
  The statement follows from \cref{thm:no-held-out}, since the compression
  induced by \cref{alg:p2l} satisfies stability~\eqref{eq:preference}
  and reconstruction~\eqref{eq:reconstruction} by
  \citet[proof of Theorem~2]{paccagnan2025p2lcontrol}.
\end{proof}

\newpage
\section{Extensions}
\label{app:extensions}

In this appendix, we extend \cref{thm:held-out,thm:no-held-out} to two
classes of ambiguity sets widely used in distributionally robust
optimization and learning, namely $\phi$-divergence ambiguity sets
(\cref{app:phi-divergence}) and $\infty$-Wasserstein ambiguity sets
(\cref{app:infinity-transport}); see
\citet[Sections~2.2 and~2.3.4]{kuhn2025dro} and the references therein.
In both cases, we derive
finite-sample upper and lower bounds on the worst-case expected loss
that hold simultaneously for all radii, both with and without a
held-out dataset.

We consider the same setting and notation as in \cref{sec:main-result}. In
particular, $\dataset=\{\sample_1,\ldots,\sample_N\}$ consists of $N$
i.i.d.\ samples from $\P$ and, given $\beta\in(0,1)$, we let
$b_j\coloneqq b(j;N,\beta/2)$, $j=0,\ldots,N$, with the coefficients
defined in~\eqref{eq:boundary}. As in~\eqref{eq:worst-case-risk}, we
consider the worst-case expected loss
\[
  \risk\coloneqq
  \sup_{\Q\in\ambiguitySet}\E_{\sample\sim\Q}[\loss],
\]
where the ambiguity set $\ambiguitySet$ is specified below. All proofs are in \cref{app:extensions-proofs}.

\subsection{\texorpdfstring{$\phi$}{phi}-divergence ambiguity sets}
\label{app:phi-divergence}

We consider the $\phi$-divergence
ambiguity set
\[
  \ambiguitySet\coloneqq
  \big\{\Q:D_\phi(\Q\Vert\P)\le\radius\big\},
  \quad\text{where}\quad
  D_\phi(\Q\Vert\P)\coloneqq
  \begin{cases}
    \displaystyle\int_{\sampleSpace}
      \phi\left(\frac{\dd\Q}{\dd\P}\right)\,\dd\P,
      &\text{if }\Q\ll\P,\\[6pt]
    +\infty,&\text{otherwise},
  \end{cases}
\]
for $\phi:[0,+\infty)\to[0,+\infty]$ convex and lower
semicontinuous with $\phi(1)=0$; e.g., if $\phi(t)=t\log t-t+1$, with $0\log 0=0$, we recover the
Kullback--Leibler divergence.
To state our result, we need to define, for every $p\in(0,1)$,
\begin{equation}\label{eq:phi-map}
  \Phi_\radius(p)\coloneqq
  \max\left\{q\in[p,1]:
    p\,\phi\left(\frac{q}{p}\right)
    +(1-p)\,\phi\left(\frac{1-q}{1-p}\right)\le\radius
  \right\},
\end{equation}
with $\Phi_\radius(0)\coloneqq0$ and $\Phi_\radius(1)\coloneqq1$.
Since the left-hand side of the constraint in~\eqref{eq:phi-map} is
nondecreasing in $q$ on $[p,1]$, $\Phi_\radius(p)$ can be evaluated
efficiently via bisection.

\Needspace{12\baselineskip}
\begin{theorem}[Worst-case expected loss under $\phi$-divergence ambiguity sets]
\label{thm:phi-divergence}
  Fix $\beta\in(0,1)$. The following statements hold separately with
  probability at least $1-\beta$ over the draw of $\dataset$,
  simultaneously for all $\radius\ge0$.
  \begin{enumerate}[label=(\alph*),leftmargin=*]
    \item With held-out data:
      In the setting of \cref{thm:held-out}, let
      $n\coloneqq\sum_{i=1}^N\loss[\hypothesis][\sample_i]$. Then,
      \[
        \Phi_\radius(1-b_{N-n})\le\risk\le\Phi_\radius(b_n).
      \]
    \item Without held-out data:
      In the setting of \cref{thm:no-held-out}, let
      $n\coloneqq\sum_{\sample_i\in\dataset\setminus\compression(\dataset)}
        \loss[\hypothesis_\dataset][\sample_i]$. Then,
      \[
        \Phi_\radius(1-b_{N-n})\le\risk[\hypothesis_\dataset]
          \le\Phi_\radius(b_{k+n}).
      \]
  \end{enumerate}
\end{theorem}

To evaluate the bounds in \cref{thm:phi-divergence}, it suffices to
count the failures among the samples used for certification. There is
no need to compute or sort the costs to failure. Since both $b_j$ and
$\Phi_\radius(p)$ can be computed efficiently, these
bounds are typically cheaper to evaluate than those in
\cref{thm:held-out,thm:no-held-out}.
This computational advantage, however, reflects the limited expressivity of these ambiguity
sets. The adversary can only reweight $\P$ and thus cannot assign
positive probability to an event of zero nominal probability.
As a consequence, two hypotheses with the same
nominal probability of failure have identical worst-case expected
losses for every $\radius\ge0$, irrespective of how close samples are to failure.

\subsection{\texorpdfstring{$\infty$}{Infinity}-Wasserstein ambiguity sets}
\label{app:infinity-transport}

We consider the $\infty$-Wasserstein ambiguity set
\[
  \ambiguitySet\coloneqq
  \Big\{\Q \;:\;
    \inf_{\pi\in\Pi(\P,\Q)}
    \esssup_{(\sample,\sample')\sim\pi}
    \transportationCost(\sample,\sample')\le\radius
  \Big\}.
\]
As in \cref{sec:main-result}, we assume that the transportation cost
$\transportationCost:\sampleSpace\times\sampleSpace\to[0,+\infty]$ is
lower semicontinuous and satisfies $\transportationCost(\sample,\sample)=0$
for every $\sample\in\sampleSpace$.
When $\transportationCost$ is a metric on $\sampleSpace$,
$\ambiguitySet$ is the $\infty$-Wasserstein ball of radius
$\radius$ centered at $\P$.

\Needspace{14\baselineskip}
\begin{theorem}[Worst-case expected loss under $\infty$-Wasserstein ambiguity sets]
\label{thm:infinity-transport}
  Fix $\beta\in(0,1)$. The following statements hold separately with
  probability at least $1-\beta$ over the draw of $\dataset$,
  simultaneously for all $\radius\ge0$.
  \begin{enumerate}[label=(\alph*),leftmargin=*]
    \item With held-out data:
      In the setting of \cref{thm:held-out}, let
      $n_{<}(\radius)\coloneqq\#\{i:d_i<\radius\}$ and
      $n_{\le}(\radius)\coloneqq\#\{i:d_i\le\radius\}$. Then,
      \[
        1-b_{N-n_{<}(\radius)}\le\risk\le b_{n_{\le}(\radius)}.
      \]
    \item Without held-out data:
      In the setting of \cref{thm:no-held-out}, let
      $n_{<}(\radius)\coloneqq\#\{i:d_i<\radius\}$ and
      $n_{\le}(\radius)\coloneqq\#\{i:d_i\le\radius\}$. Then,
      \[
        1-b_{N-n_{<}(\radius)}\le\risk[\hypothesis_\dataset]
          \le b_{k+n_{\le}(\radius)}.
      \]
  \end{enumerate}
\end{theorem}

The bounds in \cref{thm:infinity-transport} depend, as in \cref{thm:held-out,thm:no-held-out}, on
the costs to failure $d_i$ and the coefficients $b_j$.
Here, however, the
adversary can transport to failure every sample whose cost to failure
is strictly below $\radius$, \emph{independently} of the other samples and, thus, there is no need to allocate the
budget across samples. Accordingly, the bounds in
\cref{thm:infinity-transport} are piecewise constant in $\radius$, with
jumps whenever a sample is brought to failure, whereas those in
\cref{thm:held-out,thm:no-held-out} are piecewise affine and concave.

\subsection{Proofs}
\label{app:extensions-proofs}

\begin{proof}[Proof of~\cref{thm:phi-divergence}]
  We divide the proof into three steps.

  \textbf{Step 1. Reformulation of the worst-case expected loss.}
  Fix $\hypothesis\in\hypothesisSpace$ and let $p\coloneqq\P\{\loss=1\}$.
  Then,
  \begin{equation}\label{eq:phi-binary-risk}
    \risk=\Phi_\radius(p).
  \end{equation}
  For $p\in(0,1)$, \eqref{eq:phi-binary-risk} follows from~\citet[proof of Theorem~1, Eqs.~(29)--(30)]{hu2018does} upon setting
  $r_1=q/p$ and $r_0=(1-q)/(1-p)$. For $p\in\{0,1\}$, it follows
  from absolute continuity.
  Moreover, $\Phi_\radius$ is nondecreasing. Indeed, applying
  \eqref{eq:phi-binary-risk} with $\P=\mathrm{Unif}(0,1)$ and
  $\loss=\ind\{\sample\le p\}$ gives
  \[
    \Phi_\radius(p)=\sup_{\Q\in\ambiguitySet}\Q\{\sample\le p\},
  \]
  which is nondecreasing in $p$.

  \medskip
  \textbf{Step 2. With held-out data.}
  Consider $X_h(\sample)=1-\loss$, whose CDF satisfies
  $F_h(0)=\P\{\loss=1\}$. By Step~1 of the proof of \cref{thm:held-out},
  the coefficients $b_j=b(j;N,\beta/2)$ satisfy the assumptions of
  \cref{lem:held-out-cdf-bounds,lem:compression-cdf} with $\beta/2$ in
  place of $\beta$. Applying both bounds in \cref{lem:held-out-cdf-bounds}
  at $t=0$ and taking a union bound gives, with probability at least $1-\beta$,
  \[
    1-b_{N-n}\le\P\{\loss=1\}\le b_n.
  \]
  Part~(a) follows from~\eqref{eq:phi-binary-risk} and the monotonicity of
  $\Phi_\radius$, simultaneously for all $\radius\ge0$.

  \medskip
  \textbf{Step 3. Without held-out data.}
  Applying \cref{lem:compression-cdf} in place of
  \cref{lem:held-out-cdf-bounds} in Step~2 gives, with probability at
  least $1-\beta$,
  \[
    1-b_{N-n}\le\P\{\loss[\hypothesis_\dataset]=1\}\le b_{k+n}.
  \]
  Part~(b) again follows from~\eqref{eq:phi-binary-risk} and the
  monotonicity of $\Phi_\radius$, simultaneously for all $\radius\ge0$.
\end{proof}

\begin{proof}[Proof of~\cref{thm:infinity-transport}]
  We divide the proof into three steps.

  \textbf{Step 1. Reformulation of the worst-case expected loss.}
  Fix $\hypothesis\in\hypothesisSpace$ and define the set of samples that
  can be transported to failure within budget,
  \[
    D_{\hypothesis}(\radius)\coloneqq
    \big\{\sample\in\sampleSpace:\exists\,\sample'\in\sampleSpace,\
      \loss[\hypothesis][\sample']=1,\
      \transportationCost(\sample,\sample')\le\radius\big\}.
  \]
  As in the proof of \cref{lem:risk-profile-measurability},
  $D_{\hypothesis}(\radius)$ is the projection of a Borel set and is
  therefore universally measurable. For every $\radius\ge0$, we have
  \begin{equation}\label{eq:infinity-reachability}
    \risk
    =\E_{\sample\sim\P}\left[
      \sup_{\substack{\sample'\in\sampleSpace\\
        \transportationCost(\sample,\sample')\le\radius}}
      \loss[\hypothesis][\sample']
    \right]
    =\P\big(D_{\hypothesis}(\radius)\big).
  \end{equation}
  The proof of \citet[Theorem~2]{zhang-yang-gao} carries over to our
  setting since the function $\min\{1,\positivePart{\transportationCost-\radius}\}$
  is bounded and lower semicontinuous, so that the Portmanteau theorem
  applies.

  By the definition of the cost to failure
  in~\eqref{eq:minimum-cost-to-failure},
  \[
    \{\sample:\costToFailure<\radius\}
    \subseteq D_{\hypothesis}(\radius)
    \subseteq\{\sample:\costToFailure\le\radius\}.
  \]
  Taking probabilities and using~\eqref{eq:infinity-reachability} yields
  \begin{equation}\label{eq:infinity-cost-band}
    G_{\hypothesis}(\radius^-)\le\risk\le G_{\hypothesis}(\radius),
  \end{equation}
  where $G_{\hypothesis}(\radius^-)=\P\{\costToFailure<\radius\}$,
  with $G_{\hypothesis}(0^-)=0$.

  \medskip
  \textbf{Step 2. With held-out data.}
  By~\eqref{eq:held-out-profile-event}, with probability at least $1-\beta$,
  \[
    1-b_{N-n_{\le}(t)}\le G_{\hypothesis}(t)\le b_{n_{\le}(t)}
    \qquad\text{for every }t\ge0.
  \]
  Evaluating the upper bound at $t=\radius$ and taking $t\uparrow\radius$
  in the lower bound gives, for every $\radius>0$,
  \[
    1-b_{N-n_{<}(\radius)}
    \le G_{\hypothesis}(\radius^-)
    \overset{\eqref{eq:infinity-cost-band}}{\le}\risk
    \overset{\eqref{eq:infinity-cost-band}}{\le}G_{\hypothesis}(\radius)
    \le b_{n_{\le}(\radius)}.
  \]
  At $\radius=0$, the lower bound holds since $n_{<}(0)=0$ and $b_N=1$,
  while the upper bound follows directly from
  \eqref{eq:held-out-profile-event} and~\eqref{eq:infinity-cost-band}.
  This proves part~(a).

  \medskip
  \textbf{Step 3. Without held-out data.}
  The proof is identical to Step~2, with~\eqref{eq:compression-profile-event}
  in place of~\eqref{eq:held-out-profile-event}, yielding, with probability
  at least $1-\beta$, simultaneously for all $\radius\ge0$,
  \[
    1-b_{N-n_{<}(\radius)}
    \le\risk[\hypothesis_\dataset]\le b_{k+n_{\le}(\radius)}.
  \]
  This proves part~(b).
\end{proof}

\newpage
\section{Experimental details}

\subsection{Held-out on CIFAR-10}
\label{sec:cifar10-experiment-details}

\begingroup%
\paragraph{Training and data.}
Both networks are ResNet-18 classifiers adapted to the small images of CIFAR-10, in that the first convolution has a $3\times3$ kernel with stride one, and the initial max pooling is removed. We train them on the $50{,}000$ training images for $100$ epochs, using stochastic gradient descent with Nesterov momentum, weight decay $5\cdot10^{-4}$, batch size $128$, random crops and horizontal flips. For the vanilla network, the learning rate follows a cosine schedule starting at $0.1$. For the robust network, we follow the CIFAR-10 recipe of~\citet{modas2022prime}, with a one-cycle schedule peaking at $0.2$ and a Jensen--Shannon consistency penalty of weight $12$, computed on each image and two augmented versions of it. In both cases, we retain the network obtained at the final epoch. No test image is used for training or model selection, so that both networks are independent of the test images, as required by \cref{thm:held-out}. We use the same $1000$ test images for all four certificates, i.e., for both networks and both shifts, and the remaining $9000$ for the empirical curves.

\paragraph{Computation of the cost to failure.}
The cost to failure of an image is the smallest strength $s$ at which the network misclassifies the transformed image. Although $s$ varies continuously in $[0,1]$, the transformed image is rounded to 8-bit pixel values, so that only finitely many images can arise. We compute the cost to failure exactly by enumerating them. Specifically, consider one color channel of one pixel, let $a\in\{0,\ldots,255\}$ be its original value, and let $b$ be its value at $s=1$ before rounding. For motion blur, $b$ is the average of seven pixels along the chosen direction, where locations outside the image take the value of the nearest pixel. For contrast reduction, $b=127.5$. At strength $s$, the transformed value is $\lfloor a+s(b-a)+1/2\rfloor$. For $b\neq a$, this value jumps from one integer to the next only at the strengths
\[
  s=\frac{j+1/2-a}{b-a}\in[0,1],\qquad j\in\{0,\ldots,254\},
\]
which we refer to as \emph{critical strengths}. For each direction in the case of motion blur, collecting them over all pixels and channels divides $[0,1]$ into finitely many open intervals, on each of which the transformed image is constant. Hence, it suffices to evaluate the network once on each interval, at each critical strength, and at $s=0$ and $s=1$. The critical strengths must be evaluated separately, since the image there can differ from those on both adjacent intervals. This happens when, at the same strength, the value of one pixel increases while that of another decreases. We compute the critical strengths in rational arithmetic, so that this step is exact. We examine the resulting images in increasing order of strength, jointly over the four directions in the case of motion blur, and stop at the first one that is misclassified. The corresponding strength is the cost to failure. If this image arises on an open interval, we take the left endpoint of the interval, since the cost to failure is defined as an infimum, even when the image at the endpoint itself is correctly classified. The cost to failure is zero if the original image is misclassified, and infinite if the transformed image is correctly classified at every strength. We evaluate the networks in single precision, and repeat nearly tied predictions one image at a time.

\paragraph{Per-image attack.}
The attack in \cref{fig:cifar10-risk} follows the same procedure as the empirical worst case, except that it searches over a small set of transformations only. For motion blur, this set contains the strengths $0.2$, $0.4$, $0.6$ and $0.8$ along each of the four directions. For contrast reduction, it contains the strengths $j/16$, $j=1,\ldots,16$, rounded to three decimals. For each image that is correctly classified without shift, the attack selects the transformation of smallest strength in this set that causes a misclassification, if any. Given a budget $\radius$, it then transforms the images in increasing order of strength until the average strength over the $9000$ images reaches $\radius$, where the last image may be transformed only in part, i.e., only a fraction of its mass is moved.
\endgroup

\FloatBarrier
\subsection{No held-out on MNIST}
\label{sec:nn-experiment-details}

\begingroup%
\paragraph{Training and data.}
The network consists of two $5\times5$ convolutional layers with $32$ and $64$ channels, each followed by a ReLU and $2\times2$ max pooling, and of two fully connected layers of widths $1024$ and $10$, without batch normalization or dropout. We initialize its weights at random, without any pretraining, and train it with \cref{alg:p2l} on all $60{,}000$ training images, starting from an empty list $T$. At each round, we consider the images outside $T$ that the network misclassifies. If there are none, the algorithm terminates. Otherwise, we append to $T$ the image that is misclassified by the largest margin, i.e., the one with the smallest difference between the logit of the true class and the largest logit among the other classes, where ties are broken according to a fixed ordering of the images. We then update the network using only the images in $T$. The update starts from the current weights, and uses stochastic gradient descent with Nesterov momentum $0.9$ and learning rate $0.01$, where the momentum is reset at each round. Each step uses $\min(128,|T|)$ distinct images drawn at random from $T$, each translated by a random offset in $\{-2,\ldots,2\}^2$ pixels. The update ends as soon as the network classifies all images in $T$ correctly, which we check every ten steps, or after $500$ steps. We repeat the experiment with five random seeds. The algorithm picks $1472$ images in the run reported in \cref{fig:nn-risk}, and $1574$, $1569$, $1622$ and $1548$ images in the other four. All runs use the same split of the $10{,}000$ test images, namely $4000$ for the held-out method and $5000$ for the empirical curves, while the remaining $1000$ are not used.

\paragraph{Reconstruction.}
The procedure above is an instance of \cref{alg:p2l}, so that \cref{cor:p2l} applies. Indeed, once the random seed is fixed, and with it the initial weights, the images drawn from $T$ at each step and their translations, the network obtained after each update depends on the training images only through the list $T$. Moreover, discarding images that are never picked changes neither the image picked at each round nor the round at which the algorithm terminates. As a result, running it on the images in $T$ alone, or on any dataset obtained by discarding some of the other images, returns the same list and the same network. We also verified this property numerically. For each of the five runs, we ran the algorithm again on the images in $T$ alone, and on three larger datasets where each of the other images is kept with probability $0.25$, $0.5$ and $0.75$, respectively. All $20$ runs returned the same list $T$ and exactly the same weights.

\paragraph{Computation of the cost to failure.}
As for CIFAR-10, only finitely many transformed images can arise, and we compute the cost to failure exactly by enumerating them. For occlusion, this is immediate, since a square of side one to four can be placed in $2814$ positions within the image, each with a cost equal to the sum of the pixel values it covers. For rigid transformations, the translation $(u,v)\in\{-3,\ldots,3\}^2$ takes $49$ values, while the angle $\theta$ varies continuously in $[-15^\circ,15^\circ]$. The rotated image assigns to each pixel the value of the pixel of $x$ nearest to its position before the rotation, or zero if this position lies outside the image. The nearest pixel can change only when this position is halfway between two pixels, which occurs at $1328$ critical angles in $(-15^\circ,15^\circ)$, the same for all images. Between two consecutive critical angles, the rotated image is constant. Hence, for each translation, it suffices to evaluate the network once on each of the resulting open intervals, at each critical angle, and at $\theta=\pm15^\circ$. Contrary to CIFAR-10, however, the cost varies with $\theta$ within each interval, even though the image does not. Specifically, let $I(x)$ be the set of positions of the nonzero pixels of $x$, relative to the center of the image. Rotating $x$ by $\theta$ and then translating it by $t=(u,v)$ has cost
\[
  \max_{p\in I(x)}\big\|R_\theta\,p+t-p\big\|_2,
\]
where $R_\theta$ is the rotation matrix, and the cost is zero if $x$ has no nonzero pixels. If the image obtained on an interval is misclassified, we thus need the infimum of this cost over the interval. The square of each term in the maximum is of the form $a_p+b_p\cos\theta+c_p\sin\theta$, so that the infimum is found at an endpoint of the interval, at a stationary point of one of these functions, or at an angle where two of them coincide. We evaluate the cost at all these angles, considering only the vertices of the convex hull of $I(x)$, which suffices since each term is convex in $p$. For both families, we examine the images in increasing order of cost, and repeat nearly tied predictions one image at a time. As for CIFAR-10, the cost to failure is zero if the original image is misclassified, and infinite if no transformed image is.

\paragraph{Additional results.}
\Cref{tab:nn-risk-gaps} reports our bounds and the empirical worst-case error rate at three values of $\radius$, together with the median gap between the upper bound and the empirical curve over five runs. For small shifts, the gap is larger without held-out data, e.g., $1.4$ vs $0.7$ percentage points under rigid transformations at $\radius=0.05$. As $\radius$ grows, the two methods become comparable, with a gap of $1.2$ percentage points for both at $\radius=0.5$. Over the whole range of $\radius$, the empirical curve lies between our bounds in $19$ of the $20$ combinations of run, shift and method. In the remaining one, it exceeds the upper bound by at most $0.4$ percentage points. \Cref{fig:nn-p2l-appendix} shows the complete curves for the run reported in \cref{fig:nn-risk}. The top row shows the bounds on the distribution function $G_h$ of the cost to failure, from which our certificates are derived (\cref{app:held-out,app:no-held-out}). The middle row shows the resulting bounds on the worst-case error rate, while the bottom row shows those obtained when the cost $\transportationCost$ is replaced by its square, as a function of the square root of the radius. Finally, \cref{fig:nn-geometric-gallery,fig:nn-ink-gallery} show further images that become misclassified under the worst-case shift, at each of the three positive values of $\radius$ in \cref{fig:nn-risk}. Since $\radius$ is an average over all images, the cost of an individual image can exceed it.

\begin{table}[b]
\centering\small
\begin{tabular}{@{}lcccccc@{}}
\toprule
 & & & \multicolumn{2}{c}{Our bounds [\%]} & \multicolumn{2}{c}{Median upper gap [\%]} \\
\cmidrule(lr){4-5}\cmidrule(l){6-7}
Shift & $\radius$ & Empirical [\%] & No held-out & Held-out & No held-out & Held-out \\
\midrule
Rigid & $0.05$ & $5.3$ & $[3.7,\,6.6]$ & $[4.5,\,6.1]$ & $1.4$ & $0.7$ \\
Rigid & $0.25$ & $13.7$ & $[11.7,\,14.8]$ & $[12.4,\,14.8]$ & $1.2$ & $1.0$ \\
Rigid & $0.50$ & $21.2$ & $[19.2,\,22.3]$ & $[19.8,\,22.5]$ & $1.2$ & $1.2$ \\
\addlinespace
Occlusion & $0.05$ & $3.6$ & $[2.1,\,5.0]$ & $[2.9,\,4.5]$ & $1.4$ & $0.8$ \\
Occlusion & $0.25$ & $9.3$ & $[7.6,\,10.5]$ & $[8.4,\,10.3]$ & $1.2$ & $0.9$ \\
Occlusion & $0.50$ & $14.7$ & $[12.8,\,15.8]$ & $[13.3,\,15.7]$ & $1.2$ & $1.0$ \\
\bottomrule
\end{tabular}
\caption{Worst-case error rate on MNIST. The empirical values and our bounds refer to the run reported in \cref{fig:nn-risk}. The last two columns give the median, over five runs, of the difference between the upper bound and the empirical value.}
\label{tab:nn-risk-gaps}
\end{table}

\begin{figure}[htbp]
  \centering
  \includegraphics[width=.86\linewidth]{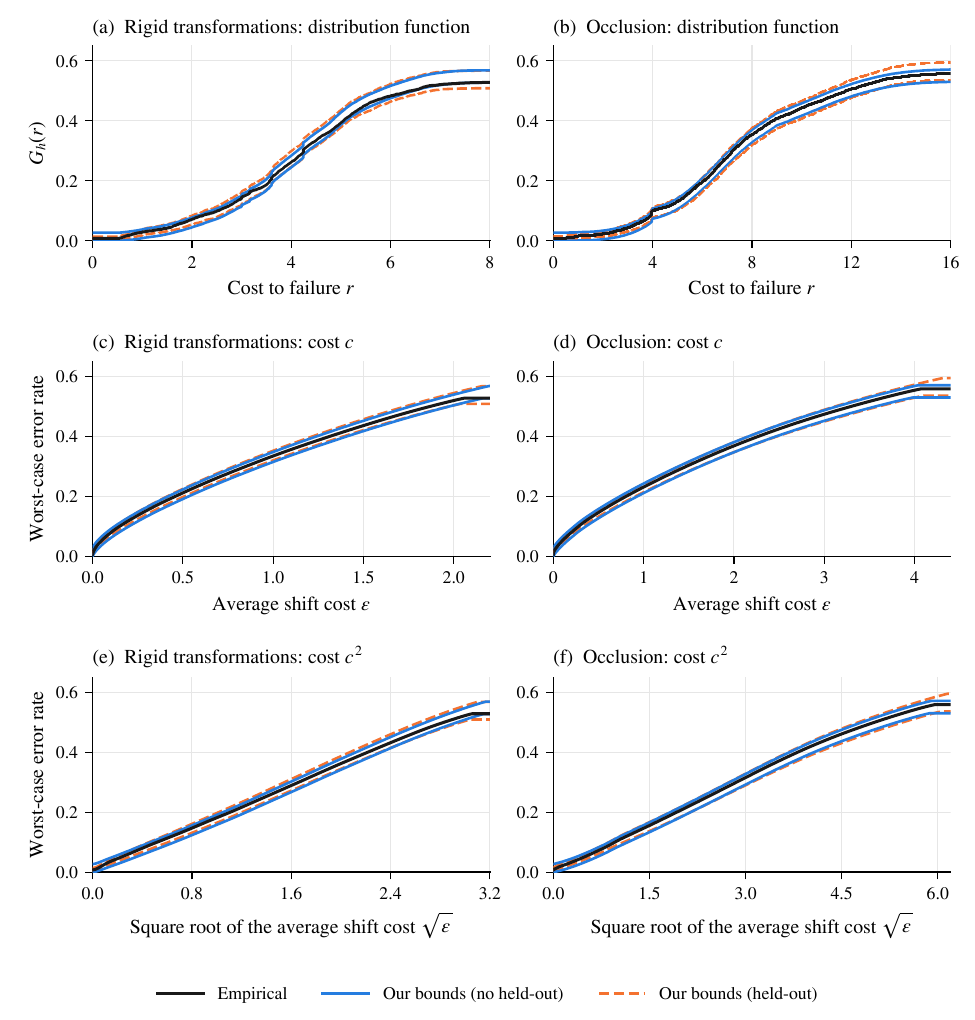}
  \caption{Complete curves on MNIST for the run reported in \cref{fig:nn-risk}. The top row shows the empirical distribution function of the cost to failure and our bounds on it. The other two rows show the worst-case error rate and our bounds, for the cost $\transportationCost$ and for its square $\transportationCost^2$.}
  \label{fig:nn-p2l-appendix}
\end{figure}

\begin{figure}[htbp]
  \centering
  \includegraphics[width=.87\linewidth]{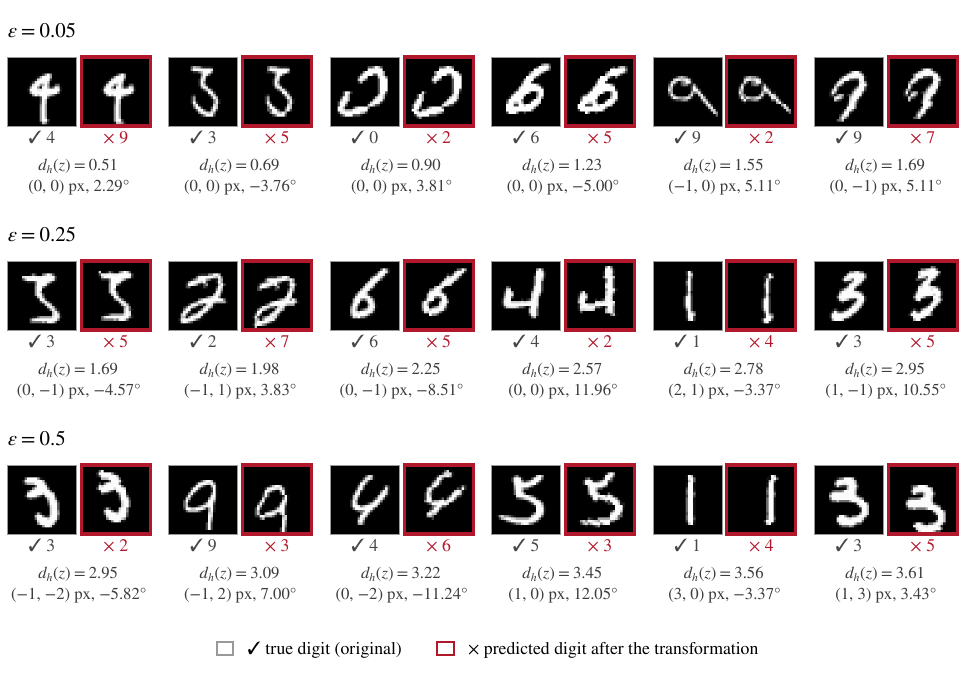}
  \caption{Examples of images misclassified under rigid transformations. Below each pair, we report the cost to failure in pixels, the translation $(u,v)$ and the angle $\theta$.}
  \label{fig:nn-geometric-gallery}

  \vspace{1em}
  \includegraphics[width=.87\linewidth]{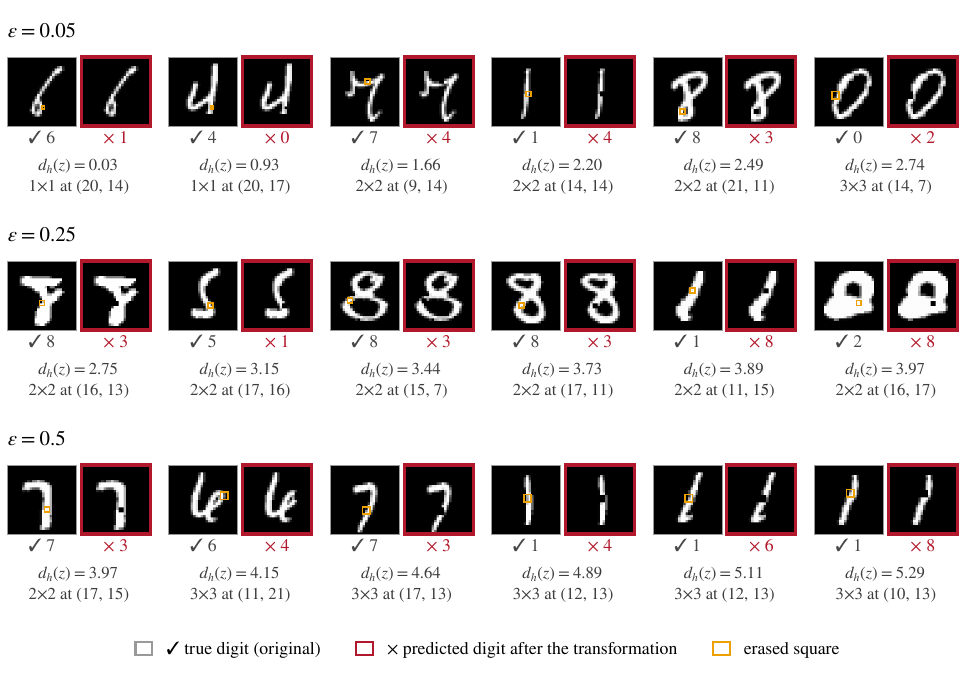}
  \caption{Examples of images misclassified under occlusion. Orange squares mark the occluded pixels. Below each pair, we report the cost to failure, the size of the square, and the row and column of its upper left corner.}
  \label{fig:nn-ink-gallery}
\end{figure}
\FloatBarrier
\endgroup

\FloatBarrier
\subsection{Conformal prediction}
\label{sec:duffing-experiment-details}

\begingroup
\paragraph{Training and data.}
Following~\citet{devonport2021christoffel}, the points $z\in\R^2$ are the states $(\xi(t),\dot\xi(t))$ reached at time $t=100$ by the Duffing oscillator
\[
  \ddot\xi=-0.05\,\dot\xi+\xi-\xi^3+0.4\cos(1.3t),
\]
with initial conditions $(\xi(0),\dot\xi(0))$ drawn independently and uniformly from $[0.95,1.05]\times[-0.05,0.05]$. We integrate the dynamics with an adaptive Runge--Kutta method, with relative and absolute tolerances $10^{-3}$ and $10^{-6}$. As in~\citet{tebjou23a}, the score $s$ is based on Christoffel functions, and we learn it from $2000$ training points $\bar z_1,\ldots,\bar z_{2000}$ as
\[
  s(z)=v(z)^\top\Biggl(\frac{1}{2000}\sum_{i=1}^{2000}v(\bar z_i)v(\bar z_i)^\top+10^{-7}I\Biggr)^{\!-1}v(z),
\]
where $v(z)\in\R^{66}$ collects all monomials of degree at most ten in the two entries of $z$, and $I$ is the identity matrix, so that the matrix in brackets is invertible. The training points, the $200$ calibration datasets of $1000$ points each, and the $500{,}000$ points used for the empirical curve are disjoint. \Cref{fig:duffing-risk} refers to the first calibration dataset.

\paragraph{Computation of the cost to miscoverage.}
The cost to miscoverage is zero for points outside $\Ccal_\dataset$, and is equal to the distance from the boundary of $\Ccal_\dataset$ for points inside. We compute this distance by extracting the boundary, where $s(z)=\widehat q_\dataset$, as a polygonal curve from the values of $s$ on a grid of spacing $0.002$. Halving the spacing changes our bounds and the empirical worst-case miscoverage at $\radius=0.05$ by less than $0.001$ percentage points, in each of the four calibration datasets for which we repeated the computation.

\paragraph{Additional results.}
In \cref{tab:duffing-coverage}, we verify that the empirical curve lies between our bounds for all values of $\radius$ simultaneously. To do so, it suffices to compare the three curves at their breakpoints, since they are piecewise linear in $\radius$. The median gap between the upper bound and the empirical curve over the $200$ calibration datasets is $3.8$, $4.3$ and $4.6$ percentage points at $\radius=0.05$, $0.1$ and $0.2$, respectively.
\endgroup

\FloatBarrier
\subsection{Scenario optimization}
\label{sec:portfolio-experiment-details}

\begingroup
\paragraph{Data.}
As described in \cref{sec:portfolio-experiment}, the returns of the $d$ stocks are independent and uniform on $[0.8,1.5]$, and the prices $p_j$ of the $K=10$ funds are drawn independently and uniformly from $\{95,\ldots,105\}$. To construct the funds, we draw a matrix $Z\in\R^{10\times500}$ with independent entries from the exponential distribution with unit mean. When investing in $d$ stocks, fund $j$ holds stock $l$ with weight $H_{jl}=Z_{jl}/\sum_{m=1}^dZ_{jm}$, so that the weights of each fund are uniformly distributed over the simplex. We draw $p$ and $Z$ once and keep them fixed throughout. For each $d$, the empirical curves are computed on the same $500{,}000$ samples in all trials, while the samples used to compute the portfolio, as well as the held-out samples of \cref{fig:portfolio-test-size}, are drawn anew in each trial. We run $200$ trials for $d=50$, the first $100$ of which are used in \cref{fig:synthetic-dimension}, and $100$ trials for each of the other values of $d$.

\paragraph{Computation of the cost to violation.}
The return of the portfolio is $(Hz)^\top\theta_\dataset=a^\top z$, with $a=H^\top\theta_\dataset$. The cost to violation is thus the distance of $z$ from the halfspace where $a^\top z<\underline r$, i.e.,
\[
  \costToFailure[\theta_\dataset][z]=\frac{\max\{0,\,a^\top z-\underline r\}}{\lVert a\rVert_2}.
\]
The compression consists of the active samples, which we identify as those with cost to violation at most $10^{-7}$. In all trials, solving~\eqref{eq:portfolio-program} with these samples alone returns the same portfolio.

\paragraph{State-of-the-art scenario bound.}
\label{sec:portfolio-campi-markov}
For a given value of the free parameter $R>0$, Theorem~5 in~\citet{campi2025risk} bounds the worst-case shortfall probability by $u(R)+\radius/R$. The first term is an upper bound on the probability that $\costToFailure[\theta_\dataset][z]<R$, and accounts for the shifts that move $z$ by at most $R$. It is computed from the number of samples in $\dataset$ with cost to violation smaller than $R$, through the function $\overline\varepsilon$ in their Definition~4. The second term accounts for the shifts that move $z$ by more than $R$, and follows from Markov's inequality. We consider $40$ values $R_1,\ldots,R_{40}$ spaced geometrically between $0.01$ and $1$, compute each $u(R_j)$ with confidence $1-\beta/40$, and report
\[
  \min\Bigl\{1,\ \min_{j=1,\ldots,40}\Bigl(u(R_j)+\frac{\radius}{R_j}\Bigr)\Bigr\}.
\]
By the union bound, this holds with confidence $1-\beta=95\%$, simultaneously for all $\radius$.

\paragraph{Wasserstein DRO bound.}
Let $\P_N$ be the empirical distribution of the samples in $\dataset$. If $\P\in\ambiguitySet[\eta][\P_N]$, the triangle inequality gives $\ambiguitySet\subseteq\ambiguitySet[\radius+\eta][\P_N]$, so that the worst-case shortfall probability over the latter ball upper bounds that over the former. We thus select $\eta$ so that $\P\in\ambiguitySet[\eta][\P_N]$ with confidence $1-\beta=95\%$. To do so, we bound the expected value of the smallest such radius through the explicit constants of \citet[Section~2]{fournier2023explicit}, and its deviation from the expected value through the bounded differences inequality~\cite{mcdiarmid1989bounded}. Since the returns lie in $[0.8,1.5]^d$, whose diameter is $D=0.7\sqrt d$, we obtain
\[
  \eta=D\min\Biggl\{1,\ \kappa_d+\sqrt{\frac{\log(1/\beta)}{2N}}\Biggr\},
  \quad\text{with}\quad
  \kappa_d=
  \begin{cases}
    \displaystyle\frac{2+\log_2(\sqrt N/2)}{\sqrt N}, & d=2,\\[8pt]
    \displaystyle\frac{2^{1-2/d}(1-2^{-d/2})^{1-2/d}}{1-2^{1-d/2}}\,N^{-1/d}, & d>2.
  \end{cases}
\]
The resulting bound equals one for every $d\ge5$. This is not only due to the constants above. Indeed, the balls of radius $t$ centered at the $N$ samples cover at most a fraction $Nv_d(t/0.7)^d$ of $[0.8,1.5]^d$, where $v_d$ is the volume of the unit ball in $\R^d$. Since moving $\P$ onto $\P_N$ requires moving each point at least to its closest sample, $\P\in\ambiguitySet[\eta][\P_N]$ is only possible if
\[
  \eta\ge\int_0^\infty\max\Bigl\{0,\,1-Nv_d\Bigl(\frac{t}{0.7}\Bigr)^{d}\Bigr\}\,\dd t=\frac{d}{d+1}\,\frac{0.7}{(Nv_d)^{1/d}}.
\]
Even with $\eta$ equal to this lower bound, the resulting bound would be looser than ours in all trials with $d\ge5$, and equal to one in all trials with $d\ge50$.

\paragraph{Additional results.}
As for conformal prediction, the worst-case shortfall probability and our bounds are piecewise linear in $\radius$, so that the largest gaps in the left panel of \cref{fig:portfolio-test-size} are attained at their breakpoints. Similarly, those in the right panel are attained at the jumps of the distribution functions. For $d=50$, the empirical curve lies between our bounds for all values of $\radius$ simultaneously in $199$ of the $200$ trials, in line with the prescribed confidence.
\endgroup

\end{document}